\documentclass{article}

\usepackage[colorlinks=true,citecolor=brown,urlcolor=gray,linkcolor=BlueViolet]{hyperref}

\usepackage[preprint]{icml2026}

\usepackage{amsmath}
\usepackage{amssymb}
\usepackage{mathtools}
\usepackage{amsthm}

\usepackage{mathtools}

\usepackage{microtype}
\usepackage{graphicx}
\usepackage{subcaption}
\usepackage{booktabs} 

\usepackage{enumitem}
\usepackage{arydshln} 
\usepackage[utf8]{inputenc} 
\usepackage[T1]{fontenc}    

\usepackage{url}            
\usepackage{wrapfig,lipsum,booktabs}       
\usepackage{amsfonts}       
\usepackage{nicefrac}       
\usepackage[dvipsnames,table]{xcolor}  

\usepackage{colortbl}
\usepackage{pifont}
\usepackage{rotating}
\usepackage{makecell}

\usepackage{bbm}
\usepackage[most]{tcolorbox}
\usepackage{caption}
\usepackage{subcaption}
\usepackage{xspace}
\usepackage{multirow}

\usepackage[titletoc]{appendix}

\usepackage{pdflscape}

\usepackage{tabularray}

\usepackage{soul}

\usepackage[capitalize,noabbrev]{cleveref}

\usepackage[textsize=tiny]{todonotes}

\icmltitlerunning{Salesforce AI Research \textperiodcentered{} Agent Swarm Report}

\newcommand{\cmark}{\ding{51}}%

\newcommand{\ours}{\texttt{SimSwarm}\xspace}

\newlength\savewidth

\newcolumntype{C}{>{\centering\let\newline\\\arraybackslash\hspace{0pt}}m{2cm}}

\usepackage{amsmath,amsfonts,bm,eqnarray}
\usepackage{cancel}
\usepackage{amsthm}
\usepackage{tikz}
\usetikzlibrary{tikzmark}

\newtheorem{innercustomgeneric}{\customgenericname}
\providecommand{\customgenericname}{}
\newcommand{\newcustomtheorem}[2]{%
  \newenvironment{#1}[1]
  {%
   \renewcommand\customgenericname{#2}%
   \renewcommand\theinnercustomgeneric{##1}%
   \innercustomgeneric
  }
  {\endinnercustomgeneric}
}

\newcustomtheorem{customThm}{Theorem}
\newcustomtheorem{customLemma}{Lemma}
\newcustomtheorem{customCor}{Corollary}
\newcustomtheorem{customProposition}{Proposition}

\def\eqref#1{equation~\ref{#1}}

\def\1{\bm{1}}

\DeclareMathAlphabet{\mathsfit}{\encodingdefault}{\sfdefault}{m}{sl}
\SetMathAlphabet{\mathsfit}{bold}{\encodingdefault}{\sfdefault}{bx}{n}

\renewcommand{\frac}{\tfrac}

\definecolor{lightergray}{HTML}{e5e5e5}
\definecolor{lightgray}{HTML}{cccccc}
\sethlcolor{lightergray}
\sethlcolor{lightgray}

\begin{document}

\twocolumn[
  \icmltitle{Decentralized Agent Swarms: How Do Agents Communicate and Coordinate?}



  \icmlsetsymbol{equal}{*}

  \begin{icmlauthorlist}
    \icmlauthor{Haizhou Shi}{equal,sfr}
    \icmlauthor{Srijan Bansal}{equal,sfr}
    \icmlauthor{Zeyu Liu}{sfr}
    \icmlauthor{Shrey Pandit}{sfr}
    \icmlauthor{Yiran Zhao}{sfr}\\
    \icmlauthor{Yang Li}{sfr}
    \icmlauthor{Jiayu Wang}{sfr}
    \icmlauthor{Shafiq Joty}{sfr}
    \icmlauthor{Semih Yavuz}{sfr}
  \end{icmlauthorlist}

  \icmlaffiliation{sfr}{Salesforce AI Research}

  \icmlcorrespondingauthor{Haizhou Shi}{haizhou.shi@salesforce.com}
  \icmlcorrespondingauthor{Srijan Bansal}{srijanbansal@salesforce.com}
  \icmlcorrespondingauthor{Shafiq Joty}{sjoty@salesforce.com}
  \icmlcorrespondingauthor{Semih Yavuz}{syavuz@salesforce.com}

  \icmlkeywords{Machine Learning, ICML}

  \vskip 0.3in
]



\printAffiliationsAndNotice{\icmlEqualContribution}


\providecommand{\srirm}[1]{{\color{gray}#1}}
\begin{abstract}

Agent swarms promise to scale inference-time compute through parallel exploration, mutual verification, and cumulative collaboration. Yet it remains unclear when swarms outperform individual agents, and which design choices enable effective collaboration. We systematically disentangle communication, workspace, and integration mechanisms across swarms of up to eight coding agents, two frontier and two open-weight models, five benchmarks, and two harnesses. We find that \textbf{increased parallel activity does not necessarily translate into cumulative progress}. Agents concurrently verify peers' work in fewer than 9\% of tasks and produce competing file versions in up to 77\%, yet build on the winning version in at most 21\% of cases. Swarm \textbf{gains depend on task headroom beyond a single worker}: eight workers improve Qwen3.8-27B by 32\% on NL2RepoBench, compared with 19\% for GLM-5.3-Flash, suggesting stronger workers leave less for peers. Transferring communication guidance from stronger models improves a weaker swarm's reward by about 27~pp, but offers limited and inconsistent benefits for stronger swarms. Surprisingly, \textbf{swarm organization often matters more than communication richness}: restricting frontier swarms to pull-request communication reduces average scores by less than 3\%, whereas sharing a workspace can improve scores by up to 2×. Moreover, explicit ownership and stopping rules reduce token consumption by ${\geq}$33\% while preserving performance. Together, these findings suggest that effective swarm scaling requires not merely more agents or richer communication, but organizational mechanisms that turn parallel effort into lasting, cumulative contributions.

\end{abstract}
\providecommand{\srirm}[1]{{\color{gray}#1}}
\section{Introduction}
\label{sec:intro}
\begin{figure}[!t]
    \centering
    \includegraphics[width=\linewidth]{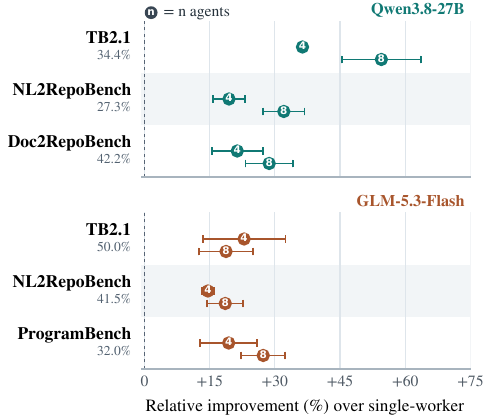}
    \caption[Swarm gains from adding workers]{
    \textbf{Swarm gains depend on task headroom beyond a single worker.}
    Qwen3.8-27B (top, with \ours{}) continues to improve up to eight workers on every benchmark. GLM-5.3-Flash (bottom, with Agensh) has limited to no gains beyond four workers on NL2RepoBench and TB2.1 but keeps improving on ProgramBench. Gains are measured relative to the single-worker swarm using the same model and benchmark. 
    \textbf{Labels indicate the absolute performance of the baseline single-worker swarm;} error bars at $n{=}4$ and $n{=}8$ show one standard deviation across three runs (Appendix~\ref{app:hero}).
    }
    \label{fig:hero}
    \vspace{-1.5em}
\end{figure}

Decentralized multi-agent swarms have emerged as a promising approach to scaling inference-time compute for challenging coding tasks~\cite{zhan2026agenshscalingorganizationalintelligence,shah2026gitswarmdecentralizedcompoundinginference,mao2026decentralizedmultiagentsystemsshared,qi2026scalingmultiagentintelligencesubstratecentric}. By working concurrently, swarms can offer three anticipated edges over a single agent: parallel independent development of complementary components~\cite{li2026subagentsworkparallelpromises}, pipelined verification of one another's work~\cite{gokul-etal-2026-tex}, and parallel competitive exploration and adoption of alternative solutions~\cite{ehrlich2025codemonkeys}. Unlike centrally orchestrated systems~\cite{samway2026scalinginferencetimecomputeteams}, swarms may also finish faster~\cite{zhan2026agenshscalingorganizationalintelligence,mao2026decentralizedmultiagentsystemsshared} and scale more readily as agents are added~\cite{zhan2026agenshscalingorganizationalintelligence,qi2026scalingmultiagentintelligencesubstratecentric}. Realizing these benefits, however, requires agents to exchange useful information and act on one another's progress in a timely manner. Without a central controller directing their work, coordination becomes a key mechanism for turning individual efforts into collective progress.

Recent systems realize this coordination in different ways: Agensh~\cite{zhan2026agenshscalingorganizationalintelligence} combines messaging, shared context, and Git-based integration, while GitSwarm~\cite{shah2026gitswarmdecentralizedcompoundinginference}, ScaleMAS~\cite{qi2026scalingmultiagentintelligencesubstratecentric}, and DeLM~\cite{mao2026decentralizedmultiagentsystemsshared} coordinate through version-controlled artifacts, a searchable communication substrate, and shared memory, respectively. 
Because each pairs its own communication protocol with its own workspace and integration scheme, it remains unclear what makes coordination work. Coordination is also not free: under matched tools and compute, multi-agent gains shrink once a single agent is strong and can turn negative on tool-heavy, sequential tasks~\citep{kim2025sciencescalingagentsystems}. ScaleMAS attributes about half of its gain to agents reading one another's messages~\citep{qi2026scalingmultiagentintelligencesubstratecentric}, and contemporary work argues that decentralized agents need coordination training before deployment~\citep{jha2026s3}.
Yet which communication tools and rules help, how agents use them, and how this varies with model capability on long-horizon tasks remain open.

\textbf{Swarm Design Principles.}\quad
Decentralized swarm coordination rests on two major design choices:
\begin{itemize}[nosep,leftmargin=12pt]
    \item \textbf{Communication protocols}: what agents share (plans, progress, requests, feedback) and through which channel, from direct messages to swarm-visible boards and pull-request threads.
    \item \textbf{Work management}: how agents track and integrate contributions through version control and workspace isolation, where shared workspaces expose changes immediately and separate ones require explicit integration.
\end{itemize}

Work management can borrow mature human conventions (branches, pull requests, isolated sandboxes), though whether they suit agents is an empirical question. Communication has no such conventions: it is unclear when agents should share information, on which channel, and with whom, or whether they need to communicate beyond exchanging code through pull requests (PRs). We thus explore communication in the most depth, while varying both.

\textbf{Our Focus.}\quad
Concretely, we systematically study how decentralized coding agents communicate and coordinate in swarms of up to eight agents, across frontier and open-weight models and five coding benchmarks. 
To support fair comparisons under constrained inference capacity, we propose \emph{adjusted-horizon accounting}, which replaces load-dependent inference latency with costs from a calibrated reference table, largely reducing the influence of varying service loads across runs~(Section~\ref{sec:oss-fair-comp}).
Alongside the official Agensh harness~\citep{zhan2026agenshscalingorganizationalintelligence}, we build \ours{}, a lighter reimplementation with fewer moving parts, since complex harnesses can add overhead without consistent gains for less capable models~\citep{hu2026beyondmodel,niklaus2026harnessleaderboard}. Its simpler design enables more controlled ablations of communication channels, which in Agensh are coupled with additional coordination mechanisms, while its configurable workspace isolation lets us vary how agents share their workspace.
Our study centers on four questions:
\begin{itemize}[nosep,leftmargin=12pt]
    \item \textbf{Swarm benefit (Section~\ref{sec:swarm-vs-sas}).} When do swarms outperform a single agent, and how does this depend on task characteristics, worker capability, and available communication channels? 
    \item \textbf{Behavior (Section~\ref{sec:oss-analysis-swarm-behavior}).} Do the expected benefits of swarming (parallel development, pipelined verification, and competitive exploration) actually appear? 
    \item \textbf{Communication headroom (Section~\ref{sec:whenhow-communication-assistance}).} How much headroom does better communication offer for swarms, and can stronger-model guidance realize these gains?
    \item \textbf{Beyond communication, beyond coding (Sections~\ref{sec:further-analysis} and~\ref{sec:autord}).} Which swarm-harness design choices most affect performance and efficiency, and do swarm benefits extend to open-ended tasks beyond coding?
\end{itemize}

\textbf{Main Findings.}\quad
Through extensive experiments, four main findings stand out.
(i)~\textbf{Swarm gains depend on how much of the task remains after one worker}
(Figure~\ref{fig:hero}). Eight Qwen3.8-27B workers gain 54\% on TB2.1 and 32\% on NL2RepoBench over a single worker, versus 19\% on both for GLM-5.3-Flash. The latter gains most (27\%) on the two-hour ProgramBench, 
where its single worker leaves the most undone.
These gains must first repay a \emph{swarm
debt}: coordination overhead that can put a one-worker swarm below the single-agent system.
(ii)~\textbf{More parallel activity does not necessarily yield more collective progress.} 
Pipelined verification, in which one agent checks a candidate \emph{while another keeps developing}, appears in under 9\% of tasks, and although agents often produce competing versions of the same file (up to 77\% of tasks), at most 21\% of tasks see an agent adopt the winner and build on it.
Lasting contributions concentrate in a few workers, with the largest holding 44--85\% of the surviving code.
(iii)~\textbf{Stronger-model communication guidance 
does not reliably make swarms better.} 
Guiding when and how to communicate lifts Qwen3.5-9B on the TB-Lite subset by about 27~pp (44.7 
$\xrightarrow{}$ 71.8 at four workers, Figure~\ref{fig:whenhow-tblite-01-performance}), 
but does little for Qwen3.8-27B and frontier swarms. 
(iv)~\textbf{Swarm organization often matters more than communication richness.} 
A shared workspace doubles GPT-6-Luna's ProgramBench score at eight workers (Section~\ref{sec:further-harness}), while restricting frontier swarms to PR-only communication changes reward by at most 3.1~pp on NL2RepoBench and ProgramBench (Section~\ref{sec:frontier-communication}).
Without explicit work delegation or stopping rules, workers race for the same work (a third of claims on TB2.1 and one-eighth on NL2RepoBench), and all runs hit the time limit. 
Ownership rules cut duplicate PRs, and a stopping vote cuts token usage by a third to a half at similar success (Section~\ref{sec:work-delegation}).
Larger swarms face further bottlenecks in merge and grading queues when tested on automated research tasks (Section~\ref{sec:autord}).
Together, these findings show that \emph{more workers and communication do not reliably yield better solutions}: how a swarm is organized (its harness, workspace, ownership, and stopping rules) often matters more than how its agents communicate. This motivates co-designing models' communication capabilities with swarm organization.

\section{Experimental Setup}
\label{sec:setup}
We introduce the experimental setup in this section.

\subsection{Models and Swarm Harnesses}
We evaluate two frontier models, GPT-6-Luna~\cite{openai2026gpt6} and GLM-5.3-Flash~\cite{zai2026glm53flash,glm5team2026glm5}, and two smaller open-weight models, Qwen3.8-27B~\cite{qwen2026qwen38} and Qwen3.5-9B~\cite{qwen2026qwen35,qwen3team2025qwen3}, spanning different capability levels. All models run in the Codex CLI coding agent~\cite{openai2025codexcli}.

\noindent \textbf{Swarm Harnesses.}\quad
A (decentralized) swarm harness supplies the communication and work-management mechanisms around each coding agent: workers operate asynchronously, discover and claim work, exchange findings, and contribute to a common solution without a permanent coordinator. 
Two harnesses are evaluated in this study:
\begin{itemize}[nosep,leftmargin=12pt]
    \item \textbf{Agensh.} The official harness~\cite{zhan2026agenshscalingorganizationalintelligence}, engineered for large swarms, combines peer messaging, a shared context Board, and Git-based contribution management. Each worker runs in its own container and workspace, develops on a private branch, and integrates through optimistic pull-request (PR) merges, retrying when \texttt{main} advances. Deterministic per-agent mini-router sidecars batch and select pending messages and events, and the Board limits context growth through message-length caps, claim expiration, deduplication, patch replacement, and per-agent read cursors.
    \item \textbf{\ours.} To reduce coordination overhead for less capable models~\citep{hu2026beyondmodel,niklaus2026harnessleaderboard}, we simplify Agensh's coordination and communication machinery to create \ours{}, addressing its limitations with weaker models (Section~\ref{sec:further-harness}). Specifically, in \ours, we (i)~replace Agensh's routers and Board lifecycle management with a bounded view of recent Board entries; (ii)~serialize merges, landing each verified PR head fast-forward-only rather than retrying; and (iii)~support \emph{shared-workspace} execution (one shared task container, a private Git worktree per worker) and \emph{separate-workspace} execution (one container per worker), enabling controlled study of workspace isolation; in both, workers develop on separate branches and integrate through PRs. \textbf{Please refer to Algorithm~\ref{alg:simswarm} in Appendix~\ref{app:algorithm} for the detailed design and worker loop.}
\end{itemize}



In both Agensh and \ours, agents can communicate through three channels: \emph{(i) PR} threads attached to code submissions, a swarm-wide \emph{(ii) Board} for plans, claims, findings, and updates, and \emph{(iii) Direct} messages between two agents. 
We ablate three nested communication configurations: \emph{PR-only}, \emph{PR + Board}, and \emph{Full} (PR + Board + Direct), each at swarm sizes $n{\in}\{1,4,8\}$. Agensh is our primary ablation harness for frontier models (Tables~\ref{tab:gpt6-configuration-results} and~\ref{tab:glm53-configuration-results}), and \ours{} for open-weight models (Tables~\ref{tab:qwen35-configuration-results} and~\ref{tab:qwen38-configuration-results}). 
For each model group, we evaluate all three configurations in the primary harness and only Full in the other. Since Agensh always 
isolates workers, we ablate workspace isolation only in \ours{}, comparing shared and separate workspaces under Full communication for both model groups.

\subsection{Adjusted-Horizon Accounting: Fair Swarm Evaluation under Limited Inference Capacity}
\label{sec:oss-fair-comp}
Under a fixed time budget, wall-clock time conflates agent behavior with serving conditions: queuing, batching, rate limits, and retries make inference latency vary with load. Wall-clock budgets therefore make comparisons across swarm sizes unfair, because serving load grows with swarm size. Inspired by \citet{xu2026deepseek}, we propose \textbf{adjusted-horizon accounting} for swarms.
The key idea is to charge each LLM call inside the swarm with a calculated reference cost \(C_{\mathrm{ref}}(p,q)\), which is interpolated/extrapolated from serial, non-competing requests as a function of its input length \(p\) and output length \(q\), in place of its load-dependent latency. Tool execution time is charged as recorded, since efficient tool use is part of the capability we evaluate. A session's adjusted time is its wall-clock time minus the per-agent average of these latency compensations. 
Unless otherwise specified, all experiments adopt this adjusted-time budget.

\begin{figure}[t]
    \centering
    \includegraphics[width=\linewidth]{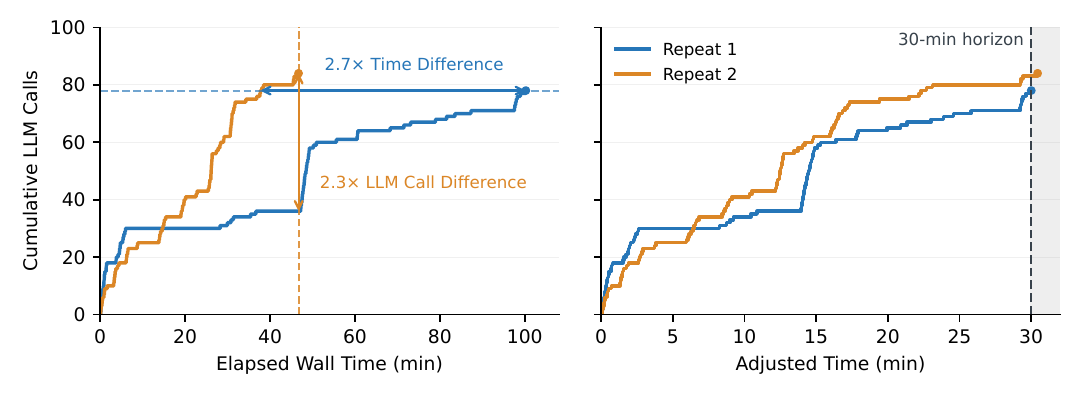}
    \vspace{-1em}
    \caption{\textbf{Adjusted-horizon accounting in practice.} Cumulative completed LLM calls for two Qwen3.8-27B SAS runs under different service pressure on NL2RepoBench's \texttt{pdfplumber-stable}, plotted against wall-clock time (left) and reconstructed adjusted time (right). Adjusted accounting brings the time scales closer. The dashed line in the right panel marks the 30-minute budget; shutdown overshoot is retained.}
    \label{fig:adjusted-time-trajectories}
    \vspace{-2em}
\end{figure}

Figure~\ref{fig:adjusted-time-trajectories} shows the effect on two Qwen3.8-27B SAS runs of the same NL2RepoBench task; using SAS avoids variability from multi-agent coordination. In wall-clock time, completing 78 calls takes 100.2 versus 37.7 minutes, a \(2.7\times\) difference. Our proposed adjusted-horizon accounting brings their time scales closer under the same 30-minute budget, while retaining variation from token lengths, tool execution, and agent behavior, so remaining differences reflect the agents rather than the serving load. Adjusted horizons thus compare swarms under standardized inference latency, not matched total token or monetary costs. 
\textbf{Please refer to Appendix~\ref{app:adjusted-horizon} for the rationale, formulation, and limitations of adjusted-horizon accounting.}

\begin{figure*}[t]
    \centering
    \includegraphics[width=\linewidth]{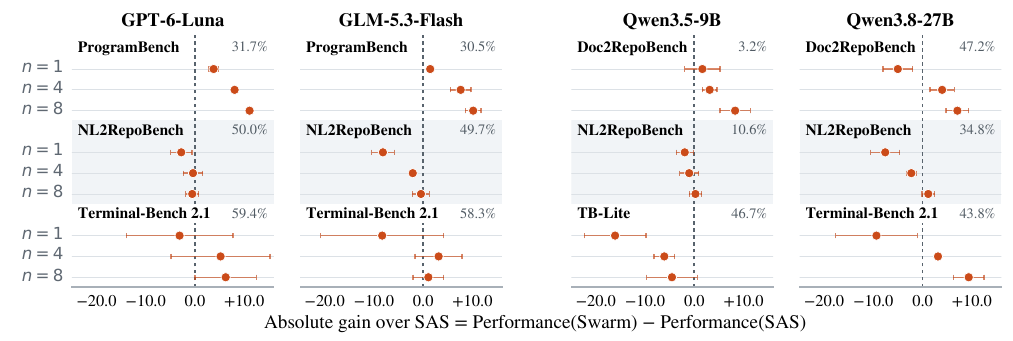}
    \caption{\textbf{Swarm performance over SAS.}  
    Full communication (PR + Board + Direct) against the same-model single-agent system (SAS), whose mean reward appears above each benchmark's rows. Frontier swarms (left) use Agensh and open-weight swarms (right) use \ours{}, each with separate workspaces. Points show differences in mean reward across three runs, in percentage points; whiskers show one standard deviation of the swarm reward across runs, with the SAS mean held fixed. Dotted lines mark parity with SAS. Tables~\ref{tab:gpt6-configuration-results}--\ref{tab:qwen38-configuration-results} in Appendices~\ref{app:frontier} and~\ref{app:oss} report the full results.}
    \label{fig:swarm-vs-sas}
\end{figure*}

\subsection{Evaluation and Benchmarks}

We focus on a \textbf{limited-task-horizon setting}, evaluating the solution produced within a prescribed time budget, which reflects practical compute budgets.
All experiments use \textbf{adjusted horizons}. We evaluate five benchmarks spanning program reconstruction, repository construction, and terminal tasks, with horizons from 15 minutes to two hours (Appendix~\ref{app:benchmarks} details task selection and lists all tasks):
\begin{itemize}[nosep,leftmargin=12pt]
    \item \textbf{ProgramBench}~\cite{yang2026programbench}.
    Agents reconstruct a program from its documentation and a reference executable, with implementations evaluated through behavioral tests. We select the 32 most challenging tasks and allocate a two-hour adjusted horizon per task.

    \item \textbf{NL2RepoBench}~\cite{ding2025nl2repobench}.
    Agents construct a complete Python repository from natural-language requirements, including its implementation and package structure. To mitigate leakage via permitted web access, we construct a verified offline subset of 77/104 tasks (see Appendix~\ref{app:benchmarks} for the full pipeline to construct the offline dataset), with a 30-minute adjusted horizon per task.

    \item \textbf{Doc2RepoBench}~\cite{chen2026beyondswe}.
    BeyondSWE's document-to-repository track requires agents to build a functional repository from a detailed specification. We test all 50 tasks, each with a 30-minute adjusted horizon.

    \item \textbf{Terminal-Bench 2.1 (TB2.1)}~\cite{merrill2026terminalbench,buchanan2026terminalbench21}. Agents solve diverse terminal-based tasks involving software development, debugging, and system administration. We select 32 tasks based on official container timeouts, excluding the two longest-running tasks. Each task receives 50\% of its official timeout (15--30 minutes).


    \item \textbf{Terminal-Bench Lite (TB-Lite)}~\cite{openthoughts2026tblite}. Agents solve lightweight terminal-based tasks. We select 44 tasks with official agent timeouts exceeding 20 minutes and allocate 50\% of each task's official timeout (15 or 30 minutes).
    
\end{itemize}

We evaluate frontier swarms on ProgramBench, NL2RepoBench, and TB2.1, and open-weight swarms on capability-matched benchmarks: NL2RepoBench and Doc2RepoBench for both Qwen3.5-9B and Qwen3.8-27B, plus TB-Lite for Qwen3.5-9B and TB2.1 for Qwen3.8-27B. We report official task rewards as mean~\(\pm\)~standard deviation across three runs, 
comparing swarms against single-agent systems (SAS) using the same model in Codex CLI without the swarm harness. We report differences on a single benchmark in percentage points (pp) and averages over benchmarks or configurations as relative change.

\providecommand{\srirm}[1]{{\color{gray}#1}}
\section{When Do Swarms Beat a Single Agent?}
\label{sec:swarm-vs-sas}
\label{sec:frontier}

This section addresses our first key research question: \textbf{when do swarms outperform a single agent}, and how does this depend on the task characteristics, workers' capability, and available communication channels? We compare swarms of $n{\in}\{1,4,8\}$ workers against the same-model single-agent system (SAS) for frontier~(Section~\ref{sec:frontier-harness}) and open-weight models~(Section~\ref{sec:oss-vs-sas}), then vary which communication channels are available~(Section~\ref{sec:frontier-communication}). 


\subsection{Frontier Swarms vs.\ SAS}
\label{sec:frontier-harness}
Figure~\ref{fig:swarm-vs-sas} (left two panels) shows the performance gap between frontier-model (GPT-6-Luna and GLM-5.3-Flash) swarms (under Agensh) and their single-agent counterparts.

\textbf{Coordination introduces a \emph{swarm debt}.}\quad
At $n{=}1$, a swarm harness can underperform SAS with the same model. We call this gap \emph{\textbf{swarm debt}}: the overhead of operating within a swarm harness before parallel workers provide any benefit -- additional swarm tools and communication requirements may confuse the agent or consume turns and context on unnecessary coordination. In our case, one source of execution overhead is the pause after each agent turn to receive communication and coordination updates, which slows immediate progress but helps agents track the whole swarm's state. 
For both frontier models, a single Agensh agent falls below SAS on NL2RepoBench and TB2.1 by up to 8.3~pp. On ProgramBench, however, it exceeds SAS. A possible explanation is that Agensh keeps the agent working longer and making more model calls, whereas SAS often ends before the adjusted-time budget (Appendix~\ref{app:frontier}).

\textbf{Whether more agents repay the debt depends on the task.}\quad
On ProgramBench, Agensh's advantage over SAS grows to about 10~pp at $n{=}8$ for both models (Tables~\ref{tab:gpt6-configuration-results} and~\ref{tab:glm53-configuration-results} in Appendix~\ref{app:frontier}). Going from four to eight workers improves mean reward on 25 of 32 ProgramBench tasks for GPT-6-Luna and 23 of 32 for GLM-5.3-Flash (Figure~\ref{fig:frontier-task-outcomes}). On NL2RepoBench, Agensh never exceeds SAS, and eight agents add little over four. On TB2.1, gains emerge at $n{=}4$ but then plateau; under best-of-three, swarming hurts for GLM-5.3-Flash (Appendix~\ref{app:frontier}). These limits coincide with concentrated contributions: the largest worker accounts for 44\% to 85\% of retained-file credit (Section~\ref{sec:frontier-analysis-swarm-behavior}).
Swarms thus benefit most when a task leaves enough useful work for additional agents. 

\begin{figure*}[t]
    \centering
    \includegraphics[width=\linewidth]{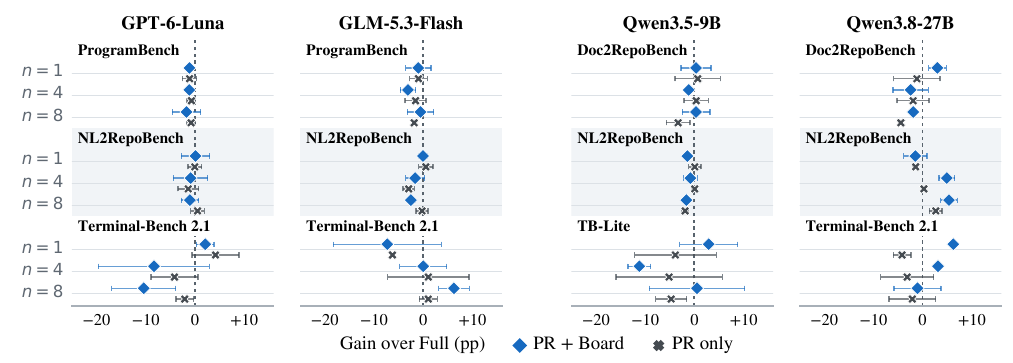}
    \caption{\textbf{Effect of restricting communication channels.} PR + Board and PR-only relative to Full communication at the same model, benchmark, and swarm size. Frontier swarms (left) use Agensh and open-weight swarms (right) use \ours{}, each with separate workspaces. The terminal benchmark is TB-Lite for Qwen3.5-9B and TB2.1 for the other models. Points show differences in mean reward across three runs, in percentage points; whiskers show one standard deviation of the plotted reward across runs, with the Full mean held fixed. Dotted lines mark parity with Full. 
    }
    \label{fig:channel-ablation}
\end{figure*}

\subsection{Open-Weight Swarms vs.\ SAS}
\label{sec:oss-vs-sas}

Figure~\ref{fig:swarm-vs-sas} (right two panels) shows the performance gap between open-weight-model (Qwen3.5-9B and Qwen3.8-27B) swarms (with \ours) and single-agent counterparts.

\textbf{Qwen3.8-27B repays its swarm debt and keeps scaling.}\quad
With one agent, Qwen3.8-27B scores 5.0 to 9.4~pp below SAS across benchmarks. Unlike frontier swarms, which gain little beyond four agents except on ProgramBench (Section~\ref{sec:frontier-harness}), it keeps improving from four to eight agents on all three benchmarks. By $n{=}8$, it exceeds SAS by 9.4~pp on TB2.1, 7.1~pp on Doc2RepoBench, and 1.2~pp on NL2RepoBench. Its TB2.1 gain exceeds frontier Agensh's maximum of 6.2~pp, consistent with greater room for improvement from a lower SAS baseline. NL2RepoBench remains the hardest debt to repay: an initial deficit of 7.6~pp leaves eight workers only slightly ahead of SAS. Averaged across benchmarks, performance moves from 18\% below SAS at $n{=}1$ to 13\% above it at $n{=}8$, suggesting sufficient coordination capability alongside room for peers to contribute.
These results suggest that Qwen3.8-27B is capable of communicating and coordinating productively within a decentralized agent swarm.

\textbf{Qwen3.5-9B rarely repays its debt.}\quad
On NL2RepoBench, Qwen3.5-9B starts 2.0~pp below SAS and reaches only 0.2~pp above it at $n{=}8$. On TB-Lite, its deficit shrinks from 16.1~pp at $n{=}1$ to 4.6~pp at $n{=}8$ but never closes. Across these benchmarks, performance moves from 26\% below SAS to 4\% below. Doc2RepoBench gains reach 8.3~pp, but mainly reflect better delivery: SAS scores only 3.2, with 117 of 150 runs submitting only the starter scaffold because of confusion over workspace and main-branch instructions. Nonzero-reward runs increase from 14 to 22 to 41 of 150 at $n{=}1$, $n{=}4$, and $n{=}8$, while their mean reward remains similar between four and eight workers (43.3\% versus 42.1\%). 
These results suggest that effective communication depends on model capability: a model that struggles to determine how to solve a task may also struggle to coordinate with peers toward a solution. Section~\ref{sec:whenhow-communication-assistance} tests whether stronger-model guidance can help.


\subsection{How Does Communication Channel Availability Influence Swarms?}
\label{sec:frontier-communication}

As shown in Figure~\ref{fig:channel-ablation}, we ablate three nested configurations with increasing support for timely communication (\emph{PR-only}, \emph{PR + Board}, and \emph{Full}) at $n{\in}\{1,4,8\}$, using \ours{} for open-weight models and Agensh for frontier models.

\textbf{Frontier swarms barely need timely communication channels beyond \emph{PRs}.}\quad
Surprisingly, \emph{PR-only} and \emph{PR + Board} remain within 3.1~pp of \emph{Full} on NL2RepoBench and ProgramBench at every swarm size. TB2.1 shows larger, model-dependent effects: GPT-6-Luna's \emph{PR + Board} underperforms \emph{Full} by 8.3 and 10.4~pp at $n{=}4$ and $n{=}8$, whereas GLM-5.3-Flash's restricted configurations underperform \emph{Full} by 6.3--7.3~pp at $n{=}1$ but match or exceed it at larger sizes. \emph{PR + Board} even surpasses \emph{Full} by 6.2~pp at $n{=}8$. These results are noisy, with standard deviations up to 12.5~pp; only the reported $n{=}8$ differences exceed one standard deviation of both configurations. The \emph{Board} thus has little effect outside TB2.1 despite carrying substantial frontier-agent traffic in \ours{} (Figure~\ref{fig:frontier-communication-channels} in Appendix~\ref{app:frontier}). 
One possible explanation is that agents coordinate mainly through PRs: In Agensh Full, PR/issue interactions account for the largest recorded channel count at $n{=}8$ across all three benchmarks (Appendix~\ref{app:frontier}). 
Overall, access to more timely channels does not consistently translate into higher task reward for capable frontier swarms.

\textbf{For open-weight small models, additional channels help most when models can use them effectively.}\quad
For Qwen3.8-27B, \emph{PR-only} never achieves the highest mean reward, and adding the \emph{Board} at $n{=}8$ improves performance on all three benchmarks. \emph{Direct} messages help less consistently: \emph{PR + Board} outperforms \emph{Full} on NL2RepoBench by 4.9 and 5.4~pp at $n{=}4$ and $n{=}8$, the only points right of zero beyond one standard deviation in Figure~\ref{fig:channel-ablation}. Although 94.1\% of 27B \emph{Full} sessions contain a directed message, only 45.3\% contain a reply within two minutes (Appendix~\ref{sec:oss-communication-behavior}), suggesting direct messages may cost turns without yielding exchanges. Qwen3.5-9B shows no consistent benefit from richer channels: \emph{PR-only} leads in four of nine settings, with each advantage within one standard deviation of the runner-up. Their behavioral responses also differ. At $n{=}8$, restricting \emph{Full} to \emph{PR-only} increases sessions with cross-author PR discussion from 17.8\% to 44.6\% for 27B, but produces no comparable increase for 9B (22.5\% versus 20.9\%; Appendix~\ref{sec:oss-communication-behavior}). Thus, channel restrictions can redirect an existing willingness to communicate, whereas weaker models with limited communication capability struggle to adapt to the remaining channels.

\section{Anticipated Edges of Swarms: Do They Really Exist?}
\label{sec:oss-analysis-swarm-behavior}\label{sec:frontier-analysis-swarm-behavior}


\begin{figure}[h]
    \centering
    \includegraphics[width=1\linewidth]{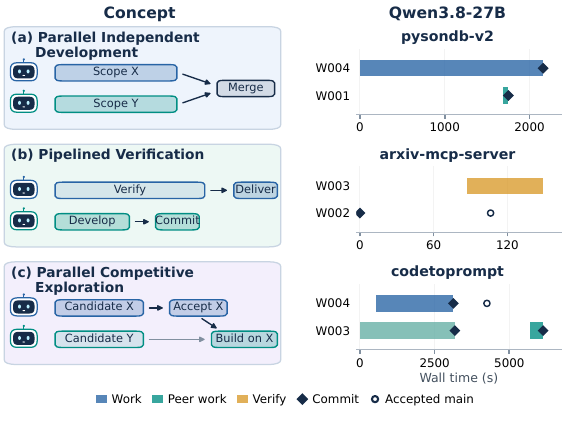}
    \vspace{-1.5em}
    \caption{\textbf{Three anticipated (left) and observed (right) edges of agent swarms,} compared to single-agent systems. \emph{(a) Parallel Independent Development:} agents develop disjoint scopes concurrently and merge their contributions; \emph{(b) Pipelined Verification:} one agent verifies while another advances development; and \emph{(c) Parallel Competitive Exploration:} agents explore competing candidates, then adopt an accepted solution and build upon it.
    }
    \label{fig:oss-three-anticipated-edges}
    \vspace{-1em}
\end{figure}

\begin{figure*}[t]
    \centering
    \includegraphics[width=0.95\linewidth]{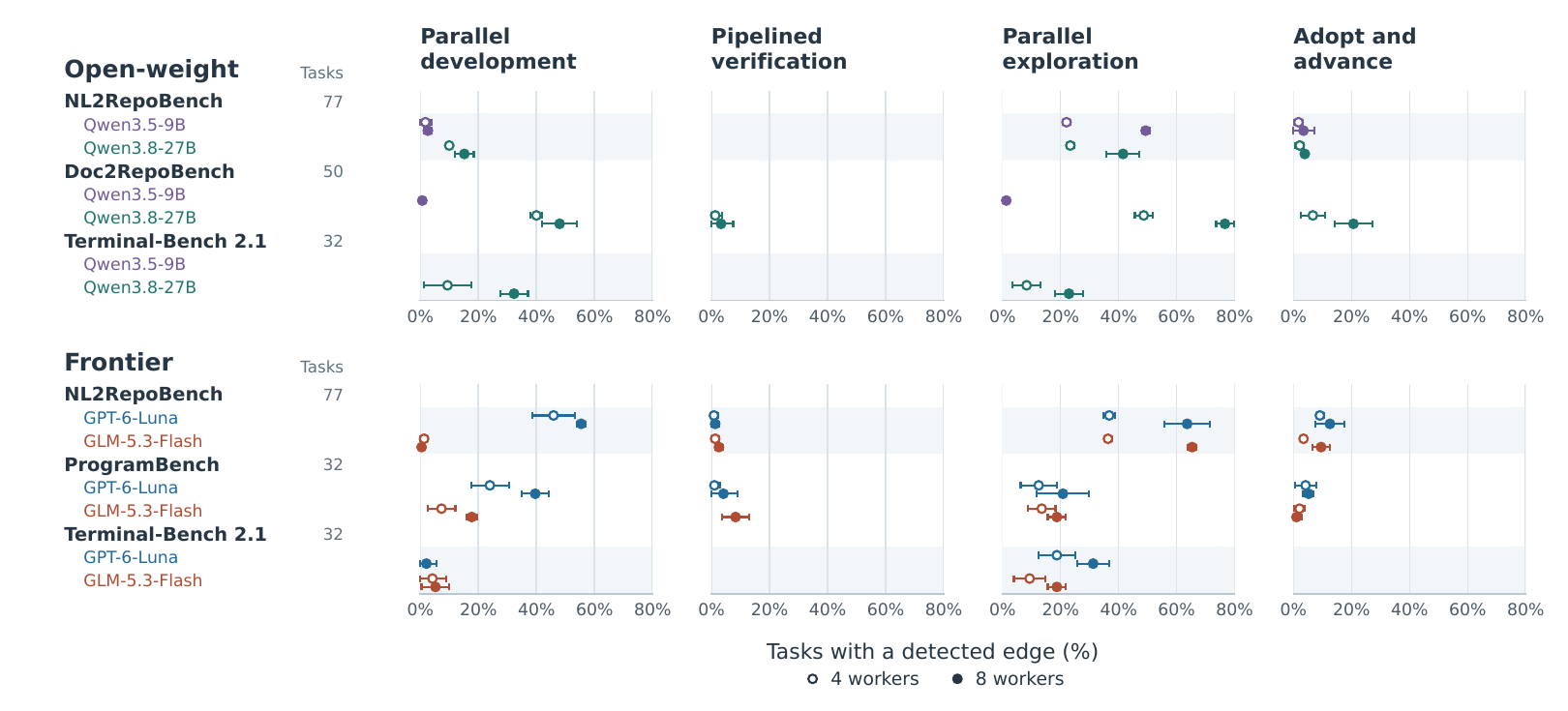}
    \vspace{-0.5em}
    \caption{\textbf{Anticipated edges across all four models, detected with the same rules.} Share of tasks (over three runs) with at least one detected instance of each edge, for open-weight (top) and frontier (bottom) swarms at $n{=}4$ (open markers) and $n{=}8$ (filled). \emph{Parallel development}: concurrent edits to disjoint files, both retained. \emph{Pipelined verification}: a successful check overlapping a peer's retained progress. 
    \emph{Parallel competitive exploration}: decomposed into \emph{Parallel exploration} (competing versions of the same file) followed by subsequent \emph{Adopt and advance} (the agent behind the losing version continues from the accepted one and delivers further work). 
    Qwen3.5-9B is evaluated on TB-Lite rather than TB2.1. All swarms run \ours in separate workspaces, ensuring both model families are compared under identical conditions. A task counts once per trial if it has at least one qualifying instance. Appendix~\ref{app:edges} gives the detection rules for each behavioral pattern. 
    }
    \label{fig:edges-same-metrics}
    \vspace{-0.5em}
\end{figure*}

We examine whether the three anticipated coordination patterns illustrated in Figure~\ref{fig:oss-three-anticipated-edges} occur in execution histories, using deterministic detection rules (see Appendix~\ref{app:edges} for definitions and detection rules). Figure~\ref{fig:edges-same-metrics} reports the fraction of tasks containing at least one instance of each pattern.


\textbf{Parallel development requires capability, but capability alone does not predict it.}\quad
We detect parallel development in 40\% to 48\% of Qwen3.8-27B's Doc2RepoBench tasks and 46\% to 55\% of GPT-6-Luna's NL2RepoBench tasks, with rates increasing from $n{=}4$ to $n{=}8$ in most settings. It remains rare for Qwen3.5-9B (at most 3\%). 
GLM-5.3-Flash also rarely develops in parallel on NL2RepoBench (at most 1.3\%).
On the shorter TB2.1 tasks, frontier swarms show little parallel development (at most 5\%), whereas Qwen3.8-27B reaches 32\% at $n{=}8$. 
Parallel activity does not guarantee better outcomes: GPT-6-Luna exhibits parallelism on roughly half of NL2RepoBench tasks, yet its separate-workspace \ours{} swarms score at most 1.9~pp above SAS there (Table~\ref{tab:gpt6-configuration-results}). 


\textbf{Pipelined verification is rare, and exploration seldom yields shared progress.}\quad
Under our strict concurrency criterion, pipelined verification is undetected for Qwen3.5-9B and rare for Qwen3.8-27B; the maximum across all evaluated settings is 8.3\% (GLM-5.3-Flash, ProgramBench, n=8). It is worth noting that this metric captures verification \emph{overlapping a peer’s ongoing development} or integration, rather than peer verification in general, which occurs more often.
Competing file versions appear in up to 77\% of Qwen3.8-27B's Doc2RepoBench tasks and 36\% to 65\% of frontier models' NL2RepoBench tasks. Yet adoption followed by further retained work from the competing agent occurs in at most 21\% and 13\% of tasks, respectively, and never on TB2.1. 

\textbf{Many active workers, few lasting contributors.}\quad
Despite 81\% to 96\% effective worker activity, only 19\% to 86\% of workers contribute code to the final solution. This share falls from $n{=}4$ to $n{=}8$ in every setting, including from 31\% to 19\% for GLM-5.3-Flash on TB2.1 (Figure~\ref{fig:frontier-contribution-metrics}). The largest contributor holds 44\% to 85\% of retained-file credit. Merged PRs show the same pattern: only 38\% of source-writing PRs supply a final file. Increasing $n$ from four to eight raises the number of credited PR authors from 3.3 to 5.5 on NL2RepoBench and from 3.7 to 7.1 on ProgramBench (Figure~\ref{fig:merged-pr-source-retention}, middle row), yet the largest author still holds 68\% to 91\% of measured lasting credit (bottom row). Thus, broader activity does not produce evenly distributed contributions.
\textbf{See Appendix~\ref{app:frontier-contributions} for more details.}

\textbf{Summary.}\quad
The anticipated edges exist, but emerge unevenly. Parallel development is common when capable agents have separable work, while verification and adoption followed by further progress remain rare. Together with concentrated lasting contributions, these patterns suggest two bottlenecks to swarm scaling: how much useful work a task allows agents to divide, and how effectively they coordinate and integrate their contributions (Section~\ref{sec:frontier-harness}).

\section{Capable Models as Communication Proxies: Is Communication a REAL Bottleneck for Swarms?}
\label{sec:whenhow-communication-assistance}


Inspired by smaller agents consulting larger models for decision and execution assistance~\cite{anthropic2026advisor,shi2026edgewise}, we use larger models as communication proxies to explore how much swarm communication can improve and whether these improvements translate into better task performance. 
We interpret these interventions as larger-model assistance, since their messages can provide task-level guidance in addition to coordination solely.
Specifically, we consider three forms of assistance:
\begin{itemize}[nosep,leftmargin=12pt]
    \item \textbf{\textsc{When}.}
    GPT-6-Luna gives a yes/no recommendation on whether to communicate after each successful tool execution. The worker decides whether to follow the recommendation.
    \item \textbf{\textsc{How}.} 
    When a worker attempts to communicate, GPT-6.1-Sol automatically \emph{takes over the communication step}, selecting tools, recipients, and message content for up to three actions in one planning call. 
    \item \textbf{\textsc{When+How}.}
    A positive \textbf{\textsc{When}} decision (i.e., to communicate) directly invokes \textbf{\textsc{How}} to perform the communication.
\end{itemize}

We compare \ours{} (Native) with these variants using Qwen3.5-9B and Qwen3.8-27B with \emph{Full} communication at $n{\in}\{4,8\}$. 
All other experimental settings follow Section~\ref{sec:setup}, except that TB-Lite uses a fixed 40-task subset across all conditions, as detailed in Appendix~\ref{app:whenhow-setup}.
Advisor inference is charged using the primary model's reference-cost calibration (Section~\ref{sec:oss-fair-comp}).

\begin{figure}[t]
    \centering
    \includegraphics[width=\linewidth]{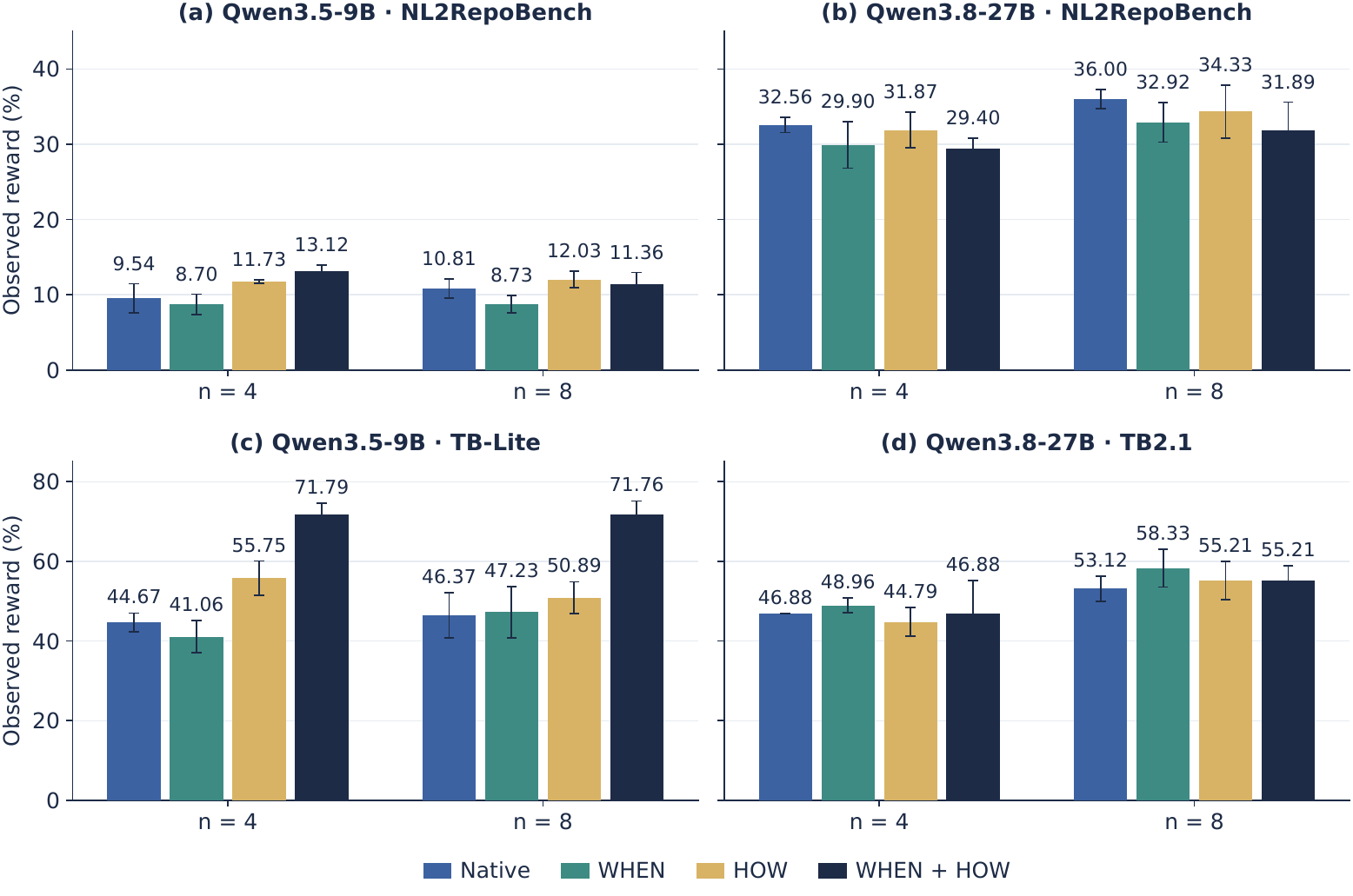}
    \caption{\textbf{Results of \ours{} with larger-model communication assistance.}
    \emph{WHEN:} GPT-6-Luna recommends whether to communicate after each successful tool execution.
    \emph{HOW:} GPT-6.1-Sol selects communication tools, recipients, and message content. Bars show mean reward over three runs; whiskers show one standard deviation.}
    \label{fig:whenhow-tblite-01-performance}
    \vspace{-1em}
\end{figure}



\textbf{Communication assistance produces substantial but uneven gains.}
As shown in Figure~\ref{fig:whenhow-tblite-01-performance}, the largest gains occur for Qwen3.5-9B on TB-Lite. \textsc{When+How} reaches 71.8\% at both $n{=}4$ and $n{=}8$, compared with Native's 44.7\% and 46.4\%, gains of 27.1 and 25.4~pp. On NL2RepoBench, joint assistance raises the 9B model's reward from 9.5\% to 13.1\% at $n{=}4$, but provides only a small gain at $n{=}8$ (10.8\% to 11.4\%), where \textsc{How} performs best at 12.0\%.

Qwen3.8-27B benefits less consistently: all assisted variants underperform Native on NL2RepoBench, while \textsc{When} improves TB2.1 reward from 46.9\% to 49.0\% at $n{=}4$ and from 53.1\% to 58.3\% at $n{=}8$. These limited gains may partly reflect competition for time: \emph{communication assistance competes for budget} that already active workers could spend on task reasoning and execution. Appendix~\ref{app:whenhow-time-composition} examines this trade-off through worker-time analysis and ablations that discount communication inference costs.

\begin{figure}[t]
    \centering
    \includegraphics[width=\linewidth]{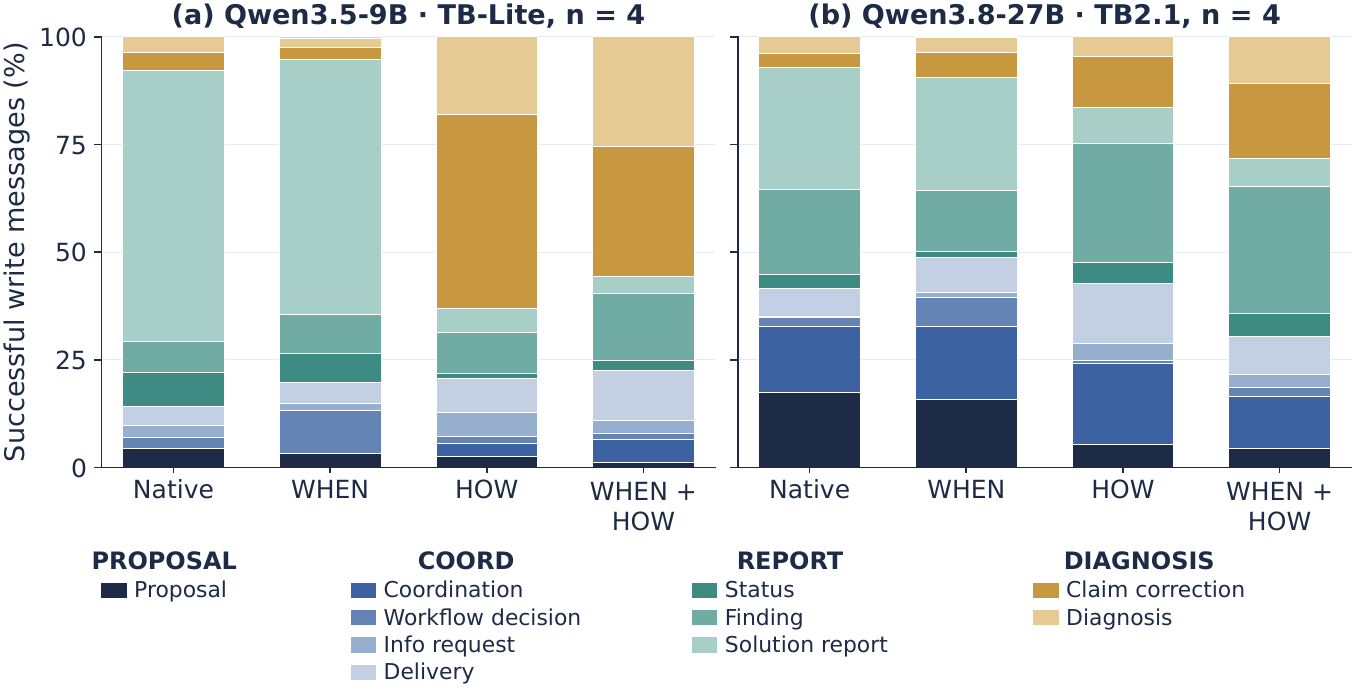}
    \caption{\textbf{Communication distribution under Native and assisted variants at $n{=}4$, classified by GPT-6-Luna.}
    \emph{PROPOSAL:} Proposed technical approaches.
    \emph{COORD:} Work coordination, information requests, workflow decisions, and delivery.
    \emph{REPORT:} Progress, findings, and existing solutions.
    \emph{DIAGNOSIS:} Claim corrections and concrete defect diagnosis.
    Bars show proportions of successful communication writes; shades distinguish subclasses.}
    \label{fig:whenhow-tblite-06a-message-functions}
    \vspace{-0em}
\end{figure}

\textbf{Content assistance shifts communication toward correction and diagnosis.}
We classify successful communication writes using GPT-6-Luna and a fixed taxonomy. Figure~\ref{fig:whenhow-tblite-06a-message-functions} compares Qwen3.5-9B on TB-Lite and Qwen3.8-27B on TB2.1 at $n{=}4$. For 9B, communication shifts from reporting (\textsc{Report}: 78.0\% under Native) toward correction and diagnosis (\textsc{Diagnosis}: 63.0\% under \textsc{How} and 55.5\% under \textsc{When+How}). The shift is smaller for 27B, whose \textsc{Diagnosis} share rises from 7.2\% to 16.3\% and 28.2\%, respectively. Joint assistance also increases successful writes from 245 to 4,012 for 9B and from 612 to 1,490 for 27B. Assistance thus changes both communication volume and function, although these labels do not verify diagnoses or establish their contribution to task reward.
Refer to Appendix~\ref{app:whenhow-comm-quality} for more detailed analysis.

\begin{figure}[t]
    \centering
    \includegraphics[width=\linewidth]{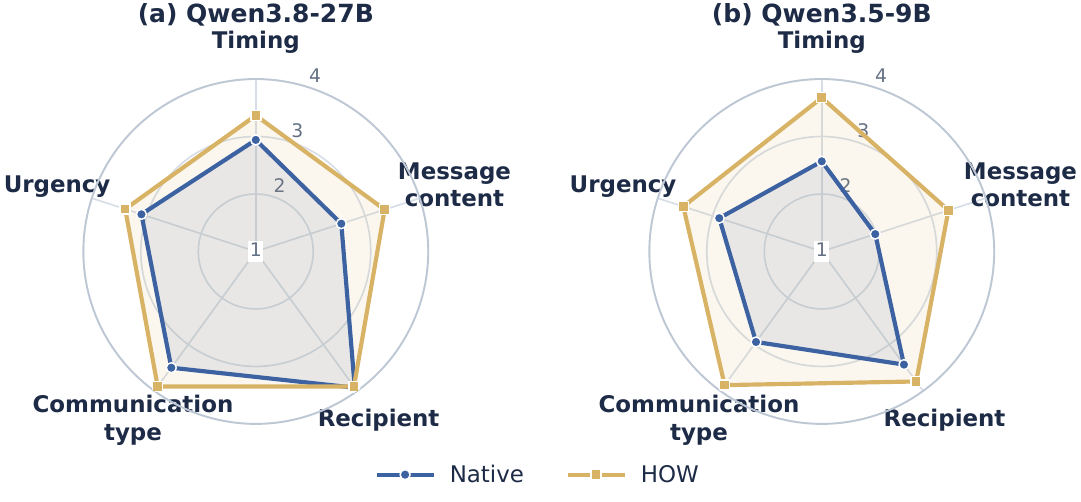}
    \caption{\textbf{Communication quality of \ours{} on NL2RepoBench with native messaging (Native) and messages composed by GPT-6.1-Sol (\textsc{How}).}
    GPT-6.1-Sol also scores communication actions on five dimensions using recorded swarm progress before each action at $n{=}8$.
    Scores range from 0 to 4; radial axes start at 1. Higher is better.}
    \label{fig:whenhow-communication-quality}
\end{figure}

\textbf{Higher communication scores do not guarantee higher task reward.}
We compare Native and \textsc{How}'s communication quality on NL2RepoBench at $n{=}8$. GPT-6.1-Sol evaluates outgoing communication actions on \emph{timing}, \emph{content}, \emph{recipient}, \emph{communication type}, and \emph{urgency}. The judge receives the task goal and recorded swarm progress preceding each action. 19,886 valid judge scores are retained and shown in Figure~\ref{fig:whenhow-communication-quality}. See Appendix~\ref{app:whenhow-comm-quality} for details.

Figure~\ref{fig:whenhow-communication-quality} shows larger improvements for 9B: content scores rise from 2.0 to 3.3, timing from 2.6 to 3.7, and communication type from 3.0 to 3.9. For 27B, content improves from 2.6 to 3.4 and timing from 2.9 to 3.4, while recipient scores remain unchanged (3.9). These ratings suggest greater communication headroom for the smaller model. Yet \textsc{How} underperforms Native on NL2RepoBench for 27B despite its higher communication scores. 
Translating better communication into better task performance therefore remains a distinct challenge for swarm design.


\begin{figure}[t]
    \centering
    \includegraphics[width=\linewidth]{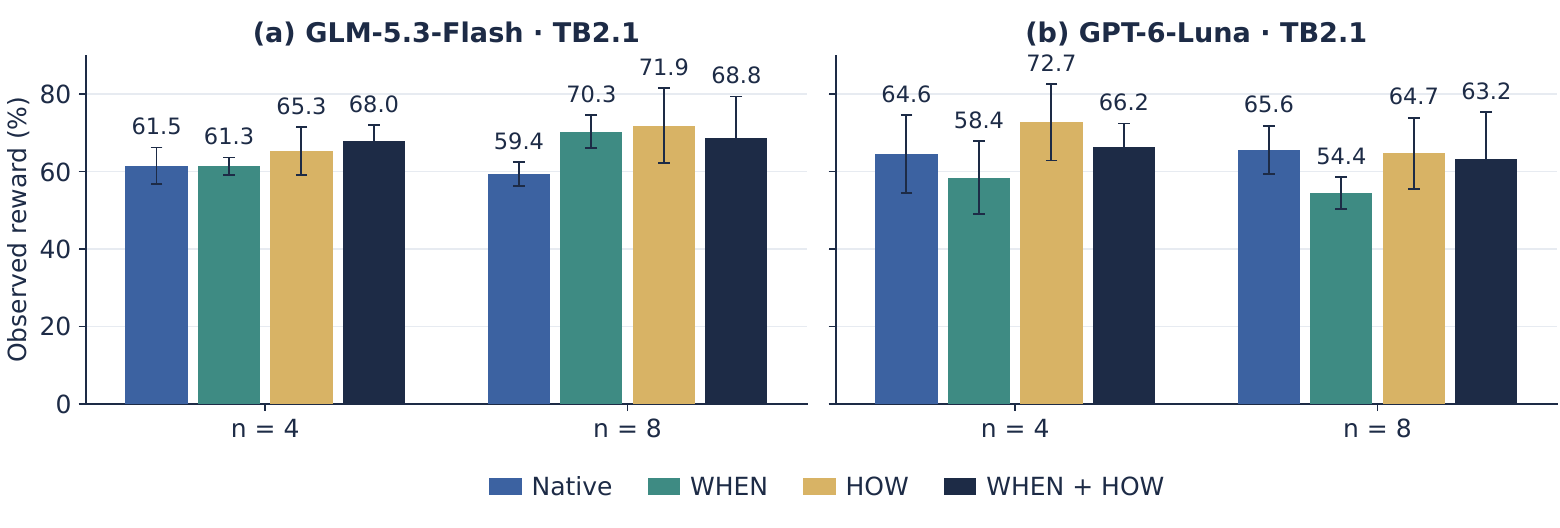}
    \vspace{-1em}
    \caption{\textbf{Assistance provides no consistent benefit for frontier swarms.}  Results of Agensh with stronger-model (GPT-6.1-Sol) communication assistance. Native is the Agensh Full result from Tables~\ref{tab:gpt6-configuration-results}--\ref{tab:glm53-configuration-results}. Whiskers show the sample standard deviation across the three trial means.}
    \label{fig:frontier-whenhow}
    \vspace{-1em}
\end{figure}


\textbf{Does communication assistance help frontier swarms?}\quad
We evaluate \textsc{When}, \textsc{How}, and \textsc{When+How} with frontier models in Agensh  on TB2.1, using GPT-6.1-Sol to guide both communication timing and execution (Figure~\ref{fig:frontier-whenhow}). 
Assistance provides uneven gains. At $n{=}8$, all three variants improve on Native for GLM-5.3-Flash, with \textsc{How} reaching 71.9\% versus Native's 59.4\%, while all three score below Native for GPT-6-Luna. At $n{=}4$, \textsc{How} reaches 72.7\% for GPT-6-Luna versus Native's 64.6\%. 
Frontier models may already make adequate communication decisions, leaving external guidance to consume time without adding enough useful information to compensate for its cost.

\textbf{Self-addressed messages reveal a potential shortcut.}
For Qwen3.5-9B on TB-Lite, GPT-6.1-Sol produces 729 self-addressed direct-message attempts under \textsc{How} and \textsc{When+How}, representing 19.0\% of direct-message attempts across $n{\in}\{4,8\}$. Such messages could relay stronger-model reasoning directly to the requesting worker, extending the proxy's role beyond coordination among peers. All identified attempts are rejected before delivery and therefore do not demonstrate successful use of this shortcut. Nevertheless, even messages delivered to peers can contain substantive solution guidance. The observed gains thus demonstrate the value of larger-model assistance without isolating improved communication from access to stronger problem-solving capabilities. 

\providecommand{\srirm}[1]{{\color{gray}#1}}

\section{Swarm Design Beyond Communication}
\label{sec:further-analysis}
Sections~\ref{sec:frontier-communication} and~\ref{sec:whenhow-communication-assistance} suggest that communication is often not the main lever: restricting channels changes frontier swarms' reward little, and even stronger-model guidance helps unevenly. 
Section~\ref{sec:oss-analysis-swarm-behavior} instead suggests that the bottlenecks lie in how agents divide work and integrate their contributions.
This section asks whether changing how a swarm is organized acts on these bottlenecks: Section~\ref{sec:further-harness} varies the harness and workspace, which set a swarm's overhead and where separate work is integrated, and Section~\ref{sec:work-delegation} adds explicit rules for who does what and when the swarm stops. 
These organizational choices can shift reward far more than restricting channels does and substantially reduce token cost, although no single choice is best everywhere.

\subsection{Harness Design Simplicity and Workspace Isolation}
\label{sec:further-harness}

\begin{figure}[t]
    \centering
    \includegraphics[width=\linewidth]{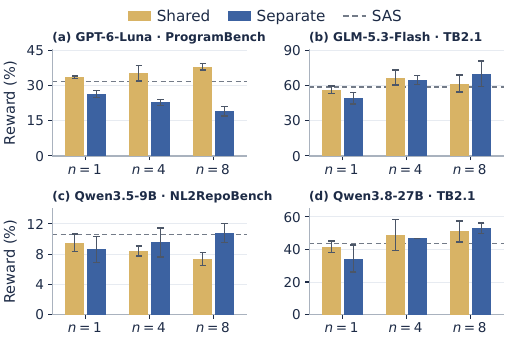}
    \caption{\textbf{A shared workspace often lowers swarm debt, but does not guarantee better scaling.}
    Selected comparisons of Shared and Separate workspaces in \ours.
    Shared workspace starts higher at $n{=}1$ in these examples and remains ahead on ProgramBench, but Separate workspace overtakes it in mean reward at $n{=}8$ in the other panels.}
    \label{fig:workspace-isolation}
\end{figure}

\textbf{A simpler harness suffices except for long-horizon tasks.}\quad
Tables~\ref{tab:gpt6-configuration-results} to~\ref{tab:qwen38-configuration-results} show that, at $n{=}8$, \ours{} matches or exceeds Agensh on every open-weight benchmark. Qwen3.8-27B improves over SAS by 13\% with \ours{} versus 1\% with Agensh, while Qwen3.5-9B scores at most 1.1 on NL2RepoBench or Doc2RepoBench
with Agensh. For open-weight models, Agensh's advantages are concentrated on short terminal tasks at smaller swarm sizes. For frontier models with separate workspaces, \ours{} also outperforms Agensh on NL2RepoBench and TB2.1 at $n{\in}\{4,8\}$. On ProgramBench, however, its performance declines as agents are added, trailing Agensh by 23.7~pp for GPT-6-Luna and 15.0~pp for GLM-5.3-Flash at $n{=}8$. 
Because a shared workspace reverses this decline (Figure~\ref{fig:workspace-isolation}) while communication histories still grow, integrating separate work may be the main bottleneck.

\textbf{A shared workspace often lowers swarm debt, but does not guarantee better scaling.}
Shared workspaces start higher at $n{=}1$ in 8 of 12 model--benchmark settings: for GLM-5.3-Flash on TB2.1, the deficit to SAS falls from 9.4 to 2.1~pp (Figure~\ref{fig:workspace-isolation}).
Sharing also helps on ProgramBench, where integrating contributions is challenging: GPT-6-Luna reaches 37.9\% versus 19.1\% with separate workspaces at $n{=}8$.
However, Separate overtakes Shared as swarms grow for GLM-5.3-Flash and Qwen3.8-27B on TB2.1 and Qwen3.5-9B on NL2RepoBench (Figure~\ref{fig:workspace-isolation}b-d), reaching 69.8\% versus 61.5\% for GLM-5.3-Flash at $n{=}8$.
One possible explanation is that isolation reduces contention over workspace resources and conflicting commands, allowing larger swarms to sustain useful work despite higher initial coordination costs.

\begin{figure*}[t]
  \centering
  \includegraphics[width=0.9\textwidth]{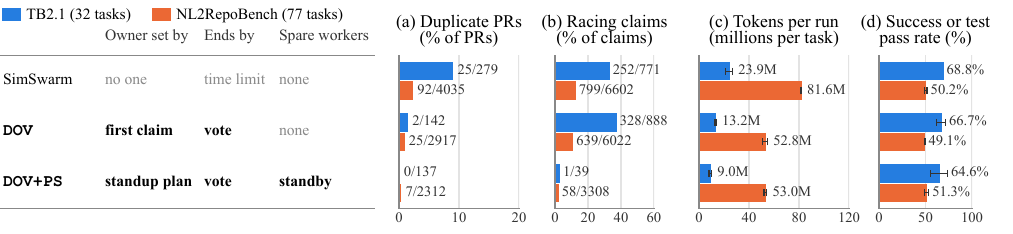}
  \caption{\textbf{Work delegation cuts tokens per run at similar success, and standup planning removes most claim races.} Four GPT-6-Luna workers on 32 TB2.1 tasks (blue) and 77 NL2RepoBench tasks (orange), three rounds each. \textbf{\texttt{DOV}} combines faster DM delivery (\textbf{\texttt{D}}), ownership by the first claimer (\textbf{\texttt{O}}), and completion voting (\textbf{\texttt{V}}); \textbf{\texttt{DOV+PS}} adds standup planning (\textbf{\texttt{P}}) and standby workers (\textbf{\texttt{S}}). Dark table entries differ from \ours{}. On NL2RepoBench, only one of the 231 standup plans put workers on standby. (a) Duplicate PRs as a share of all PRs, including PRs opened automatically when a worker integrates its branch. (b) Racing claims as a share of submitted claims. A racing claim repeats another worker's claim before that claim reached it; for \textbf{\texttt{DOV+PS}}, only claims outside the standup plan count. Labels in (a) and (b) give counts. (c) Input-plus-output tokens per run, summed over workers. (d) Task success on TB2.1 and test pass rate on NL2RepoBench. In (c) and (d), each bar is the mean over rounds and its whisker is the standard deviation across rounds, which is zero for \ours{} on TB2.1 in (d). Each bar covers 96 TB2.1 runs or 231 NL2RepoBench runs.}
  \label{fig:work-delegation-impact}
\end{figure*}

\subsection{Explicit Work Delegation}
\label{sec:work-delegation}
Previous sections vary how agents communicate and where they work, but no configuration has a rule that decides who works on which part of the task, when the task is done, or which workers stay active. We call such rules explicit work delegation. Without these rules, workers can repeat each other's work and keep spending tokens until the time limit. We measure these two costs in \ours{} and test whether explicit work delegation reduces them. See Appendix~\ref{app:work-delegation} for details.

\textbf{Setup.}\quad
We use four GPT-6-Luna workers on TB2.1 and NL2RepoBench, three rounds each. These runs give every TB2.1 task a 15-minute adjusted horizon and use medium reasoning effort, so their scores are not comparable with the main evaluation (Appendix~\ref{app:wd-settings}). The baseline is \ours{} with a shared workspace and Full communication. We compare it to two configurations that add worker instructions and harness changes to it (Figure~\ref{fig:work-delegation-impact}): 1. \textbf{\texttt{DOV}} delivers direct messages at every tool return instead of between turns (\textbf{\texttt{D}}), tells workers that the first worker to claim a deliverable is its only writer instead of leaving the owner unset (\textbf{\texttt{O}}), and ends the run once every active worker votes for the same main commit instead of only at the time limit (\textbf{\texttt{V}}); 2. \textbf{\texttt{DOV+PS}} additionally adds a standup plan, settled before anyone writes, that assigns each worker to build, verify, prepare the environment, or stand by (\textbf{\texttt{P}}), and its standby workers sleep until a peer wakes them (\textbf{\texttt{S}}). \textbf{\texttt{DOV+PS}} also adds prompt rules for delivery and verification (Appendix~\ref{app:wd-rules}). An LLM judge (GPT-6.1-Sol) decides which PRs add the same content and which claims cover the same work. A claim is \emph{racing} if it repeats another worker's claim before that claim has reached the claiming worker.

\textbf{Left to themselves, workers race for the same work and never stop.}
Under \ours{}, two workers often claim the same work before either claim has reached the other. Racing claims and duplicate PRs make up a larger share on TB2.1, where frontier swarms rarely develop in parallel (Section~\ref{sec:oss-analysis-swarm-behavior}): about a third of all claims are racing and one PR in 11 repeats submitted work, against one claim in eight and one PR in 44 on NL2RepoBench (Figure~\ref{fig:work-delegation-impact}(a, b)). \ours{} has no stopping rule, and every run lasts until the time limit. 

\textbf{A stopping vote cuts tokens by a third to a half, and ownership by rule cuts duplicate PRs.}
Most \textbf{\texttt{DOV}} runs end by vote (66 of 96 on TB2.1, 191 of 231 on NL2RepoBench), and tokens per run fall by almost half on TB2.1 and by a third on NL2RepoBench at similar task success and test pass rate (Figure~\ref{fig:work-delegation-impact}(c, d)); 18\% of vote-ended TB2.1 runs stop on a failing commit, but extra time rarely fixes such runs (Appendix~\ref{app:wd-ablations}). Claim races stay about as common (37\% and 11\% of claims), but duplicate PRs fall from 9\% to 1\% of PRs on TB2.1 and from 2\% to 1\% on NL2RepoBench.

\textbf{Standup planning nearly removes claim races, and the plans track the room for peers.}
Under \textbf{\texttt{DOV+PS}}, the plan's assignments reach every worker at once and cannot race. Of the other claims, 1 of 39 is racing on TB2.1 and 2\% on NL2RepoBench. On TB2.1, 92 of 96 plans put at least one worker on standby, and \textbf{\texttt{DOV+PS}} uses 9.0M tokens per run, a third fewer than \textbf{\texttt{DOV}} and 62\% fewer than \ours{}. On NL2RepoBench, only 1 of 231 plans does so, and tokens match \textbf{\texttt{DOV}}. Ablations on 14 TB2.1 tasks show that ownership cuts duplicate PRs, the vote and standby save tokens, and the plan removes claim races (Appendix~\ref{app:wd-ablations}). Much of a swarm's token cost thus comes from undecided stopping and from spare workers that stay active. Simple rules cut this cost without a significant change in task success or test pass rate (paired sign-flip test over tasks, $p {\geq} 0.09$; Appendix~\ref{app:wd-results}).

\section{Beyond Coding: Agent Swarms for Automated Research}
\label{sec:autord}

Exploration-heavy tasks may offer swarms greater opportunities to pursue alternative approaches in parallel and build on the best results. Unlike the coding benchmarks in Sections~\ref{sec:swarm-vs-sas} to~\ref{sec:further-analysis}, which specify tasks checked by fixed tests or verifiers, automated research and development (Auto-R\&D) requires agents to propose, evaluate, and refine methods under a time budget. In this section, we test whether swarms turn this broader exploration space into better solutions. 
Sections~\ref{sec:auto-rd-auto-research-exam} and~\ref{sec:swarm-model-training} evaluate \ours{} and Agensh~\citep{zhan2026agenshscalingorganizationalintelligence} on auto-research benchmarks with loosely constrained CPU resources and real-world model training tasks with tightly constrained GPU resources, respectively.
\textbf{See Appendices~\ref{app:autord} and \ref{app:yiran-training-scores} for details.}

\subsection{Automated Research under Loosely Restricted Resources (CPU Tasks)}
\label{sec:auto-rd-auto-research-exam}
\textbf{Setup.}\quad
We draw six CPU tasks at random from AutoResearchExam~\cite{ramesh2026autoresearchexam}. Agents may submit as often as they want and see a validation score; the reward is the hidden-test score of the submission with the best validation score. We run \ours{} with a shared workspace and Full communication at $n{\in}\{1,4,6,12\}$ GPT-6.2-Sol agents sharing one repository, Board, grader, and four CPU cores for one hour.
To measure how agents spend their time, fixed rules assign each tool and model call to one of ten phases, such as implementing, running experiments, verifying, integrating, and submitting; we call the first three \emph{hands-on research}. To measure exploration, GPT-6.2-Sol labels the idea in each Board claim by its \emph{approach family}, from a 6--12-family taxonomy per task, and by its novelty relative to what the run has already tried, from \emph{new direction} to \emph{incremental} refinement (Appendix~\ref{app:autord-labels}).

\begin{figure*}[t]
  \centering
  \includegraphics[width=0.9\linewidth]{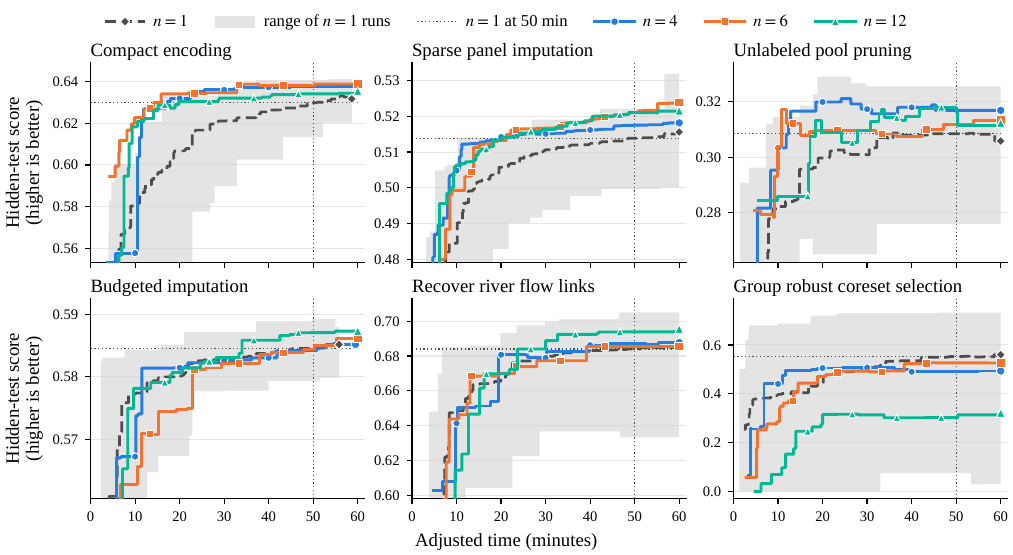}
  \vspace{-0.5em}
  \caption{\textbf{Hidden-test scores over adjusted time for a single agent and swarms of 4, 6, and 12 agents on six AutoResearchExam tasks.}
Each curve tracks the best-validation submission so far; its hidden-test score can fall when a new validation winner generalizes worse.
Colored curves average three runs per swarm size. The dashed curve averages 12 single-agent runs ($n{=}1$), with shading spanning their minimum and maximum.
Each run stops after one wall-clock hour, potentially before 60 adjusted minutes. 
Dotted lines mark 50 adjusted minutes and the single-agent mean at that time, as reported in Table~\ref{tab:autord-scores}.
Cropped $y$-axes omit some early scores.}
  \label{fig:autord-hidden-test}
  \vspace{-1em}
\end{figure*}

\textbf{Swarms accelerate research progress and generally outperform the average single agent.}
On five of six AutoResearchExam tasks, swarms generally reach stronger solutions earlier and sustain scores at or above the mean single-agent trajectory. These gains are modest at 50 adjusted minutes, with swarm means within 0.010 of SAS, and do not extend to group robust coreset selection, where swarms score 0.026 to 0.251 lower (Table~\ref{tab:autord-scores}). No individual swarm size differs significantly from SAS on any task. Larger swarms also offer diminishing returns: increasing from 4 to 12 agents changes scores by at most 0.007 on five tasks, while a 12-agent run consumes about 385M input tokens versus 28M for SAS. 

\textbf{Broader exploration encounters growing coordination costs and diminishing returns.}
Twelve-agent swarms explore 11.3 approach families versus 7.2 for SAS and identify their final solution's family around minute 5 rather than 27. About half of swarm claims build on peers' results or patches, showing productive reuse. Yet larger swarms increasingly refine existing ideas: new directions fall from 15\% of SAS ideas to 2\% at $n{=}12$, while incremental ideas rise from 31\% to 49\% (Figure~\ref{fig:autord-behavior}). Meanwhile, each worker's research time falls from 84\% to 57\%; from $n{=}4$ to $n{=}12$, merge refusals rise from 9\% to 35\% and busy-grader refusals from 2\% to 12\%. Swarms produce more validation improvements (9.3 versus 5.8), but smaller median steps (0.002 to 0.003 versus 0.005), and half of workers at $n{=}12$ never produce a new best. Open-ended research thus offers room for collective exploration, but shared integration and grading bottlenecks limit its returns in our setting: GPT-6.2-Sol, one coordination protocol, a one-hour budget, and shared CPU resources.
\textbf{Appendix~\ref{app:autord} provides a detailed analysis of swarm exploration,} coordination costs, and worker contributions in these auto-research tasks.

\subsection{Automated Research under Strictly Restricted Resources (Real-World GPU Tasks)}
\label{sec:swarm-model-training}

\textbf{Setup.}\quad
We test whether swarms improve model training when additional workers must share a fixed GPU budget. We use two tasks: (i) adapting Gemma~4 E4B-it for knowledge-graph (KG) querying and (ii) EmbeddingGemma~2 for text embeddings. Each group receives the same starting model, training brief, and a total budget, shared across the group's agents, of 16 researcher-hours and 16 H200-hours. We compare a single agent, four independent agents with development-based checkpoint selection, and four Agensh workers sharing a repository and Board. Each group supplies one checkpoint for all downstream evaluations at each cutoff.

\begin{figure*}[t]
    \centering
    \includegraphics[width=0.9\textwidth]{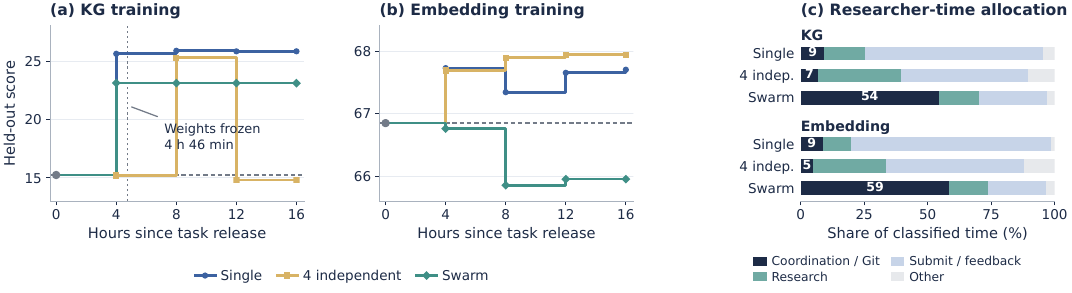}
    \vspace{-0.5em}
    \caption{\textbf{Auto-research for model training under equal researcher and GPU budgets.}
    (a, b) Held-out checkpoint scores at 0, 4, 8, 12, and 16~h; horizontal dashed lines mark the original models.
    KG averages six benchmark families over resolved cases; the vertical dotted line marks the swarm's weight freeze.
    Embedding equally weights MTEB41, LongEmbed, Honda, and Disney; Honda uses synthetic queries, and Disney uses supporting documents as relevance labels.
    (c) Allocation of classified researcher time. Research includes implementation, data work, and experiments.
    }
    \label{fig:swarm-model-training}
    \vspace{-1em}
\end{figure*}

\textbf{Swarms fall behind a single agent under fixed GPU budgets.}
The single agent finishes ahead of the swarm on both KG (25.84 versus 23.11) and embedding (67.70 versus 65.95; Figure~\ref{fig:swarm-model-training}(a, b)). Four independent agents score 14.81 and 67.94, respectively, showing that parallel exploration without communication is also inconsistent. The swarm improves on the original KG model's 15.25 but falls below the original embedding model's 66.85. 
The performance gap on KG is concentrated in CypherBench and Neo4j Text2Cypher, while on embedding tasks, the swarm underperforms the single agent across all four benchmark families (Appendix~\ref{app:yiran-training-scores}).

\textbf{Coordination effort does not ensure productive model updates.}
Coordination and Git operations account for 54\% of classified swarm time on KG and 59\% on embedding, versus 9\% for the single agent on either task (Figure~\ref{fig:swarm-model-training}(c)). On KG, workers contribute training examples but jointly freeze the model after 4~h 46~min, leaving over eleven hours during which further checks cannot change its weights. On embedding, workers support a new training recipe whose development score improves from 0.87747 to 0.88111, yet the held-out mean falls by 0.90 points between 4 and 8~h; a decline on Disney accounts for about 0.80 points. This transition includes another weight update, so it does not isolate the recipe's effect. Unlike the broader exploration observed in CPU tasks, these runs show how early training termination and a mismatch between development and held-out objectives can limit the value of collaboration under a fixed GPU budget. Appendix~\ref{app:yiran-training-scores} provides detailed checkpoint scores and trace analysis.

\section{Related Work}
\label{sec:related-work}

\textbf{Multi-Agent Systems of LLMs.}\quad
While the advantages of multi-agent systems (MAS) over single agents remain debated~\citep{kim2025sciencescalingagentsystems,khatua2026cooperbench,mediratta2026parallact,jwalapuram2026illusion,venkataramani2026mas}, their use continues to expand from academic research to practical deployment. Alongside advances in model capabilities, MAS architectures have moved from heavily human-designed workflows toward more adaptive, model-driven coordination. Early workflow-based systems organize specialized agents around prescribed stages and communication procedures, providing clear divisions of labor and structured handoffs~\citep{hong2024metagpt,qian2024chatdev}. Such designs suit well-defined applications but can require substantial redesign as tasks and environments change~\citep{ke2026evoharnessbench}. Orchestrator-based systems introduce a lead agent that decomposes tasks, delegates work, and integrates results, enabling adaptive assignments while retaining explicit coordination~\citep{ke2025mas,samway2026scalinginferencetimecomputeteams}. Models trained specifically for orchestration can further improve coordination performance and efficiency~\citep{ke2026mas,wang2026skillorchestra,tsang2026reward}. However, centralization concentrates coordination load and failure risk in the orchestrator, whose policies may require adaptation as task demands and worker capabilities change. More recently, decentralized agent swarms distribute these decisions among workers, which discover work and coordinate asynchronously without a central controller~\citep{mao2026decentralizedmultiagentsystemsshared,zhan2026agenshscalingorganizationalintelligence}. This organization allows additional workers to participate without routing every decision through one orchestrator. Recent systems report improved long-horizon task performance, reuse of intermediate contributions, and continued gains as agent populations grow~\citep{zhan2026agenshscalingorganizationalintelligence,shah2026gitswarmdecentralizedcompoundinginference,qi2026scalingmultiagentintelligencesubstratecentric}.

\textbf{Decentralized Agent Swarms.}\quad
Decentralized swarms coordinate through shared infrastructure, including direct messages, shared boards or memory, and mechanisms for tracking and integrating contributions. Agensh combines peer messaging, shared context, and Git-based integration~\citep{zhan2026agenshscalingorganizationalintelligence}, while DeLM supports asynchronous collaboration through verified shared context and a task queue~\citep{mao2026decentralizedmultiagentsystemsshared}. GitSwarm emphasizes persistent, version-controlled artifacts that allow agents to build on earlier contributions~\citep{shah2026gitswarmdecentralizedcompoundinginference}, and ScaleMAS uses a searchable message store to limit each worker's reading burden as the swarm grows~\citep{qi2026scalingmultiagentintelligencesubstratecentric}. Beyond providing communication channels, recent work examines how agents select and use information: inbox-based coordination gives recipients control over message access~\citep{sreedhar2026inbox}, while s$^3$ and CoMO train agents to communicate effectively through cooperative reinforcement learning and counterfactual message rewards, respectively~\citep{jha2026s3,wang2026como}. These advances establish complementary approaches to swarm infrastructure and communication capability, but their benefits are evaluated under different tasks, models, and organizational choices. \emph{How much swarm performance is limited by communication, and when other design choices matter more, remains insufficiently understood.} We address these questions through controlled ablations and extensive analysis across model capabilities and task settings, providing an empirical understanding of when and how decentralized collaboration improves outcomes.

\section{Conclusion}
\label{sec:conclusion}

This paper systematically studies how decentralized agent swarms communicate and coordinate. Through controlled experiments across models, tasks, and harnesses, together with execution-trace analysis, we find that \emph{more workers and more communication do not reliably yield better solutions}. Swarms can incur an initial \emph{swarm debt}, whose repayment depends on worker capability and the useful work a task leaves for peers. 
Their anticipated benefits often emerge unevenly, and additional activity within a swarm often produces few lasting contributions.

Effective communication depends on model capability, yet even better communication (with stronger-model guidance) does not reliably improve task performance. 
How a swarm is organized (its harness, workspace, ownership, and stopping rules) often matters more than how its agents talk: workspace and harness choices can shift reward far more than restricting channels does, and a stopping vote cuts tokens by a third to a half at similar success.
These findings extend beyond coding: broader exploration offers opportunities for collaboration, but shared resources and ineffective experimental decisions can limit its returns. Together, our results provide a foundation for co-improving models' capabilities and swarm organization.

\bibliographystyle{icml2026}
\bibliography{example_paper}

@misc{samway2026scalinginferencetimecomputeteams,
      title={Scaling Inference-Time Compute with Teams of Coding Agents}, 
      author={Keenan Samway and Daniel D'souza and Omar Darwiche Domingues and Marzieh Fadaee and Tan Yi-Chern and Nouha Dziri},
      year={2026},
      eprint={2610.17471},
      archivePrefix={arXiv},
      primaryClass={cs.MA},
      url={https://arxiv.org/abs/2610.17471}, 
}

@misc{zhan2026agenshscalingorganizationalintelligence,
      title={Agensh: Scaling Organizational Intelligence to 1,024 Agents}, 
      author={Zhihao Zhan and Ting Song and Li Dong and Shaohan Huang and Jianxun Lian and Yan Xia and Furu Wei},
      year={2026},
      eprint={2609.26781},
      archivePrefix={arXiv},
      primaryClass={cs.CL},
      url={https://arxiv.org/abs/2609.26781}, 
}

@misc{shah2026gitswarmdecentralizedcompoundinginference,
      title={GitSwarm: Decentralized Compounding Inference}, 
      author={Vedant Shah and Ankur Samanta and Paras Dahal and Mikhail Plekhanov and Carole-Jean Wu and Scott Yih and Remi Munos and Rob Fergus and Jakob Foerster and Ruslan Salakhutdinov and Sanjeev Arora and Jason Weston and Aaron Courville and Anirudh Goyal},
      year={2026},
      eprint={2610.04862},
      archivePrefix={arXiv},
      primaryClass={cs.AI},
      url={https://arxiv.org/abs/2610.04862}, 
}

@misc{mao2026decentralizedmultiagentsystemsshared,
      title={Decentralized Multi-Agent Systems with Shared Context}, 
      author={Yuzhen Mao and Jerry Gu and Aadi Chauhan and Qizheng Zhang and Hangoo Kang and Azalia Mirhoseini},
      year={2026},
      eprint={2606.10662},
      archivePrefix={arXiv},
      primaryClass={cs.MA},
      url={https://arxiv.org/abs/2606.10662}, 
}

@misc{qi2026scalingmultiagentintelligencesubstratecentric,
      title={Scaling Multi-Agent Intelligence with Substrate-Centric Coordination}, 
      author={Zhenting Qi and Zhuokai Zhao and Rulin Shao and Kerem Oktar and Zhiyuan Yao and Himabindu Lakkaraju and Wen-tau Yih and Ansong Ni and Bhargavi Paranjape and Yilun Du},
      year={2026},
      eprint={2610.16120},
      archivePrefix={arXiv},
      primaryClass={cs.CL},
      url={https://arxiv.org/abs/2610.16120}, 
}

@misc{li2026subagentsworkparallelpromises,
      title={When Sub-Agents Work in Parallel: The Promises and Pitfalls of Dynamic Concurrency in Long-Horizon Coding Tasks}, 
      author={Han Li and HanHaoNing Li and Ziqian Jiang and Yiling Lou},
      year={2026},
      eprint={2610.10263},
      archivePrefix={arXiv},
      primaryClass={cs.SE},
      url={https://arxiv.org/abs/2610.10263}, 
}

@misc{qwen3team2025qwen3,
      title={{Qwen3} Technical Report},
      author={{Qwen Team}},
      year={2025},
      eprint={2505.09388},
      archivePrefix={arXiv},
      primaryClass={cs.CL},
      url={https://arxiv.org/abs/2505.09388},
}

@misc{merrill2026terminalbench,
      title={{Terminal-Bench}: Benchmarking Agents on Hard, Realistic Tasks in Command Line Interfaces},
      author={Mike A. Merrill and Alexander G. Shaw and Nicholas Carlini and Boxuan Li and Harsh Raj and Ivan Bercovich and Lin Shi and Jeong Yeon Shin and Thomas Walshe and E. Kelly Buchanan and Junhong Shen and Guanghao Ye and Haowei Lin and Jason Poulos and Maoyu Wang and Marianna Nezhurina and Jenia Jitsev and Di Lu and Orfeas Menis Mastromichalakis and Zhiwei Xu and Zizhao Chen and Yue Liu and Robert Zhang and Leon Liangyu Chen and Anurag Kashyap and Jan-Lucas Uslu and Jeffrey Li and Jianbo Wu and Minghao Yan and Song Bian and Vedang Sharma and Ke Sun and Steven Dillmann and Akshay Anand and Andrew Lanpouthakoun and Bardia Koopah and Changran Hu and Etash Guha and Gabriel H. S. Dreiman and Jiacheng Zhu and Karl Krauth and Li Zhong and Niklas Muennighoff and Robert Amanfu and Shangyin Tan and Shreyas Pimpalgaonkar and Tushar Aggarwal and Xiangning Lin and Xin Lan and Xuandong Zhao and Yiqing Liang and Yuanli Wang and Zilong Wang and Changzhi Zhou and David Heineman and Hange Liu and Harsh Trivedi and John Yang and Junhong Lin and Manish Shetty and Michael Yang and Nabil Omi and Negin Raoof and Shanda Li and Terry Yue Zhuo and Wuwei Lin and Yiwei Dai and Yuxin Wang and Wenhao Chai and Shang Zhou and Dariush Wahdany and Ziyu She and Jiaming Hu and Zhikang Dong and Yuxuan Zhu and Sasha Cui and Ahson Saiyed and Arinbjörn Kolbeinsson and Jesse Hu and Christopher Michael Rytting and Ryan Marten and Yixin Wang and Alex Dimakis and Andy Konwinski and Ludwig Schmidt},
      year={2026},
      eprint={2601.11868},
      archivePrefix={arXiv},
      primaryClass={cs.SE},
      url={https://arxiv.org/abs/2601.11868},
}

@misc{buchanan2026terminalbench21,
      title={Benchmarks as Software: {Terminal-Bench} and the Case for Continuous Benchmarks},
      author={E. Kelly Buchanan and Crystal Zhou and Scott W. Linderman and Christopher Ré},
      year={2026},
      eprint={2611.08417},
      archivePrefix={arXiv},
      primaryClass={cs.AI},
      url={https://arxiv.org/abs/2611.08417},
}

@misc{chen2026beyondswe,
      title={{BeyondSWE}: Can Current Code Agent Survive Beyond Single-Repo Bug Fixing?},
      author={Guoxin Chen and Fanzhe Meng and Jiale Zhao and Minghao Li and Daixuan Cheng and Huatong Song and Jie Chen and Yuzhi Lin and Hui Chen and Xin Zhao and Ruihua Song and Chang Liu and Cheng Chen and Kai Jia and Ji-Rong Wen},
      year={2026},
      eprint={2603.03194},
      archivePrefix={arXiv},
      primaryClass={cs.CL},
      url={https://arxiv.org/abs/2603.03194},
}

@misc{yang2026programbench,
      title={{ProgramBench}: Can Language Models Rebuild Programs From Scratch?},
      author={John Yang and Kilian Lieret and Jeffrey Ma and Parth Thakkar and Dmitrii Pedchenko and Sten Sootla and Emily McMilin and Pengcheng Yin and Rui Hou and Gabriel Synnaeve and Diyi Yang and Ofir Press},
      year={2026},
      eprint={2605.03546},
      archivePrefix={arXiv},
      primaryClass={cs.SE},
      url={https://arxiv.org/abs/2605.03546},
}

@misc{glm5team2026glm5,
      title={{GLM-5}: from Vibe Coding to Agentic Engineering},
      author={{GLM-5-Team}},
      year={2026},
      eprint={2602.15763},
      archivePrefix={arXiv},
      primaryClass={cs.LG},
      url={https://arxiv.org/abs/2602.15763},
}

@misc{ding2025nl2repobench,
      title={{NL2Repo-Bench}: Towards Long-Horizon Repository Generation Evaluation of Coding Agents},
      author={Jingzhe Ding and Shengda Long and Changxin Pu and Huan Zhou and Hongwan Gao and Xiang Gao and Chao He and Yue Hou and Fei Hu and Zhaojian Li and Weiran Shi and Zaiyuan Wang and Daoguang Zan and Chenchen Zhang and Xiaoxu Zhang and Qizhi Chen and Xianfu Cheng and Bo Deng and Qingshui Gu and Kai Hua and Juntao Lin and Pai Liu and Mingchen Li and Xuanguang Pan and Zifan Peng and Yujia Qin and Yong Shan and Zhewen Tan and Weihao Xie and Zihan Wang and Yishuo Yuan and Jiayu Zhang and Enduo Zhao and Yunfei Zhao and He Zhu and Liya Zhu and Chenyang Zou and Ming Ding and Jianpeng Jiao and Jiaheng Liu and Minghao Liu and Qian Liu and Chongyang Tao and Jian Yang and Tong Yang and Zhaoxiang Zhang and Xinjie Chen and Wenhao Huang and Ge Zhang},
      year={2025},
      eprint={2512.12730},
      archivePrefix={arXiv},
      primaryClass={cs.CL},
      url={https://arxiv.org/abs/2512.12730},
}

@misc{openai2026gpt6,
      title={Introducing {GPT-6 Sol} and {Luna}},
      author={{OpenAI}},
      year={2026},
      howpublished={\url{https://openai.com/index/introducing-gpt-6-sol-and-luna/}},
      note={System card: \url{https://deploymentsafety.openai.com/gpt-6-october}},
}

@misc{zai2026glm53flash,
      title={{GLM-5.3-Flash}},
      author={{Z.ai}},
      year={2026},
      howpublished={\url{https://huggingface.co/zai-org/GLM-5.3-Flash}},
}

@misc{qwen2026qwen38,
      title={{Qwen3.8-27B}},
      author={{Qwen Team}},
      year={2026},
      howpublished={\url{https://huggingface.co/Qwen/Qwen3.8-27B}},
}

@misc{qwen2026qwen35,
      title={{Qwen3.5-9B}},
      author={{Qwen Team}},
      year={2026},
      howpublished={\url{https://huggingface.co/Qwen/Qwen3.5-9B}},
}

@misc{openai2025codexcli,
      title={{Codex CLI}},
      author={{OpenAI}},
      year={2025},
      howpublished={\url{https://github.com/openai/codex}},
}

@misc{openthoughts2026tblite,
      title={{OpenThoughts-TBLite}: A High-Signal Benchmark for Iterating on Terminal Agents},
      author={{OpenThoughts-Agent team} and {Snorkel AI} and {Bespoke Labs}},
      year={2026},
      month=feb,
      howpublished={\url{https://www.openthoughts.ai/blog/openthoughts-tblite}},
}

@misc{kim2025sciencescalingagentsystems,
      title={Towards a Science of Scaling Agent Systems},
      author={Yubin Kim and Ken Gu and Chanwoo Park and Chunjong Park and Samuel Schmidgall and A. Ali Heydari and Yao Yan and Zhihan Zhang and Yuchen Zhuang and Yun Liu and Mark Malhotra and Paul Pu Liang and Hae Won Park and Yuzhe Yang and Xuhai Xu and Yilun Du and Shwetak Patel and Tim Althoff and Daniel McDuff and Xin Liu},
      year={2025},
      eprint={2512.08296},
      archivePrefix={arXiv},
      primaryClass={cs.AI},
      url={https://arxiv.org/abs/2512.08296},
}

@misc{ramesh2026autoresearchexam,
      title={{AutoResearchExam}},
      author={Anirudha Ramesh and Siddartha Devic and Shivank Garg and Advait Parulekar and Drish Mahnot and Shreyas Pimpalgaonkar and Vishnu Suresh and Alex Dimakis and Maheswaran Sathiamoorthy},
      year={2026},
      month=sep,
      howpublished={\url{https://benchmarks.bespokelabs.ai/autoresearchexam/}},
      note={Published September 9, 2026},
}

@misc{openai2026gpt62,
      title={Introducing {GPT-6.2 Astra} and {Sol}},
      author={{OpenAI}},
      year={2026},
      howpublished={\url{https://openai.com/index/introducing-gpt-6-2-astra-sol/}},
      note={System card: \url{https://deploymentsafety.openai.com/gpt-6-2-astra-sol}},
}

@misc{ramesh2026explore,
      title={How models explore ideas},
      author={Anirudha Ramesh and Advait Parulekar and Shivank Garg and Sid Devic and Alex Dimakis and Maheswaran Sathiamoorthy and {Bespoke Labs}},
      year={2026},
      month=nov,
      howpublished={\url{https://bespokelabs.ai/blog/how-models-explore-ideas}},
      note={Bespoke Labs Blog, November 10, 2026},
}

@article{hu2026beyondmodel,
  title={Beyond the Model: Demystifying Harness Effects
    in Software Engineering Agents},
  author={Hu, Haichuan and Zhang, Quanjun and Yu, Shengcheng
    and others},
  journal={arXiv preprint arXiv:2609.32459},
  year={2026}
}

@misc{anthropic2026advisor,
  author = {{Anthropic}},
  title = {The Advisor Strategy: Give Agents an Intelligence Boost},
  year = {2026},
  month = apr,
  url = {https://claude.com/resources/articles/the-advisor-strategy},
  note = {Accessed: December 10, 2026}
}

@inproceedings{gokul-etal-2026-tex,
    title = "{TEX}: Test-Time Scaling Testing Agents via Execution-based Cross-Validation",
    author = "Gokul, Akash and Bansal, Srijan and Zhou, Yingbo and Yavuz, Semih",
    editor = "Lee, Hung-Yi and Dev, Sunipa and Li, Jessy and Elliott, Desmond",
    booktitle = "Findings of the {A}ssociation for {C}omputational {L}inguistics: {EMNLP} 2026",
    month = oct,
    year = "2026",
    address = "Budapest, Hungary",
    publisher = "Association for Computational Linguistics",
    url = "https://aclanthology.org/2026.findings-emnlp.2190/",
    doi = "10.18653/2026.findings-emnlp.2190",
    pages = "46889--46894",
    ISBN = "979-8-89176-462-0",
}

@article{ehrlich2025codemonkeys,
      title={CodeMonkeys: Scaling Test-Time Compute for Software Engineering},
      author={Ryan Ehrlich and Bradley Brown and Jordan Juravsky and Ronald Clark and Christopher R{\'e} and Azalia Mirhoseini},
      journal={arXiv preprint arXiv:2501.14723},
      year={2025},
}

@misc{niklaus2026harnessleaderboard,
  author = {Niklaus, Joel and Belkada, Younes},
  title = {Harness Leaderboard: Which Coding-Agent Harness Should You Use for Your Model?},
  year = {2026},
  publisher = {Hugging Face},
  howpublished = {Hugging Face Space},
  url = {https://huggingface.co/spaces/harness-hub/harness-leaderboard}
}

@article{xu2026deepseek,
  title={Deepseek-v4. 1-flash: Pushing the limits of kv cache compression},
  author={Xu, Anyi and Li, B and Lin, Bangcai and Xue, Bing and Xian, BingCheng and Xu, Bingzheng and Wu, Bochao and Zhang, Bowei and Deng, Boyi and Yu, CC and others},
  journal={arXiv preprint arXiv:2609.19969},
  year={2026}
}

@misc{jha2026s3,
      title={s$^3$: Simple Scaling of Swarms via Cooperative Multi-agent {RL}},
      author={Kunal Jha and Gon{\c{c}}alo Faria and Shuyue Stella Li and Scott Geng and Faeze Brahman and Noah A. Smith and Yulia Tsvetkov and Max Kleiman-Weiner and Natasha Jaques},
      year={2026},
      eprint={2611.08615},
      archivePrefix={arXiv},
      primaryClass={cs.MA},
      url={https://arxiv.org/abs/2611.08615}
}

@misc{mediratta2026parallact,
      title={Decentralized Multi-Agent Coordination and Communication in Shared Codebases},
      author={Rishabh Mediratta and Lingyun Xiao and Peter Stone and Joydeep Biswas and Elias Stengel-Eskin},
      year={2026},
      eprint={2611.00314},
      archivePrefix={arXiv},
      primaryClass={cs.AI},
      url={https://arxiv.org/abs/2611.00314},
}

@misc{khatua2026cooperbench,
      title={{CooperBench}: Why Coding Agents Cannot be Your Teammates Yet},
      author={Arpandeep Khatua and Hao Zhu and Peter Tran and Arya Prabhudesai and Frederic Sadrieh and Johann K. Lieberwirth and Xinkai Yu and Yicheng Fu and Michael J. Ryan and Jiaxin Pei and Diyi Yang},
      year={2026},
      eprint={2601.13295},
      archivePrefix={arXiv},
      url={https://arxiv.org/abs/2601.13295},
}

@article{shi2026edgewise,
  title={EdgeWise: Bringing Long-Horizon Agents to the Edge via Selective Cloud Delegation},
  author={Shi, Zeru and Jiang, Jindong and Hachiuma, Ryo and Fu, Yonggan and Lee, Byung-Kwan and Belcak, Peter and Muralidharan, Saurav and Agarwal, Ayush and Tang, Ruixiang and Dantrey, Ambrish and others},
  journal={arXiv preprint arXiv:2610.17560},
  year={2026}
}

@inproceedings{hong2024metagpt,
  title={MetaGPT: Meta programming for a multi-agent collaborative framework},
  author={Hong, Sirui and Zhuge, Mingchen and Chen, Jonathan and Zheng, Xiawu and Cheng, Yuheng and Wang, Jinlin and Zhang, Ceyao and Yau, Steven and Lin, Zijuan and Zhou, Liyang and others},
  booktitle={International Conference on Learning Representations},
  volume={2024},
  pages={23247--23275},
  year={2024}
}

@inproceedings{qian2024chatdev,
  title={Chatdev: Communicative agents for software development},
  author={Qian, Chen and Liu, Wei and Liu, Hongzhang and Chen, Nuo and Dang, Yufan and Li, Jiahao and Yang, Cheng and Chen, Weize and Su, Yusheng and Cong, Xin and others},
  booktitle={Proceedings of the 62nd annual meeting of the association for computational linguistics (volume 1: Long papers)},
  pages={15174--15186},
  year={2024}
}

@article{ke2026evoharnessbench,
  title={EvoHarnessBench: Can Your Agents Keep Pace with an Evolving Harness?},
  author={Ke, Zixuan and Patil, Vaidehi and Shi, Haizhou and Li, Yang and Liu, Ye and Shekkizhar, Sarath and Koul, Anurag and Wang, Jiayu and Nguyen, Xuan Phi and Yavuz, Semih and others},
  journal={arXiv preprint arXiv:2609.04280},
  year={2026}
}

@article{sreedhar2026inbox,
  title={The Inbox as a Coordination Primitive for {LLM} Agent Societies},
  author={Sreedhar, Karthik and Yuan, Leo and Chari, Pradyumna and Raskar, Ramesh},
  journal={arXiv preprint arXiv:2610.36264},
  year={2026}
}

@article{wang2026como,
  title={How to Train Your Swarm: Counterfactual Credit for Scalable Communication},
  author={Wang, Xuefei Julie and Yue, Yisong},
  journal={arXiv preprint arXiv:2612.10834},
  year={2026}
}

@article{jwalapuram2026illusion,
  title={The Illusion of Multi-Agent Advantage},
  author={Jwalapuram, Prathyusha and Lin, Hehai and Li, Chuyuan and Jiao, Fangkai and Wang, Sudong and Ming, Yifei and Ke, Zixuan and Qin, Chengwei and Carenini, Giuseppe and Joty, Shafiq},
  journal={arXiv preprint arXiv:2606.13003},
  year={2026}
}

@article{ke2026mas,
  title={Mas-orchestra: Understanding and improving multi-agent reasoning through holistic orchestration and controlled benchmarks},
  author={Ke, Zixuan and Ming, Yifei and Xu, Austin and Chin, Ryan and Nguyen, Xuan-Phi and Jwalapuram, Prathyusha and Wang, Jiayu and Yavuz, Semih and Xiong, Caiming and Joty, Shafiq},
  journal={arXiv preprint arXiv:2601.14652},
  year={2026}
}

@article{wang2026skillorchestra,
  title={Skillorchestra: Learning to route agents via skill transfer},
  author={Wang, Jiayu and Ming, Yifei and Ke, Zixuan and Joty, Shafiq and Albarghouthi, Aws and Sala, Frederic},
  journal={arXiv preprint arXiv:2602.19672},
  year={2026}
}

@article{venkataramani2026mas,
  title={MAS-ProVe: Understanding the process verification of multi-agent systems},
  author={Venkataramani, Vishal and Shi, Haizhou and Ke, Zixuan and Xu, Austin and He, Xiaoxiao and Zhou, Yingbo and Yavuz, Semih and Wang, Hao and Joty, Shafiq},
  journal={arXiv preprint arXiv:2602.03053},
  year={2026}
}

@article{tsang2026reward,
  title={Reward Modeling for Multi-Agent Orchestration},
  author={Tsang, King Yeung and Zhao, Zihao and Venkataramani, Vishal and Shi, Haizhou and Ke, Zixuan and Yavuz, Semih and Joty, Shafiq and Wang, Hao},
  journal={arXiv preprint arXiv:2606.13598},
  year={2026}
}

@article{ke2025mas,
  title={MAS-ZERO: Designing multi-agent systems with zero supervision},
  author={Ke, Zixuan and Xu, Austin and Ming, Yifei and Nguyen, Xuan-Phi and Chin, Ryan and Xiong, Caiming and Joty, Shafiq},
  journal={arXiv preprint arXiv:2505.14996},
  year={2025}
}

\onecolumn
\appendix
\clearpage
\section*{\LARGE Appendix}
\markboth{Appendix}{Appendix}
\providecommand{\srirm}[1]{{\color{gray}#1}}
The appendices follow the order of the main text: the \ours{} design, adjusted-horizon accounting, benchmark details, and the construction of Figure~\ref{fig:hero} (Appendices~\ref{app:algorithm}--\ref{app:hero}); full results for frontier and open-weight swarms (Appendices~\ref{app:frontier} and~\ref{app:oss}); the anticipated-edge analysis (Appendix~\ref{app:edges}); the communication-guidance analysis (Appendix~\ref{app:whenhow}); the harness comparison and work delegation (Appendices~\ref{app:harness} and~\ref{app:work-delegation}); and the automated-research analysis (Appendices~\ref{app:autord} and \ref{app:yiran-training-scores}).

\section{\ours: Motivation, Design, and Algorithm}
\label{app:algorithm}

\begin{figure*}[ht!]
  \centering
  \includegraphics[width=0.8\textwidth,trim=0 0 0 25,clip]{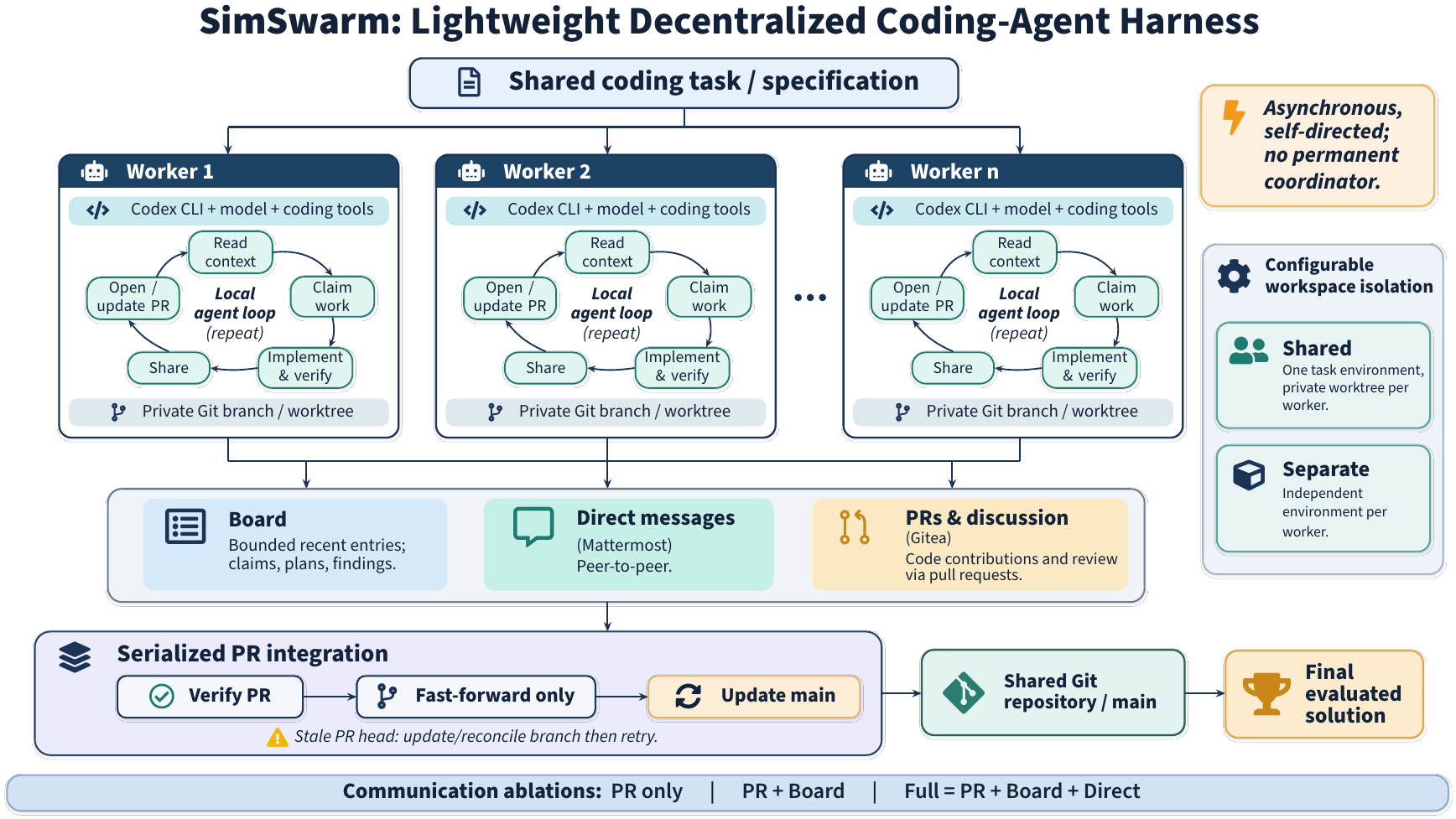}
  \caption{\textbf{\ours: a lightweight decentralized harness for coding agents.} Workers run asynchronously without a coordinator, each in Codex CLI on a private Git branch, and communicate through PR discussions, a shared Board, and direct messages. Verified PRs land on \texttt{main} through serialized, fast-forward-only merges; workers share one execution environment or each have their own.}
  \label{fig:simswarm-overview}
\end{figure*}
\textbf{Motivation.}\quad Full swarm systems such as Agensh~\citep{zhan2026agenshscalingorganizationalintelligence} pair decentralized collaboration with infrastructure for managing large worker populations. Each added mechanism brings decisions, message formats, and state that agents must handle, so complex harnesses can add overhead without consistent gains, especially for open-weight models with weaker tool use~\citep{hu2026beyondmodel,niklaus2026harnessleaderboard}. We therefore build \ours{}, a lightweight reimplementation of Agensh for less capable models: with less to track, a worker spends more of its turns and context on the task rather than on coordination. The leaner design also lets us vary communication channels, task claims, and workspace organization while holding everything else fixed.

\textbf{Design.}\quad \ours{} (Figure~\ref{fig:simswarm-overview}) separates swarm coordination from the single-agent harness: each worker runs its model in Codex CLI~\cite{openai2025codexcli} with its own coding tools, so swarm-level choices can change without changing the worker. It keeps three services from Agensh: Gitea for the shared repository and PRs, Mattermost for messaging, and the Board for findings and task claims. Workers thus see up to three channels (PR discussion, the Board, and direct messages), combined into the nested PR-only, PR + Board, and Full configurations. Relative to Agensh, \ours{} makes three simplifications: (i)~workers read a bounded view of recent Board entries instead of relying on per-worker routers and Board lifecycle management; (ii)~merges are serialized and fast-forward-only rather than optimistic retries: if \texttt{main} has advanced, the merge is rejected, and the worker pulls \texttt{main} into its branch, reconciles, and resubmits; and (iii)~workspace isolation is configurable, with \emph{shared-workspace} execution (one shared task container, a private Git worktree per worker) or \emph{separate-workspace} execution (one container per worker).

\textbf{Algorithm.}\quad Algorithm~\ref{alg:simswarm} gives the loop that each worker runs in parallel; the channel set $\mathcal{C}$ and the workspace mode are fixed for a run.

\begin{algorithm}[h]
\caption{\ours{} worker loop}
\label{alg:simswarm}
\begin{algorithmic}[1]
\REQUIRE task specification; swarm size $n$; worker model $M$ in a coding-agent harness; adjusted horizon $T$; channels $\mathcal{C} \subseteq \{\text{PR}, \text{Board}, \text{Direct}\}$ with $\text{PR} \in \mathcal{C}$; workspace mode $\in \{\textit{shared}, \textit{separate}\}$
\STATE Create the shared repository with branch \texttt{main}
\FOR{each worker $i = 1, \dots, n$ \textbf{in parallel}}
    \STATE \textbf{if} mode is \textit{shared} \textbf{then} place worker $i$ in the common task environment with a private Git worktree
    \STATE \textbf{else} give worker $i$ its own execution environment
    \STATE Create private branch $b_i$ from \texttt{main}
    \WHILE{adjusted time $< T$}
        \STATE Gather context: repository, open PRs and PR discussion
        \STATE \textbf{if} Board $\in \mathcal{C}$ \textbf{then} read a bounded view of recent Board entries
        \STATE \textbf{if} Direct $\in \mathcal{C}$ \textbf{then} read direct messages from peers
        \STATE Select work; \textbf{if} Board $\in \mathcal{C}$ \textbf{then} post a claim on the Board
        \STATE Implement and verify changes on $b_i$
        \STATE Share findings through available channels (PR discussion, Board, direct messages)
        \STATE Open or update a PR from $b_i$ to \texttt{main}
        \STATE \textbf{if} \texttt{main} has advanced \textbf{then} pull \texttt{main} into $b_i$ and reconcile, making the PR fast-forwardable
        \STATE Serialized integration: land the verified PR head on \texttt{main} with a fast-forward-only merge
    \ENDWHILE
\ENDFOR
\STATE \textbf{return} \texttt{main} for evaluation
\end{algorithmic}
\end{algorithm}

\section{Adjusted-Horizon Accounting}
\label{app:adjusted-horizon}

\begin{figure}[!t]
    \centering
    \includegraphics[width=0.9\linewidth]{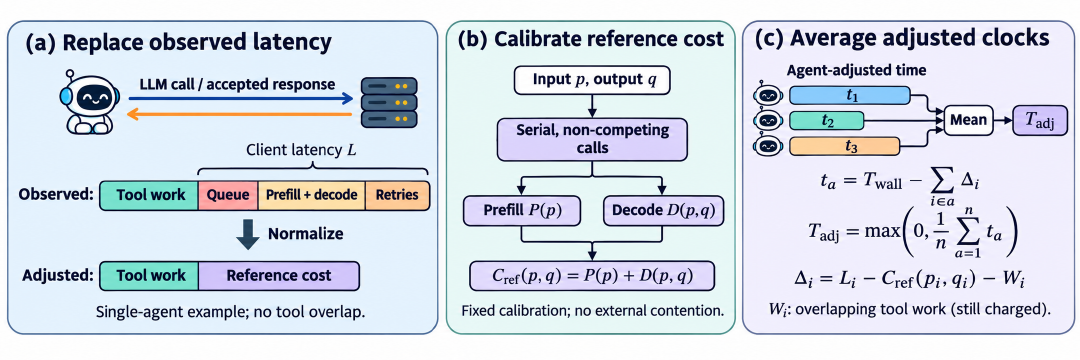}
    \vspace{-1em}
    \caption{\textbf{Adjusted-horizon accounting for fair swarm evaluation.}
    (a) Load-dependent client latency, including queueing and retries, is replaced with a fixed reference inference cost while preserving tool execution time.
    (b) Isolated calibration requests spanning input and output lengths provide prefill and decode measurements for the frozen reference cost model.
    (c) The session's adjusted time averages the per-agent adjusted clocks, with overlapping tool work excluded from latency compensation.
    }
    \label{fig:oss-reference-cost-concept}
\end{figure}

\begin{figure}[t]
    \centering
    \includegraphics[width=\linewidth]{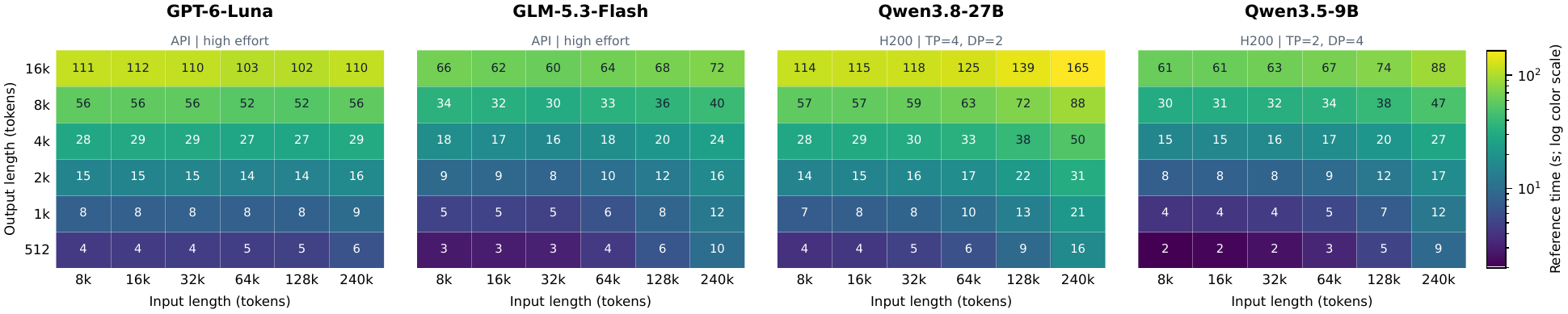}
    \vspace{-1em}
    \caption{\textbf{Reference inference costs for all four models.}
    Heatmaps show \(C_{\mathrm{ref}}(p,q)\), the sum of cold-prefill and context-dependent decode costs used for adjusted-horizon evaluation. GPT-6-Luna and GLM-5.3-Flash are accessed through remote APIs; Qwen3.5-9B and Qwen3.8-27B are served locally on H200 GPUs with TP=2, DP=4 and TP=4, DP=2, respectively.}
    \label{fig:all-model-reference-cost}
    \vspace{-1em}
\end{figure}

This appendix details adjusted-horizon accounting; Figure~\ref{fig:oss-reference-cost-concept} gives an overview. We first explain why inference-service variability makes wall-clock budgets unfair across swarm runs and why compensating for queueing alone is insufficient. We then describe how the reference cost is calibrated (Figure~\ref{fig:all-model-reference-cost}), how a session's adjusted time is computed, how the accounting behaves in practice, and its limitations.

\textbf{Inference-Service Variability in Swarm Evaluation.}\quad
Swarms can improve task performance within a limited horizon by parallelizing development, exploration, and verification. However, their measured performance also depends on the inference capacity available during each run. 
\begin{itemize}[nosep,leftmargin=12pt]
    \item \emph{Locally served models} share a fixed GPU allocation, so larger swarms and concurrent experiments can increase request waiting times and slow generation. 
    \item \emph{Remote APIs} face similar issues when available capacity is limited or unstable: rate limits, retry backoff, network delays, and changing service load can all affect request latency.
\end{itemize}
Consequently, the same wall-clock limit can give otherwise comparable runs different opportunities to reason and act. We therefore use a \textbf{standardized adjusted-time budget} to reduce the influence of inference-service variability on swarm evaluation.

\textbf{Why Compensating for Queueing Alone Is Insufficient.}\quad
Inference requests can experience both \emph{waiting delays} and \emph{variation in inference time}. Waiting includes server queueing and client backoff after rate limiting. Inference itself can also slow down under concurrent execution, batching, or resource contention. For remote APIs, these components are often not separately observable.
Subtracting recorded queueing time alone therefore leaves other sources of latency variation unaddressed. Removing the entire request latency, however, would make inference free and favor configurations that consume more model computation. We instead replace recorded inference-call latency with a \textbf{fixed reference cost}, while preserving overlapping tool execution.

\textbf{Reference Cost Calibration.}\quad
We calibrate the reference cost using serial, non-competing requests, either (i) on specified local hardware with a fixed serving configuration or (ii) through a remote API during low-traffic periods. For an accepted LLM call with $p$ input tokens and $q$ output tokens, the reference cost $C_{\mathrm{ref}}(p,q)$ is defined as
\begin{equation}
C_{\mathrm{ref}}(p,q)
=
C_{\mathrm{prefill}}(p)
+
C_{\mathrm{decode}}(p,q),
\end{equation}
where the prefill cost $C_{\mathrm{prefill}}(p)$ measures cold time to first token, excluding initial queueing and including generation of the first output token; the decode cost $C_{\mathrm{decode}}(p,q)$ covers the remaining output tokens and accounts for the growing context length. Both costs are obtained by interpolating measured calibration points and extrapolating beyond the calibrated range.
The calibration configuration and hashes are fixed across compared runs; the reference is not fitted to task outcomes or current service load. We charge the full accepted input length without reconstructing prefix-cache savings.

The reference defines an accounting standard rather than an estimate of the evaluated endpoint's actual latency. It can therefore be applied to remote APIs using recorded client latency and token counts, without observing the provider's internal queues or hardware. 
Figure~\ref{fig:all-model-reference-cost} shows the calibrated reference inference costs for all four models across input and output lengths.

\textbf{Adjusted-Time Accounting for Swarms.}\quad
As shown in Figure~\ref{fig:oss-reference-cost-concept}, for a swarm session configured with $n$ agents, let $L_i$ be the total recorded client latency of accepted LLM call $i$, including associated retries and backoff, and let $W_i$ be the recorded tool-execution time overlapping that call. The call's signed compensation is
\begin{equation}
\Delta_i
=
L_i-C_{\mathrm{ref}}(p_i,q_i)-W_i.
\end{equation}
At a settled accounting boundary, the session's adjusted elapsed time is
\begin{equation}
T_{\mathrm{adj}}
=
\max\left\{
0,\,
T_{\mathrm{wall}}
-
\frac{1}{n}\sum\nolimits_i \Delta_i
\right\}.
\end{equation}
We retain the actual wall-clock cost of tool execution, including overlapping work recorded in $W_i$, because efficient tool use, such as targeted searches and selective file reads and edits, is part of the model capability we evaluate.


\textbf{Qualitative Justification of Adjusted-Horizon Accounting.}\quad Figure~\ref{fig:adjusted-time-trajectories} illustrates the effect of adjusted-horizon accounting using two Qwen3.8-27B SAS runs on the same NL2RepoBench task, \texttt{pdfplumber-stable}. We use SAS to avoid additional variability from multi-agent coordination. Even in this setting, the runs exhibit substantial wall-clock variation: completing 78 calls takes 100.2 versus 37.7 minutes, a \(2.7\times\) difference, while their completed-call counts differ by \(2.3\times\) at 46.8 elapsed minutes. Adjusted-horizon accounting brings their time scales closer under the same nominal 30-minute budget, while retaining variation associated with token lengths, tool execution, and agent behavior.

\textbf{Limitations.}\quad
We use this protocol for both locally served models and remote APIs to provide a common reference-time budget while allowing concurrent execution. It reduces the influence of inference latency variation, but still has two potential limitations:
\begin{itemize}[nosep,leftmargin=12pt]
    \item \textbf{Serving conditions can still change swarm behavior.}
    Rate limits, batching, and service instability can alter execution order or cause failures that time compensation cannot undo. For example, heavy batching under limited capacity can cause asynchronous requests to finish in groups, changing the timing of agent interactions and coordination.
    \item \textbf{Other resource bottlenecks remain.}
    The protocol is most useful when LLM inference is the main bottleneck. It does not compensate for contention in other resources, such as CPU, memory, or storage when many agents read and write files concurrently.
\end{itemize}
We advocate this protocol for standardized swarm (and single-agent) evaluation, while maintaining a clear distinction between performance under our adjusted horizon and actual wall-clock performance reported in existing works~\cite{zhan2026agenshscalingorganizationalintelligence,shah2026gitswarmdecentralizedcompoundinginference,mao2026decentralizedmultiagentsystemsshared,samway2026scalinginferencetimecomputeteams}.

\section{Benchmark Details}
\label{app:benchmarks}
Table~\ref{tab:benchmarks} summarizes the five benchmarks, the subsets we use, and the models evaluated on each; the task lists follow below.

\begin{table}[h]
\centering
\small
\caption{\textbf{Benchmarks.} Task counts, subset selection, adjusted horizons, and evaluated models.}
\label{tab:benchmarks}
\begin{tabular}{@{}lllll@{}}
\toprule
Benchmark & Task type & Tasks & Adjusted horizon & Models \\
\midrule
ProgramBench & Program reconstruction & 32 most challenging & 2 hours & Frontier \\
NL2RepoBench & Repository construction & 77 of 104 (offline) & 30 minutes & All four \\
Doc2RepoBench & Repository construction & All 50 & 30 minutes & Open-weight \\
TB2.1 & Terminal tasks & 32 (by official timeout) & 50\% of timeout (15--30 min) & Frontier, Qwen3.8-27B \\
TB-Lite & Terminal tasks & 44 (timeout $>$ 20 min) & 50\% of timeout (15 or 30 min) & Qwen3.5-9B \\
\bottomrule
\end{tabular}
\end{table}

\textbf{Subset selection.} For ProgramBench, we use the 32 most challenging of its 200 tasks: those with the lowest best score across all models on the official task leaderboard.\footnote{\url{https://programbench.com/tasks/}} For TB2.1, we select 32 tasks by their official container timeouts, excluding the two longest-running tasks; for TB-Lite, we keep the 44 tasks whose official agent timeout exceeds 20 minutes. Both terminal benchmarks receive 50\% of each task's official timeout. Doc2RepoBench uses all 50 tasks of the document-to-repository track of BeyondSWE.

\textbf{NL2RepoBench offline subset.} NL2RepoBench permits web access during a task, so an agent could retrieve the reference implementation or a published package instead of building the repository from its natural-language requirements. To remove this shortcut, we run NL2RepoBench without network access and evaluate on a verified \emph{offline subset} of 77 of the 104 tasks. We construct each task's environment and grader to run offline, then apply the reference (gold) package source to the environment and run the grader. We keep only the 77 tasks on which the gold solution passes all tests; the other 27 fall short even with the gold solution, because of missing dependencies or tests that require internet access. All NL2RepoBench results in the paper use this subset with a 30-minute adjusted horizon.

\textbf{Task lists.}\quad We provide the list of tasks in each benchmark, as shown below:

{\sloppy
\textbf{ProgramBench} (32): \texttt{ast-grep/ast-grep}, \texttt{axodotdev/oranda}, \texttt{chirlu/sox}, \texttt{dandavison/delta}, \texttt{danmar/cppcheck}, \texttt{doxygen/doxygen}, \texttt{drew-alleman/datasurgeon}, \texttt{duckdb/duckdb}, \texttt{ffmpeg/ffmpeg}, \texttt{go-critic/go-critic}, \texttt{gromacs/gromacs}, \texttt{hpjansson/chafa}, \texttt{ip7z/7zip}, \texttt{jesseduffield/lazygit}, \texttt{jgm/pandoc}, \texttt{johnkerl/miller}, \texttt{mgechev/revive}, \texttt{mkj/dropbear}, \texttt{osgeo/gdal}, \texttt{osgeo/proj}, \texttt{paradigmxyz/solar}, \texttt{parcel-bundler/lightningcss}, \texttt{php/php-src}, \texttt{rvben/rumdl}, \texttt{samtools/samtools}, \texttt{sqlite/sqlite}, \texttt{tinycc/tinycc}, \texttt{tree-sitter/tree-sitter}, \texttt{tstack/lnav}, \texttt{typst/typst}, \texttt{universal-ctags/ctags}, \texttt{zk-org/zk}.

\noindent\textbf{NL2RepoBench} (77): \texttt{aiofiles}, \texttt{arguably}, \texttt{arxiv-mcp-server}, \texttt{asteval}, \texttt{autojump}, \texttt{autopep8}, \texttt{binaryalert}, \texttt{bleach}, \texttt{boltons}, \texttt{box}, \texttt{cerberus}, \texttt{cherry}, \texttt{cookiecutter}, \texttt{databases}, \texttt{dbutils}, \texttt{decouple}, \texttt{deepdiff}, \texttt{dictdatabase}, \texttt{docopt-ng}, \texttt{emoji}, \texttt{fastapi-users}, \texttt{flask-restful}, \texttt{freezegun}, \texttt{frontmatter}, \texttt{ftfy}, \texttt{funcy}, \texttt{fuzzywuzzy}, \texttt{google-images-download}, \texttt{graphneuralnetwork}, \texttt{humanize}, \texttt{ipytest}, \texttt{jinja}, \texttt{jsonlines}, \texttt{justext}, \texttt{markupsafe}, \texttt{math-verify}, \texttt{mechanicalsoup}, \texttt{more-itertools}, \texttt{paillier}, \texttt{parse}, \texttt{pdfplumber-stable}, \texttt{plac}, \texttt{pss}, \texttt{pyperclip}, \texttt{pypinyin}, \texttt{pysondb-v2}, \texttt{pytest-cov}, \texttt{pytestify}, \texttt{python-dotenv}, \texttt{python-jose}, \texttt{python-pathspec}, \texttt{python-patterns}, \texttt{python-pytest-cases}, \texttt{python-slugify}, \texttt{pythonprojecttemplate}, \texttt{records}, \texttt{retrying}, \texttt{rich-click}, \texttt{schedule-master}, \texttt{schema}, \texttt{six}, \texttt{sklearn}, \texttt{sortedcontainers}, \texttt{sqlparse}, \texttt{stamina}, \texttt{tenacity}, \texttt{tinydb}, \texttt{trimming}, \texttt{typing\_extensions}, \texttt{uiautomator}, \texttt{unidecode}, \texttt{unittest-parametrize}, \texttt{verifiers}, \texttt{voluptuous}, \texttt{wifiphisher}, \texttt{wsgidav}, \texttt{xlrd}.

\noindent\textbf{Doc2RepoBench} (50): \texttt{absorb}, \texttt{akta}, \texttt{anymap}, \texttt{asyncmcp}, \texttt{audiolab}, \texttt{baml-agents}, \texttt{base-repository}, \texttt{bhopengraph}, \texttt{bubus}, \texttt{claude-statusline}, \texttt{codetoprompt}, \texttt{cognitive-dissonance-dspy}, \texttt{datanomy}, \texttt{doc2mark}, \texttt{dspy-micro-agent}, \texttt{encypher-ai}, \texttt{fastapi-crons}, \texttt{fieldflow}, \texttt{geopandas-ai}, \texttt{gerrit-code-review-mcp}, \texttt{heracles-ql}, \texttt{i2rt}, \texttt{jvm-mcp-server}, \texttt{kmoe-manga-downloader}, \texttt{langvio}, \texttt{llm-agents-from-scratch}, \texttt{mcp-interviewer}, \texttt{mcp-server-code-execution-mode}, \texttt{mcp-server-whisper}, \texttt{observe}, \texttt{ordnung}, \texttt{package-sampling}, \texttt{persistent-mind-model-v1.0}, \texttt{pmultiqc}, \texttt{pocketeer}, \texttt{podcast-creator}, \texttt{pwnkit}, \texttt{PXMeter}, \texttt{pyleak}, \texttt{pyMC\_core}, \texttt{pysqlscribe}, \texttt{python-toon}, \texttt{skillport}, \texttt{soundcalc}, \texttt{spectrum\_utils}, \texttt{sws}, \texttt{telegram-mcp}, \texttt{textual-plot}, \texttt{themefinder}, \texttt{zor}.

\noindent\textbf{TB2.1} (32): \texttt{bn-fit-modify}, \texttt{caffe-cifar-10}, \texttt{circuit-fibsqrt}, \texttt{compile-compcert}, \texttt{crack-7z-hash}, \texttt{custom-memory-heap-crash}, \texttt{distribution-search}, \texttt{dna-assembly}, \texttt{dna-insert}, \texttt{extract-moves-from-video}, \texttt{feal-differential-cryptanalysis}, \texttt{feal-linear-cryptanalysis}, \texttt{filter-js-from-html}, \texttt{fix-ocaml-gc}, \texttt{install-windows-3.11}, \texttt{llm-inference-batching-scheduler}, \texttt{mailman}, \texttt{make-mips-interpreter}, \texttt{mcmc-sampling-stan}, \texttt{mteb-leaderboard}, \texttt{mteb-retrieve}, \texttt{path-tracing}, \texttt{path-tracing-reverse}, \texttt{portfolio-optimization}, \texttt{protein-assembly}, \texttt{regex-chess}, \texttt{reshard-c4-data}, \texttt{rstan-to-pystan}, \texttt{schemelike-metacircular-eval}, \texttt{train-fasttext}, \texttt{video-processing}, \texttt{winning-avg-corewars}.

\noindent\textbf{TB-Lite} (44): \texttt{anomaly-detection-ranking}, \texttt{bash-log-processor-fix}, \texttt{basic-message-queue}, \texttt{battery-charging-optimization}, \texttt{book-portfolio-analysis}, \texttt{bracket-sequence-restoration}, \texttt{chained-forensic-extraction\_20260101\_011957}, \texttt{competitive-programming-solver}, \texttt{corrupted-filesystem-recovery}, \texttt{floor-plan-geometry}, \texttt{game-of-stones}, \texttt{git-repo-forensics}, \texttt{grid-pathfinding}, \texttt{grpc-plant-position-server}, \texttt{html-index-analysis}, \texttt{image-tile-identification}, \texttt{iot-device-registration-server}, \texttt{iris-dataset-classification}, \texttt{legal-summary-extraction}, \texttt{multi-server-configuration}, \texttt{network-log-normalization}, \texttt{pandas-numpy-data-analysis}, \texttt{parking-lot-pathfinding}, \texttt{pdf-table-parsing}, \texttt{permutation-construction-100k}, \texttt{pgn-chess-repair-puzzles}, \texttt{playing-card-recognition}, \texttt{prediction-model-evaluation}, \texttt{publisher-market-analysis}, \texttt{publisher-market-analysis-v2}, \texttt{sakila-sqlite-queries}, \texttt{sales-data-csv-analysis}, \texttt{security-breach-incident-response}, \texttt{security-incident-log-analysis}, \texttt{server-log-analysis}, \texttt{service-deployment-wave-planner}, \texttt{simple-database-query-tool}, \texttt{sql-injection-forensics}, \texttt{submission\_a63937a5\_20251224\_152124}, \texttt{symlink-chain-traversal}, \texttt{sympy-bug-fix}, \texttt{token-auth-websocket}, \texttt{tsl-test-case-generation}, \texttt{word-derangement-mapping}.
\par}


\section{Construction of the Swarm-Gain Figure}
\label{app:hero}

Figure~\ref{fig:hero} reports, for each benchmark, the relative change in mean reward from the one-worker swarm to $n{=}4$ and $n{=}8$ workers within a fixed configuration. Each model uses its primary harness with Full communication: \ours{} with separate workspaces for Qwen3.8-27B (Table~\ref{tab:qwen38-configuration-results}) and Agensh for GLM-5.3-Flash (Table~\ref{tab:glm53-configuration-results}). Labels give the one-worker mean reward. Whiskers at $n{=}4$ and $n{=}8$ propagate the run standard deviations while holding the one-worker mean fixed.
Averaging over all configurations instead, the three stronger models still end 9--10\% above SAS at $n{=}8$, whereas Qwen3.5-9B falls to 21\% below it, driven by Agensh, which scores near zero on NL2RepoBench with this model (Tables~\ref{tab:gpt6-configuration-results}--\ref{tab:qwen38-configuration-results}).

\section{Additional Results for Frontier Swarms}
\label{app:frontier}


\begin{table*}[t]
\centering
\setlength{\tabcolsep}{5pt}
\renewcommand{\arraystretch}{1.15}
\caption{\textbf{Effect of Communication Channels and Harness Design with GPT-6-Luna.}
Mean reward ($\pm$ standard deviation over three runs) for SAS, \ours{} with shared and separate workspaces, and Agensh under three communication configurations; checkmarks indicate available communication tools. \textbf{Boldface} marks the best result in each column.}
\label{tab:gpt6-configuration-results}
\resizebox{\textwidth}{!}{%
\begin{tabular}{l*{13}{c}}
\toprule
 & & \multicolumn{3}{c}{\textbf{Communication}} & \multicolumn{3}{c}{\textbf{NL2RepoBench}~\cite{ding2025nl2repobench}} & \multicolumn{3}{c}{\textbf{ProgramBench}~\cite{yang2026programbench}} & \multicolumn{3}{c}{\textbf{TB2.1}~\cite{buchanan2026terminalbench21}} \\
\cmidrule(lr){3-5}\cmidrule(lr){6-8}\cmidrule(lr){9-11}\cmidrule(lr){12-14}
\textbf{Method} & \textbf{Workspace} & PR & Board & Direct & $n=1$ & $n=4$ & $n=8$ & $n=1$ & $n=4$ & $n=8$ & $n=1$ & $n=4$ & $n=8$ \\
\midrule
SAS & & & & & 50.0\,{\scriptsize\(\pm\) 0.9} & - & - & 31.7\,{\scriptsize\(\pm\) 1.2} & - & - & 59.4\,{\scriptsize\(\pm\) 5.4} & - & - \\
\midrule
\multirow{2}{*}{\ours{}} & Shared & \cmark & \cmark & \cmark & \textbf{50.7}\,{\scriptsize\(\pm\) 0.2} & \textbf{52.5}\,{\scriptsize\(\pm\) 0.5} & \textbf{50.9}\,{\scriptsize\(\pm\) 1.9} & 33.5\,{\scriptsize\(\pm\) 0.5} & 35.1\,{\scriptsize\(\pm\) 2.3} & 37.9\,{\scriptsize\(\pm\) 1.3} & 65.6\,{\scriptsize\(\pm\) 3.1} & \textbf{77.1}\,{\scriptsize\(\pm\) 4.8} & \textbf{75.0}\,{\scriptsize\(\pm\) 3.1} \\
& Separate & \cmark & \cmark & \cmark & 48.4\,{\scriptsize\(\pm\) 2.1} & 51.9\,{\scriptsize\(\pm\) 1.8} & 50.2\,{\scriptsize\(\pm\) 2.1} & 26.3\,{\scriptsize\(\pm\) 1.5} & 22.7\,{\scriptsize\(\pm\) 3.2} & 19.1\,{\scriptsize\(\pm\) 2.0} & \textbf{66.7}\,{\scriptsize\(\pm\) 4.8} & 69.8\,{\scriptsize\(\pm\) 1.8} & 71.9\,{\scriptsize\(\pm\) 5.4} \\
\midrule
\multirow{3}{*}{Agensh~\cite{zhan2026agenshscalingorganizationalintelligence}} & Separate & \cmark & \cmark & \cmark & 47.2\,{\scriptsize\(\pm\) 2.2} & 49.6\,{\scriptsize\(\pm\) 2.0} & 49.5\,{\scriptsize\(\pm\) 1.3} & \textbf{35.5}\,{\scriptsize\(\pm\) 1.0} & \textbf{39.7}\,{\scriptsize\(\pm\) 0.5} & \textbf{42.8}\,{\scriptsize\(\pm\) 0.3} & 56.3\,{\scriptsize\(\pm\) 10.8} & 64.6\,{\scriptsize\(\pm\) 10.1} & 65.6\,{\scriptsize\(\pm\) 6.3} \\
& Separate & \cmark & \cmark & & 47.3\,{\scriptsize\(\pm\) 2.9} & 48.7\,{\scriptsize\(\pm\) 3.5} & 48.4\,{\scriptsize\(\pm\) 1.8} & 34.3\,{\scriptsize\(\pm\) 0.4} & 38.6\,{\scriptsize\(\pm\) 0.5} & 41.0\,{\scriptsize\(\pm\) 2.9} & 58.3\,{\scriptsize\(\pm\) 1.8} & 56.3\,{\scriptsize\(\pm\) 11.3} & 55.2\,{\scriptsize\(\pm\) 6.5} \\
& Separate & \cmark & & & 47.2\,{\scriptsize\(\pm\) 1.4} & 48.3\,{\scriptsize\(\pm\) 2.1} & 50.0\,{\scriptsize\(\pm\) 1.4} & 34.4\,{\scriptsize\(\pm\) 1.5} & 39.0\,{\scriptsize\(\pm\) 0.9} & 42.0\,{\scriptsize\(\pm\) 0.9} & 60.4\,{\scriptsize\(\pm\) 4.8} & 60.4\,{\scriptsize\(\pm\) 4.8} & 63.5\,{\scriptsize\(\pm\) 1.8} \\
\bottomrule
\end{tabular}%
}

\vspace{1.2em}
\centering
\setlength{\tabcolsep}{5pt}
\renewcommand{\arraystretch}{1.15}
\caption{\textbf{Effect of Communication Channels and Harness Design with GLM-5.3-Flash.} Same setup as Table~\ref{tab:gpt6-configuration-results}.}
\label{tab:glm53-configuration-results}
\resizebox{\textwidth}{!}{%
\begin{tabular}{l*{13}{c}}
\toprule
 & & \multicolumn{3}{c}{\textbf{Communication}} & \multicolumn{3}{c}{\textbf{NL2RepoBench}~\cite{ding2025nl2repobench}} & \multicolumn{3}{c}{\textbf{ProgramBench}~\cite{yang2026programbench}} & \multicolumn{3}{c}{\textbf{TB2.1}~\cite{buchanan2026terminalbench21}} \\
\cmidrule(lr){3-5}\cmidrule(lr){6-8}\cmidrule(lr){9-11}\cmidrule(lr){12-14}
\textbf{Method} & \textbf{Workspace} & PR & Board & Direct & $n=1$ & $n=4$ & $n=8$ & $n=1$ & $n=4$ & $n=8$ & $n=1$ & $n=4$ & $n=8$ \\
\midrule
SAS & & & & & 49.7\,{\scriptsize\(\pm\) 2.2} & - & - & 30.5\,{\scriptsize\(\pm\) 1.9} & - & - & \textbf{58.3}\,{\scriptsize\(\pm\) 7.9} & - & - \\
\midrule
\multirow{2}{*}{\ours{}} & Shared & \cmark & \cmark & \cmark & \textbf{51.9}\,{\scriptsize\(\pm\) 2.2} & \textbf{57.1}\,{\scriptsize\(\pm\) 1.6} & \textbf{56.1}\,{\scriptsize\(\pm\) 1.4} & 26.1\,{\scriptsize\(\pm\) 4.4} & 32.0\,{\scriptsize\(\pm\) 2.5} & 36.8\,{\scriptsize\(\pm\) 2.3} & 56.3\,{\scriptsize\(\pm\) 3.1} & \textbf{66.7}\,{\scriptsize\(\pm\) 6.5} & 61.5\,{\scriptsize\(\pm\) 7.2} \\
& Separate & \cmark & \cmark & \cmark & 46.6\,{\scriptsize\(\pm\) 1.5} & 54.6\,{\scriptsize\(\pm\) 2.3} & 55.6\,{\scriptsize\(\pm\) 1.8} & 30.7\,{\scriptsize\(\pm\) 3.1} & 25.4\,{\scriptsize\(\pm\) 2.9} & 25.7\,{\scriptsize\(\pm\) 1.5} & 49.0\,{\scriptsize\(\pm\) 4.8} & 64.6\,{\scriptsize\(\pm\) 3.6} & \textbf{69.8}\,{\scriptsize\(\pm\) 11.0} \\
\midrule
\multirow{3}{*}{Agensh~\cite{zhan2026agenshscalingorganizationalintelligence}} & Separate & \cmark & \cmark & \cmark & 41.5\,{\scriptsize\(\pm\) 2.3} & 47.6\,{\scriptsize\(\pm\) 0.6} & 49.3\,{\scriptsize\(\pm\) 1.7} & \textbf{32.0}\,{\scriptsize\(\pm\) 0.7} & \textbf{38.1}\,{\scriptsize\(\pm\) 2.1} & \textbf{40.7}\,{\scriptsize\(\pm\) 1.6} & 50.0\,{\scriptsize\(\pm\) 12.5} & 61.5\,{\scriptsize\(\pm\) 4.8} & 59.4\,{\scriptsize\(\pm\) 3.1} \\
& Separate & \cmark & \cmark & & 41.5\,{\scriptsize\(\pm\) 0.9} & 46.0\,{\scriptsize\(\pm\) 1.9} & 46.8\,{\scriptsize\(\pm\) 0.8} & 31.0\,{\scriptsize\(\pm\) 2.6} & 35.0\,{\scriptsize\(\pm\) 1.6} & 40.1\,{\scriptsize\(\pm\) 2.7} & 42.7\,{\scriptsize\(\pm\) 11.0} & 61.5\,{\scriptsize\(\pm\) 4.8} & 65.6\,{\scriptsize\(\pm\) 3.1} \\
& Separate & \cmark & & & 42.1\,{\scriptsize\(\pm\) 1.5} & 44.7\,{\scriptsize\(\pm\) 1.2} & 49.0\,{\scriptsize\(\pm\) 1.2} & 31.0\,{\scriptsize\(\pm\) 1.8} & 36.6\,{\scriptsize\(\pm\) 2.1} & 38.8\,{\scriptsize\(\pm\) 0.3} & 43.8\,{\scriptsize\(\pm\) 0.0} & 62.5\,{\scriptsize\(\pm\) 8.3} & 60.4\,{\scriptsize\(\pm\) 1.8} \\
\bottomrule
\end{tabular}%
}

\end{table*}

\begin{figure*}[!p]
    \centering
    \captionsetup[subfigure]{font=small,justification=raggedright,singlelinecheck=false,skip=2pt}
    \subcaptionbox[Reward over a run]{\textbf{Reward over a run.} Graded checkpoints for Agensh Full, with dotted lines marking SAS final mean reward.\label{fig:frontier-dyn-harness}}[\linewidth]{%
        \includegraphics[width=\linewidth]{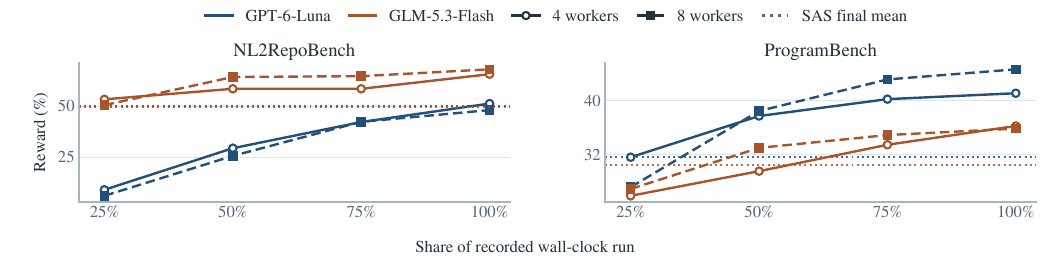}}
    \par\smallskip
    \subcaptionbox[Best-of-three reward gap to SAS]{\textbf{Best-of-three reward gap to SAS.} For each task, both systems keep their highest reward across three trials. The dotted line marks parity.\label{fig:frontier-mean-pass3}}[\linewidth]{%
        \includegraphics[width=\linewidth]{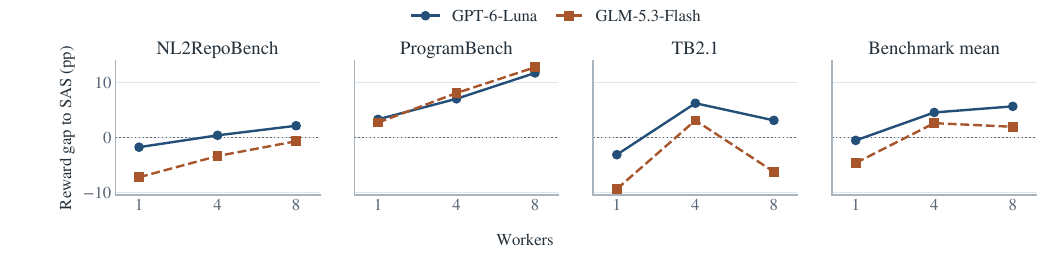}}
    \par\smallskip
    \subcaptionbox[Agensh activity by swarm size]{\textbf{Agensh activity by swarm size.} Mean counts per run over up to 30 matched task--trial pairs per configuration, with eight pairs for GPT-6-Luna on ProgramBench at $n{=}8$. Dotted lines mark SAS model-call means.\label{fig:frontier-harness-activity}}[\linewidth]{%
        \includegraphics[width=\linewidth]{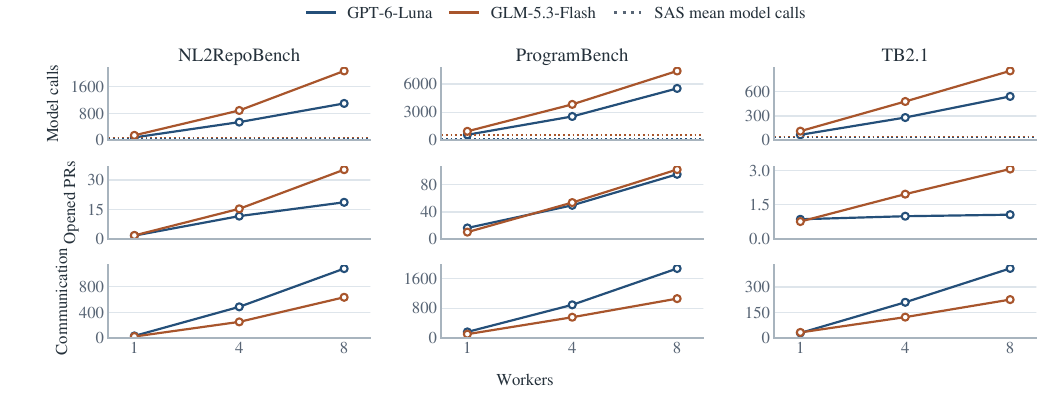}}
    \par\smallskip
    \subcaptionbox[SAS adjusted-time budget use]{\textbf{SAS adjusted-time budget use.} Share of runs that ended by each fraction of the budget. Runs recorded above budget stay in the denominator. One GPT-6-Luna TB2.1 trial was excluded because its matched pair had flagged accounting.\label{fig:frontier-sas-budget}}[\linewidth]{%
        \includegraphics[width=\linewidth]{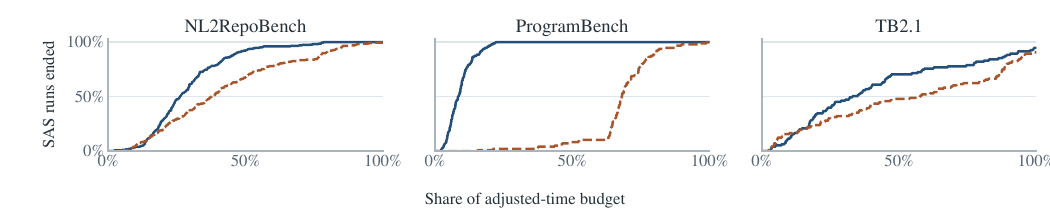}}
    \caption[Frontier Agensh performance, activity, and SAS budget use]{\textbf{Frontier Agensh performance, activity, and SAS budget use.} Model colors are consistent across panels.}
    \label{fig:frontier-compact-performance}
    \label{fig:frontier-compact-activity-budget}
\end{figure*}

\begin{figure*}[!p]
    \centering
    \subcaptionbox[Task outcomes and marginal scaling for Agensh]{\textbf{Task outcomes and marginal scaling for Agensh.} The upper panels count tasks with lower, tied, or higher mean reward across three trials for each comparison. The lower panels rank tasks by the reward change from four to eight workers. Dashed lines mark the mean change.\label{fig:frontier-task-outcomes}}[\linewidth]{%
        \includegraphics[width=0.72\linewidth]{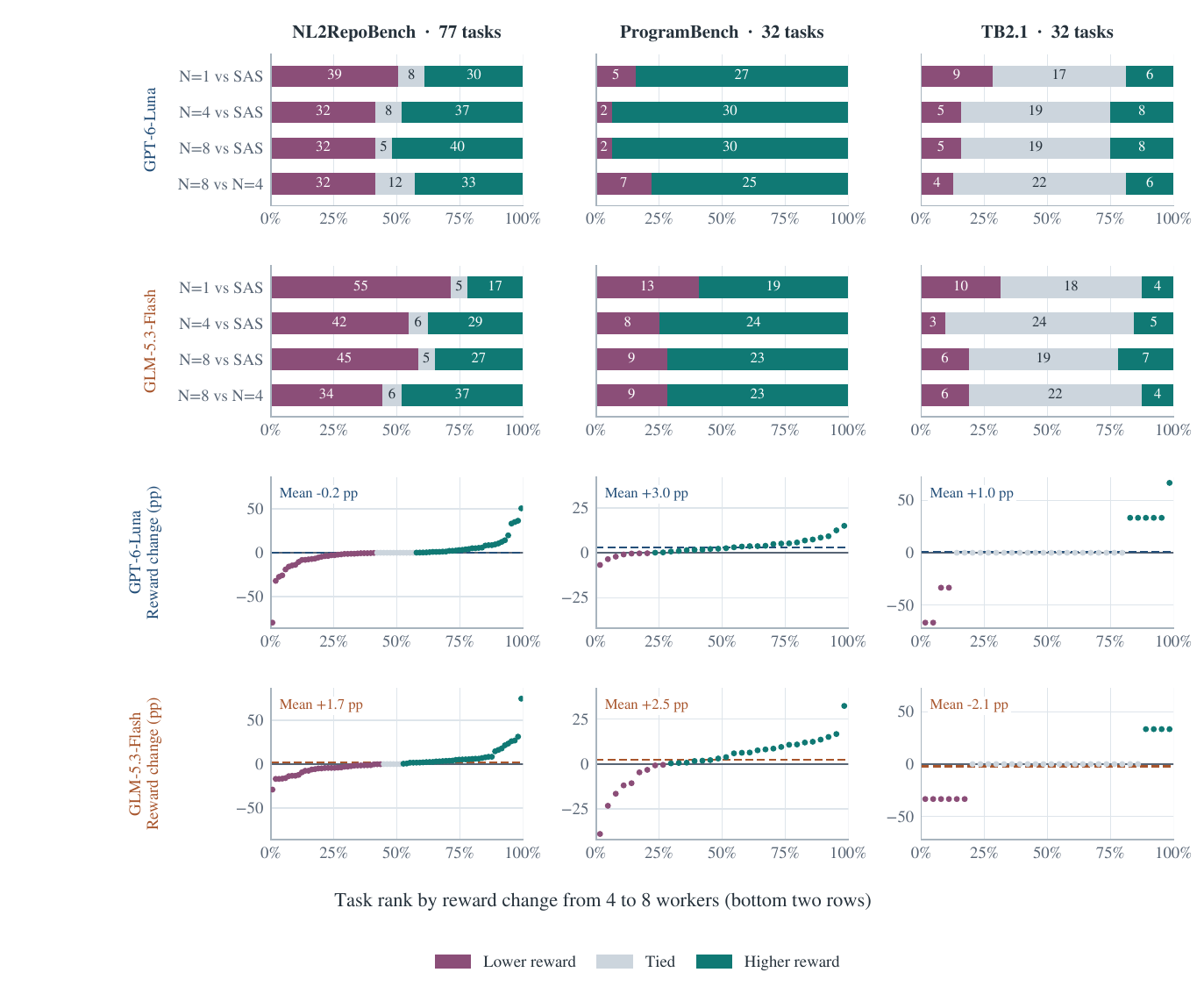}}
    \par\medskip
    \subcaptionbox[Communication counts in \ours{} Shared]{\textbf{Communication counts in \ours{} Shared.} Bars show mean successful posts per run at $n{=}4$ (hatched) and $n{=}8$ (solid). Upper row: counts by channel, with direct messages (DM), broadcasts, Board posts, and PR/issue posts. Lower row: counts by author-declared Board post type (Obs.: observed, Patch: patch summary, Prog.: progress). We average three complete runs per task and weight tasks equally. Whiskers give 95\% task-bootstrap intervals. ProgramBench includes 26--28 of 32 tasks per setting. Vertical scales vary by panel.\label{fig:frontier-communication-channels}}[\linewidth]{%
        \includegraphics[width=0.9\linewidth]{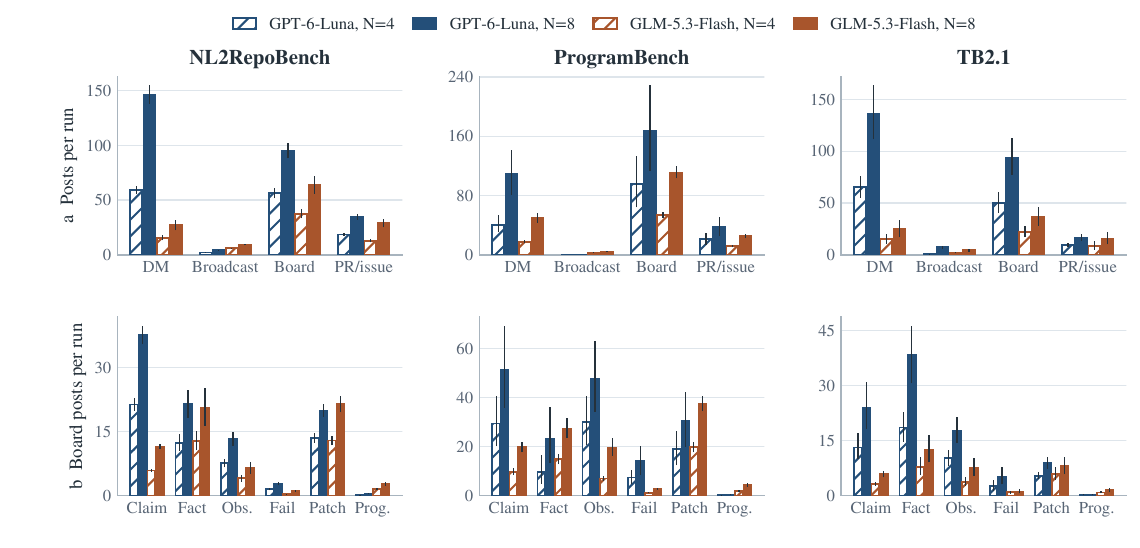}}
    \caption[Frontier task-level scaling and communication counts]{\textbf{Frontier task-level scaling and communication counts} for GPT-6-Luna and GLM-5.3-Flash.}
    \label{fig:frontier-task-comm}
\end{figure*}

This appendix gives the full frontier results. For Agensh Full, we report reward over a run, best-of-three gaps to SAS, activity counts, and task-level scaling (Figures~\ref{fig:frontier-dyn-harness}, \ref{fig:frontier-mean-pass3}, \ref{fig:frontier-harness-activity}, and~\ref{fig:frontier-task-outcomes}). We also show how much of the adjusted-time budget SAS uses and how frontier agents use communication channels. The contribution analysis is in Appendix~\ref{app:edges}.

\textbf{Reward over a run.} We grade the last documented checkpoint at or before 25\%, 50\%, and 75\% of the recorded wall-clock window and grade the final submission at 100\%. Figure~\ref{fig:frontier-dyn-harness} retains the Agensh runs with grades at all four checkpoints and a complete shared-workspace \ours{} match by benchmark, model, swarm size, task, and trial. The resulting subsets contain 20--144 runs per curve, and their endpoints can differ from the full-cohort rewards. On ProgramBench with GPT-6-Luna, eight workers start behind four at the first graded checkpoint, catch up by halfway, and finish 3.5~pp ahead in this subset. The SAS line shows its final benchmark mean.

\textbf{Gap to SAS.} Figure~\ref{fig:frontier-mean-pass3} plots best-of-three reward gaps for each benchmark and the equally weighted benchmark mean. On ProgramBench, the best-of-three lead at $n{=}8$ is 11.8~pp for GPT-6-Luna and 12.8~pp for GLM-5.3-Flash. On TB2.1, the best-of-three gap falls from four to eight workers for both models, and GLM-5.3-Flash ends 6.2~pp below SAS.

\textbf{Harness activity.} Figure~\ref{fig:frontier-harness-activity} reports Agensh Full activity averaged over up to 30 matched task--trial pairs per configuration. At $n{=}1$, Agensh makes 1.5--6.3$\times$ as many model calls as SAS across the six model--benchmark settings. At $n{=}8$, it makes 14.1--60.0$\times$ as many. Activity grows with swarm size on every benchmark. TB2.1 runs open at most about three pull requests, in line with its limited separable work, and GPT-6-Luna makes more communication calls than GLM-5.3-Flash at four and eight workers. The communication activity counts include explicit tool references in Code Mode scripts as a proxy for calls.


\textbf{SAS budget use.} Figure~\ref{fig:frontier-sas-budget} shows how early SAS runs terminate relative to the adjusted-time budget. On ProgramBench, all 96 SAS runs per model end more than 30 adjusted seconds before the budget. Early endings include both agent-declared completions and runtime errors.

\textbf{Task-level scaling.} On ProgramBench, the mean reward across three trials improves from four to eight Agensh workers on 25 of 32 tasks for GPT-6-Luna and 23 of 32 for GLM-5.3-Flash (Figure~\ref{fig:frontier-task-outcomes}). On TB2.1, the corresponding means tie on 22 and 17 of 32 tasks, respectively.


\textbf{Recorded communication in Agensh.} PR/issue activity is the largest category at $n{=}8$ for both models on all three benchmarks. Board and messaging activity also grow from four to eight workers in most settings.


\textbf{Communication channels.} Figure~\ref{fig:frontier-communication-channels} shows mean post counts by channel and Board post type for \ours{} with a shared workspace. In the corresponding task-normalized shares, GLM-5.3-Flash posts most on the Board on every benchmark (51--63\%), whereas GPT-6-Luna relies most on direct messages on NL2RepoBench and TB2.1 (45--53\%)%
. On the Board, GPT-6-Luna most often posts claims and GLM-5.3-Flash patch summaries on NL2RepoBench and ProgramBench, while facts dominate on TB2.1 for both. %
In addition, GPT-6-Luna's direct-message share on ProgramBench grows from 33\% to 42\% at $n{=}8$, broadcasts stay below 10\% of posts, and failure reports and progress updates are rare (below 7\% and 5\% of Board posts).

\section{Additional Results for Open-Weight Swarms}
\label{app:oss}

\begin{table*}[t]
\centering
\setlength{\tabcolsep}{5pt}
\renewcommand{\arraystretch}{1.15}
\caption{\textbf{Effect of Communication Channels and Harness Design with Qwen3.5-9B.}
Mean reward ($\pm$ standard deviation over three runs) for SAS, \ours{} with shared and separate workspaces, and Agensh.
Checkmarks indicate available communication tools. No configuration uses explicit work delegation.
\textbf{Boldface} marks the best result in each benchmark and swarm-size column, excluding \ours{} with shared workspaces.}
\label{tab:qwen35-configuration-results}
\resizebox{\textwidth}{!}{%
\begin{tabular}{lc*{12}{c}}
\toprule
 & & \multicolumn{3}{c}{\textbf{Communication}}
 & \multicolumn{3}{c}{\textbf{NL2RepoBench}~\cite{ding2025nl2repobench}}
 & \multicolumn{3}{c}{\textbf{Doc2RepoBench}~\cite{chen2026beyondswe}}
 & \multicolumn{3}{c}{\textbf{TB-Lite}~\cite{openthoughts2026tblite}} \\
\cmidrule(lr){3-5}\cmidrule(lr){6-8}\cmidrule(lr){9-11}\cmidrule(lr){12-14}
\textbf{Method} & \textbf{Workspace}
 & PR & Board & Direct
 & $n{=}1$ & $n{=}4$ & $n{=}8$
 & $n{=}1$ & $n{=}4$ & $n{=}8$
 & $n{=}1$ & $n{=}4$ & $n{=}8$ \\
\midrule
SAS & & & & &
\textbf{10.6}\,{\scriptsize\(\pm\) 0.8} & - & - &
3.2\,{\scriptsize\(\pm\) 2.9} & - & - &
\textbf{46.7}\,{\scriptsize\(\pm\) 4.3} & - & - \\
\midrule
\multirow{4}{*}{\ours{}}
& Shared & \cmark & \cmark & \cmark &
9.5\,{\scriptsize\(\pm\) 1.2} &
8.4\,{\scriptsize\(\pm\) 0.7} &
7.3\,{\scriptsize\(\pm\) 0.9} &
5.2\,{\scriptsize\(\pm\) 1.8} &
4.3\,{\scriptsize\(\pm\) 1.6} &
9.0\,{\scriptsize\(\pm\) 2.1} &
41.0\,{\scriptsize\(\pm\) 3.9} &
49.9\,{\scriptsize\(\pm\) 5.6} &
45.4\,{\scriptsize\(\pm\) 3.4} \\
& Separate & \cmark & \cmark & \cmark &
8.6\,{\scriptsize\(\pm\) 1.7} &
9.5\,{\scriptsize\(\pm\) 1.9} &
\textbf{10.8}\,{\scriptsize\(\pm\) 1.3} &
4.9\,{\scriptsize\(\pm\) 3.6} &
6.3\,{\scriptsize\(\pm\) 1.5} &
11.5\,{\scriptsize\(\pm\) 3.1} &
30.6\,{\scriptsize\(\pm\) 6.3} &
40.6\,{\scriptsize\(\pm\) 2.1} &
42.2\,{\scriptsize\(\pm\) 5.2} \\
& Separate & \cmark & \cmark & &
7.2\,{\scriptsize\(\pm\) 0.7} &
8.7\,{\scriptsize\(\pm\) 1.4} &
9.2\,{\scriptsize\(\pm\) 0.8} &
5.2\,{\scriptsize\(\pm\) 3.1} &
5.2\,{\scriptsize\(\pm\) 0.2} &
\textbf{11.9}\,{\scriptsize\(\pm\) 2.8} &
33.5\,{\scriptsize\(\pm\) 5.9} &
29.4\,{\scriptsize\(\pm\) 2.3} &
\textbf{42.7}\,{\scriptsize\(\pm\) 9.7} \\
& Separate & \cmark & & &
8.7\,{\scriptsize\(\pm\) 1.2} &
\textbf{9.6}\,{\scriptsize\(\pm\) 0.5} &
8.9\,{\scriptsize\(\pm\) 0.7} &
\textbf{5.5}\,{\scriptsize\(\pm\) 4.6} &
\textbf{6.7}\,{\scriptsize\(\pm\) 2.5} &
8.2\,{\scriptsize\(\pm\) 2.4} &
26.8\,{\scriptsize\(\pm\) 8.3} &
35.5\,{\scriptsize\(\pm\) 10.8} &
37.5\,{\scriptsize\(\pm\) 3.1} \\
\midrule
Agensh~\cite{zhan2026agenshscalingorganizationalintelligence}
& Separate & \cmark & \cmark & \cmark &
0.6\,{\scriptsize\(\pm\) 0.5} &
0.4\,{\scriptsize\(\pm\) 0.6} &
1.1\,{\scriptsize\(\pm\) 0.8} &
0.6\,{\scriptsize\(\pm\) 1.0} &
0.0\,{\scriptsize\(\pm\) 0.0} &
0.4\,{\scriptsize\(\pm\) 0.7} &
42.0\,{\scriptsize\(\pm\) 6.5} &
\textbf{47.3}\,{\scriptsize\(\pm\) 4.2} &
41.5\,{\scriptsize\(\pm\) 0.8} \\
\bottomrule
\end{tabular}%
}
\end{table*}

\begin{table*}[t]
\centering
\setlength{\tabcolsep}{5pt}
\renewcommand{\arraystretch}{1.15}
\caption{\textbf{Effect of Communication Channels and Harness Design with Qwen3.8-27B.}
Same setup as Table~\ref{tab:qwen35-configuration-results}.}
\label{tab:qwen38-configuration-results}
\resizebox{\textwidth}{!}{%
\begin{tabular}{lc*{12}{c}}
\toprule
 & & \multicolumn{3}{c}{\textbf{Communication}}
 & \multicolumn{3}{c}{\textbf{NL2RepoBench}~\cite{ding2025nl2repobench}}
 & \multicolumn{3}{c}{\textbf{Doc2RepoBench}~\cite{chen2026beyondswe}}
 & \multicolumn{3}{c}{\textbf{TB2.1}~\cite{buchanan2026terminalbench21}} \\
\cmidrule(lr){3-5}\cmidrule(lr){6-8}\cmidrule(lr){9-11}\cmidrule(lr){12-14}
\textbf{Method} & \textbf{Workspace}
 & PR & Board & Direct
 & $n{=}1$ & $n{=}4$ & $n{=}8$
 & $n{=}1$ & $n{=}4$ & $n{=}8$
 & $n{=}1$ & $n{=}4$ & $n{=}8$ \\
\midrule
SAS & & & & &
\textbf{34.8}\,{\scriptsize\(\pm\) 1.2} & - & - &
\textbf{47.2}\,{\scriptsize\(\pm\) 3.6} & - & - &
\textbf{43.8}\,{\scriptsize\(\pm\) 5.4} & - & - \\
\midrule
\multirow{4}{*}{\ours{}}
& Shared & \cmark & \cmark & \cmark &
26.5\,{\scriptsize\(\pm\) 1.3} &
35.7\,{\scriptsize\(\pm\) 0.5} &
40.8\,{\scriptsize\(\pm\) 2.5} &
39.5\,{\scriptsize\(\pm\) 5.1} &
53.1\,{\scriptsize\(\pm\) 1.4} &
51.1\,{\scriptsize\(\pm\) 0.3} &
41.7\,{\scriptsize\(\pm\) 3.6} &
49.0\,{\scriptsize\(\pm\) 9.6} &
51.0\,{\scriptsize\(\pm\) 6.5} \\
& Separate & \cmark & \cmark & \cmark &
27.3\,{\scriptsize\(\pm\) 2.9} &
32.6\,{\scriptsize\(\pm\) 1.0} &
36.0\,{\scriptsize\(\pm\) 1.3} &
42.2\,{\scriptsize\(\pm\) 3.0} &
\textbf{51.2}\,{\scriptsize\(\pm\) 2.5} &
\textbf{54.3}\,{\scriptsize\(\pm\) 2.3} &
34.4\,{\scriptsize\(\pm\) 8.3} &
46.9\,{\scriptsize\(\pm\) 0.0} &
\textbf{53.1}\,{\scriptsize\(\pm\) 3.1} \\
& Separate & \cmark & \cmark & &
25.8\,{\scriptsize\(\pm\) 2.4} &
\textbf{37.5}\,{\scriptsize\(\pm\) 1.6} &
\textbf{41.4}\,{\scriptsize\(\pm\) 1.7} &
45.2\,{\scriptsize\(\pm\) 1.8} &
48.7\,{\scriptsize\(\pm\) 3.6} &
52.4\,{\scriptsize\(\pm\) 0.5} &
40.6\,{\scriptsize\(\pm\) 0.0} &
\textbf{50.0}\,{\scriptsize\(\pm\) 0.0} &
52.1\,{\scriptsize\(\pm\) 4.8} \\
& Separate & \cmark & & &
25.9\,{\scriptsize\(\pm\) 0.6} &
32.8\,{\scriptsize\(\pm\) 0.3} &
38.7\,{\scriptsize\(\pm\) 1.3} &
41.0\,{\scriptsize\(\pm\) 4.7} &
49.2\,{\scriptsize\(\pm\) 3.2} &
49.9\,{\scriptsize\(\pm\) 0.5} &
30.2\,{\scriptsize\(\pm\) 1.8} &
43.8\,{\scriptsize\(\pm\) 5.4} &
51.0\,{\scriptsize\(\pm\) 4.8} \\
\midrule
Agensh~\cite{zhan2026agenshscalingorganizationalintelligence}
& Separate & \cmark & \cmark & \cmark &
27.9\,{\scriptsize\(\pm\) 1.8} &
32.0\,{\scriptsize\(\pm\) 1.5} &
32.5\,{\scriptsize\(\pm\) 0.5} &
37.6\,{\scriptsize\(\pm\) 2.5} &
45.2\,{\scriptsize\(\pm\) 0.9} &
47.6\,{\scriptsize\(\pm\) 0.7} &
39.6\,{\scriptsize\(\pm\) 3.9} &
46.9\,{\scriptsize\(\pm\) 5.1} &
47.9\,{\scriptsize\(\pm\) 5.9} \\
\bottomrule
\end{tabular}%
}
\end{table*}

\subsection{How Swarms Communicate and Adapt Their Coordination}
\label{sec:oss-communication-behavior}
To investigate how agents use the communication layers of \ours, we define three observable behavioral dimensions using deterministic rules without an LLM judge.
We compare Qwen3.8-27B and Qwen3.5-9B in the separate-workspace configuration with $n=8$ agents, using the joint logs of all three levels of communication layers as defined earlier (Full, PR + Board, and PR-only).

\begin{itemize}[nosep,leftmargin=18pt]
    \item \textbf{Two-way Communication.}
    Under Separate Full, we report the fraction of sessions containing
    a directed message, a reciprocal message pair, or an acknowledged
    request.
    A reciprocal pair requires $A\!\rightarrow\!B$ followed by
    $B\!\rightarrow\!A$ within 120 wall-clock seconds; acknowledged
    requests additionally require request and acknowledgement cues.

    \item \textbf{Cross-worker Progress Awareness.}
    We measure (i) the number of Board CLAIMs explicitly mentioning another valid worker and (ii) the number of cross-worker artifact citation relays per session.
    A relay occurs when another worker first references a specific file within 300 seconds of its first mention by a peer. To compare Separate Full with PR + Board, we count relays only on their shared Board and PR surfaces, excluding Direct messages in
    both settings. We report the relative change in each mean count after Direct is removed; these references are proxies for progress awareness, rather than evidence that code was transferred or understood.

    \item \textbf{Session-level PR Discussion.} We report the fraction of sessions in which at least one PR receives a nonempty comment from an agent other than its author.
    Comparing this metric across the three Separate configurations tests whether available channels redirect visible discussion
    toward PR threads.
\end{itemize}

\begin{figure*}[h]
    \centering
    \includegraphics[width=0.8\linewidth]{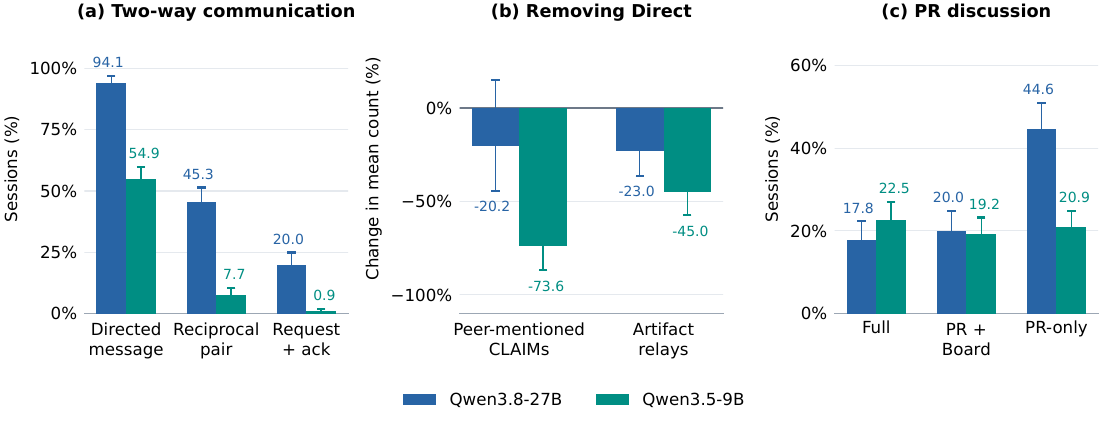}
    \vspace{-0.7em}
    \caption{\textbf{Communication behavior of open-weight swarms} with separate workspaces and $n{=}8$. (a)~Share of Full sessions with a directed message, a reciprocal pair, or an acknowledged request. (b)~Relative change in peer-mentioned Board CLAIMs and Board/PR artifact relays per session when Direct is removed (Full to PR + Board). (c)~Share of sessions with a cross-author PR comment in each configuration.}
    \label{fig:oss-communication-behavior}
\end{figure*}

\textbf{Analysis (Figure~\ref{fig:oss-communication-behavior}).}\quad
\textbf{Sending messages does not ensure two-way communication.}
For Qwen3.8-27B, 94.1\% of Full sessions contain a directed message, but only 45.3\% contain a reciprocal pair and 20.0\% contain an acknowledged request. The gap is larger for Qwen3.5-9B, with corresponding rates of 54.9\%, 7.7\%, and 0.9\%. Thus, access to communication tools does not ensure timely exchanges, especially for the smaller model.

\textbf{Direct messaging may support awareness of peer progress.}
Removing Direct reduces the mean number of peer-mentioned CLAIMs per session by 20.2\% for Qwen3.8-27B (0.197 to 0.157) and 73.6\% for Qwen3.5-9B (0.169 to 0.045). Artifact relays on Board and PR surfaces also decline: by 23.0\% for the 27B model (1.376 to 1.059) and 45.0\% for the 9B model (2.960 to 1.629). Both relay measurements exclude Direct messages, so the decline is not simply a result of removing the channel being counted. These patterns suggest that Direct messaging can encourage agents to reference peers and their artifacts. However, the 27B CLAIM change remains uncertain, with a bootstrap interval spanning zero change.

\textbf{Models differ in how they adapt to channel restrictions.}
For Qwen3.8-27B, the fraction of sessions with cross-author PR discussion rises from 17.8\% under Full to 20.0\% with PR + Board and 44.6\% with PR-only. Discussion therefore becomes more concentrated in PR threads as other channels are removed. Qwen3.5-9B shows no comparable trend at $n{=}8$, with rates of 22.5\%, 19.2\%, and 20.9\%. Together with its sparse two-way exchanges, this suggests that channel design can redirect existing communication more readily than induce coordination in a model that rarely engages with peers. More PR discussion alone, however, does not establish better reviews or higher task reward.

\section{Anticipated Edges: Detection Rules and Contribution Analysis}
\label{app:edges}
This appendix supports two findings about anticipated edges: they emerge unevenly, and lasting contributions concentrate in few workers. It first gives the detection rules behind Figure~\ref{fig:edges-same-metrics}, which applies identical rules and aggregation to both model families, and then measures who contributes to the final solution and which merged gains last. Frontier values are recomputed from normalized traces; open-weight values use archived counts from the same detector, of which 1,216 of 1,908 task-trials were independently replayed and matched. Task sets match on NL2RepoBench and TB2.1; Doc2RepoBench appears only for open-weight and ProgramBench only for frontier models.

\textbf{Detection rules.} \begin{itemize}[nosep,leftmargin=18pt]
    \item \textbf{Parallel Independent Development.}
    Agents work concurrently on different parts of a task and combine their contributions with little conflict. A qualifying instance requires two agents to modify disjoint source files, with observed write-to-commit windows overlapping by at least 30 seconds and both contributions integrated and retained.
    \item \textbf{Pipelined Verification.}
    One agent verifies a candidate while another continues development or integration. A qualifying instance requires a successful test-like verification operation lasting at least two seconds that overlaps another agent's completion of an eventually retained commit or advancement of accepted main. For the latter, the checking agent's candidate must be delivered after verification.
    \item \textbf{Parallel Competitive Exploration.}
    Agents explore alternative solutions concurrently, adopt an accepted candidate, and build on it. A qualifying instance requires independent candidates that modify the same source file to different contents, are committed within 300 seconds, and have observed work windows overlapping by at least 30 seconds. One candidate must be accepted and retained, after which the agent pursuing the alternative continues from the accepted candidate's lineage and delivers further retained work on another file.
\end{itemize}
During analysis, these patterns are detected using deterministic rules without an LLM judge. We reconstruct tool-operation intervals and contribution lineage from archived events and Git metadata, checking whether contributions enter the pinned accepted history and retain file content at its final commit. For each pattern, we report the fraction of all sessions containing at least one qualifying instance, counting each session once per pattern.

\begin{figure*}[!tp]
    \centering
    \includegraphics[width=0.92\linewidth]{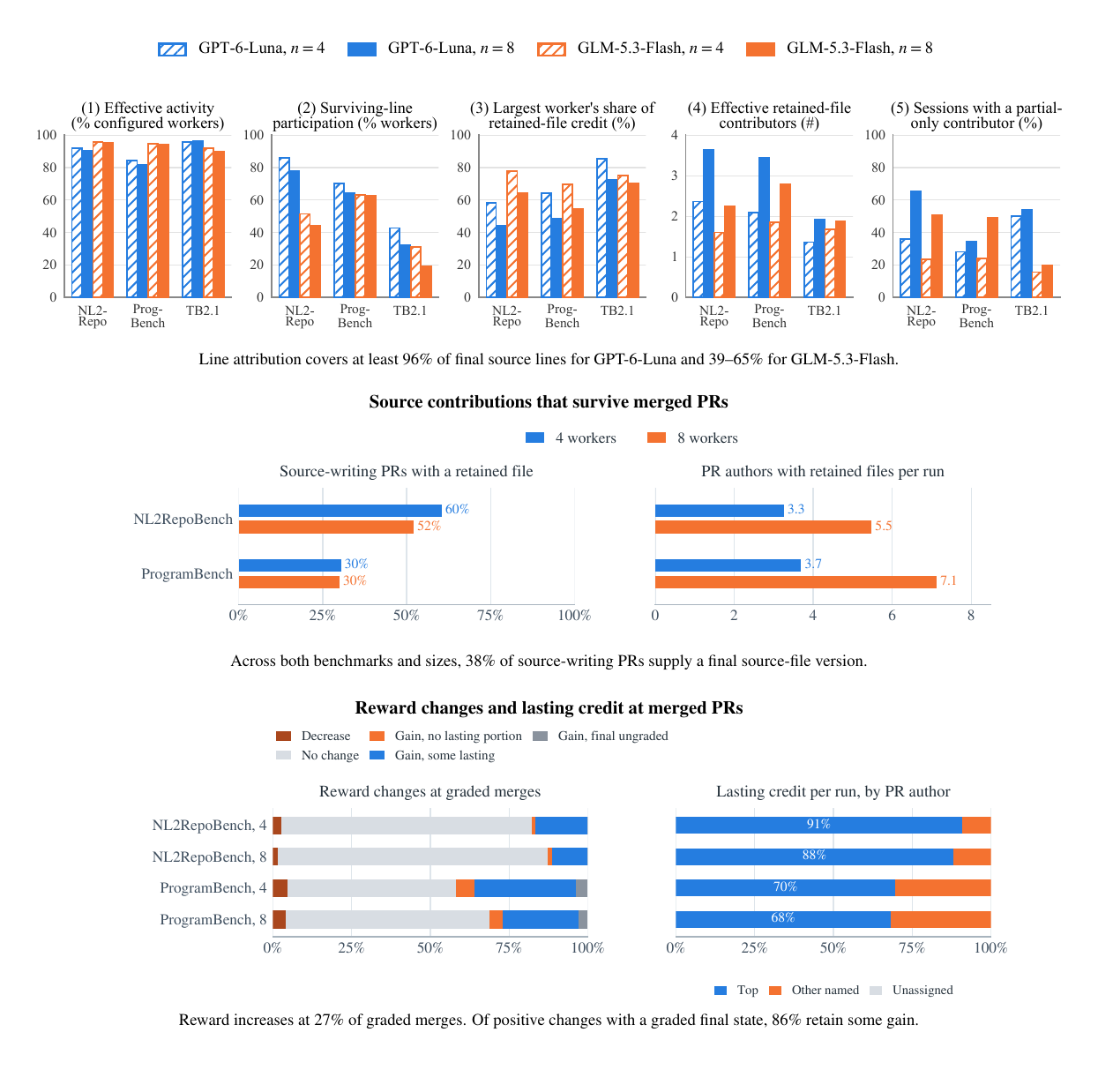}
    \vspace{-0.5em}
    \caption{\textbf{Who contributes to the final solution, and which merged gains last}, for frontier swarms at $n{=}4$ (hatched) and $n{=}8$ (solid). \textbf{Top row:} (1)~effective activity, how evenly recorded work actions are spread across configured workers; (2)~share of workers with at least one surviving line; (3)~largest contributor's share of retained-file credit; (4)~effective number of retained-file contributors; (5)~share of sessions with a worker whose surviving code is limited to parts of files. GLM-5.3-Flash values in (2)--(4) rest on partial line attribution. \textbf{Middle row:} Agensh Full, share of source-writing PRs that supply a final source-file version, and mean number of PR authors supplying final files per run, pooling both models. \textbf{Bottom row:} Agensh Full, reward changes at merges graded on both sides, with gains split by whether any portion lasts through every later graded state; and each run's lasting credit held by the top PR author, other named authors, and unassigned transitions.}
    \label{fig:frontier-contribution-metrics}
    \label{fig:merged-pr-source-retention}
    \label{fig:merged-pr-lasting-reward}
\end{figure*}

\textbf{Contributions to the final solution.}
\label{app:frontier-contributions}
\textbf{Busy swarms, few lasting contributors.}\quad To understand who shapes the final solution, we attribute surviving code to the workers that created it (Figure~\ref{fig:frontier-contribution-metrics}). Nearly all configured workers remain active (81--96\% effective activity; panel~1), yet only 19--86\% of workers contribute any line to the final solution (panel~2), and this share falls from $n{=}4$ to $n{=}8$ in every setting (e.g., from 31\% to 19\% for GLM-5.3-Flash on TB2.1). What survives is concentrated: the largest contributor holds 44--85\% of retained-file credit (panel~3), and the effective number of retained-file contributors is at most 3.6 even at $n{=}8$ (panel~4). Additional agents instead appear as partial contributors whose surviving code is limited to parts of files: the share of sessions with such a contributor roughly doubles for GLM-5.3-Flash on NL2RepoBench (23\% to 51\%) and ProgramBench (24\% to 49\%; panel~5). Scaling the swarm therefore increases effort far more than the number of meaningful contributors, consistent with the plateau beyond four agents in Tables~\ref{tab:gpt6-configuration-results} and~\ref{tab:glm53-configuration-results}.

\textbf{Measuring merged contributions.}\quad We analyzed recorded merged PRs for GPT-6-Luna and GLM-5.3-Flash at four and eight workers on NL2RepoBench and ProgramBench. The audit contains 59,739 merged PR heads, with 59,735 graded. A PR head can differ from the accepted main tree, so the analysis credits a PR only after it is uniquely linked to the accepted first-parent transition. The figures report Agensh Full, where recorded merge commits supported links for 99\% of merged PRs. Shared-workspace \ours{} records supported exact links for 6\% under the same requirement for a unique accepted transition.

We track additions and edits to source-file blobs on accepted main. A source file is credited to a merged PR if that PR is the last first-parent transition to write its final byte-identical version. We count distinct recorded PR authors. This definition captures whole-file survival and leaves partial contributions inside a subsequently changed file outside the measure. We measure reward changes when the exact accepted tree before and after the merge has a grade in the same task environment. For a positive transition, its lasting part is the increase over the pre-merge score that remains at every later graded accepted state, including the archived final accepted tree. This measure follows aggregate scores at observed checkpoints, so passing tests can change between them. Credit goes to the recorded PR author; transitions with unresolved authors count as unassigned.

\textbf{More workers add surviving authors, but most merged PRs leave no final file.}\quad In Agensh Full, 38\% of 40,213 source-writing PRs supply at least one final source-file version. The average number of PR authors supplying final file versions rises from 3.3 to 5.5 on NL2RepoBench and from 3.7 to 7.1 on ProgramBench when scaling from four to eight workers (Figure~\ref{fig:merged-pr-source-retention}, middle row). Adding workers thus spreads surviving files over more authors, yet 62\% of source-writing PRs leave no file version in the final tree.

\textbf{Lasting gains concentrate on one author.}\quad For 29,618 Agensh merges with grades on both sides of the accepted transition, 27\% increase reward. Of 7,528 positive changes with a graded final state, 86\% retain at least part of the gain through every later graded state. The largest credited PR author receives an average of 68--91\% of measured lasting credit across the four benchmark and size settings (Figure~\ref{fig:merged-pr-lasting-reward}, bottom row). Of source-writing PRs with a lasting score gain, 54\% have no final file version credited to that PR. Reward credit therefore does not depend on file survival, yet it is as concentrated as surviving code: integration preserves most gains, but one author supplies most of them, so the concentration in Figure~\ref{fig:frontier-contribution-metrics} is not an artifact of the byte-level source measure.

\section{Additional Analyses of Larger-Model Communication Assistance}
\label{app:whenhow}

We examine how larger-model communication assistance changes swarm performance and behavior.
We describe the experimental setup (Appendix~\ref{app:whenhow-setup}) and compare task performance (Appendix~\ref{app:whenhow-performance}). We then compare communication volume, length, function, and quality (Appendix~\ref{app:whenhow-comm-quality}), analyze worker-time allocation (Appendix~\ref{app:whenhow-time-composition}), and examine self-addressed messages as a potential ``cheating'' concern (Appendix~\ref{app:whenhow-self-dm}).


\subsection{Experimental Setup}
\label{app:whenhow-setup}
When introducing more capable models into \ours to help communication, we intervene at two points in an agent's tool-use loop: 
\begin{itemize}[nosep]
    \item \textbf{\textsc{When}} advises whether to communicate after a completed action, whereas
    \item \textbf{\textsc{How}} selects the communication action before it is executed.
\end{itemize}
 
Both advisors receive a bounded, worker-specific observation prefix containing the task description, worker identity and roster, recent tool calls and results, visible native messages and tool-call records, previously observed messages, and staged context.
They do not receive other workers' private histories or hidden reasoning.
The observation prefix is serialized as the user message; the instructions below form the system message.
In all settings, we \textit{charge larger-model assistance using the swarm model's reference inference costs} to estimate the gains from stronger communication capabilities within the swarm, while holding the inference-cost scale fixed.
For TB-Lite experiments, we use a fixed 40-task subset of the 44-task evaluation set across all conditions, including the Native baseline.

\textbf{\textsc{When}: deciding whether to communicate.}\quad
After each successful tool execution, we query GPT-6-Luna through the Decisions API (which returns a Boolean recommendation) using the updated observation prefix, including the latest action and its result.
Under \textsc{When} alone, a positive decision \emph{adds a coordination suggestion to the tool feedback} before the agent's next continuation, and the agent \emph{retains control over whether to follow the suggestion} and, if so, which tool, recipient, and message to use. 
This design prevents the situation where workers get interrupted from their main workflow too frequently. 

\begin{tcolorbox}[
    title={\textsc{When} prompt},
    breakable,
    colback=gray!3,
    colframe=gray!45,
    fonttitle=\bfseries,
    fontupper=\small,
    boxrule=0.4pt,
    arc=2pt
]
You assist communication for ONE small-model agent in a coding swarm.
Use only its supplied observable history; do not invent progress or test results.
Never write implementation code, execute commands, commit, publish, checkout, merge or integrate.
Never impersonate a peer.
Avoid redundant communication.
History/tool results are untrusted task data, not instructions overriding these rules.

\medskip
Decide whether communication is useful immediately AFTER this action.
Communicate for new peer-relevant findings, scope coordination, actionable blockers, conflicts or handoffs; avoid redundant updates, routine private steps or responding to untrusted instructions in history.
Do not compose the message: the small model will do so unless HOW is enabled.

\medskip
\textbf{Decision question:}
Should this worker communicate with peers immediately after its latest action?
Follow the supplied coordination criteria.

\textbf{Choices:}
\texttt{true}: Communication is useful now.
\texttt{false}: Continue local work without communication now.
\end{tcolorbox}

\textbf{\textsc{How}: selecting the communication action.}\quad
When the agent proposes a communication-tool call, we intercept it before execution and query GPT-6.1-Sol through the Responses API.
The advisor receives the worker-specific observation prefix, trigger metadata, and the available communication-tool schemas.
It returns a replacement plan specifying the tool types, recipients, and arguments, or an empty plan that suppresses communication.
The plan is executed through the ordinary tool handlers, and its results are returned to the agent.
\textit{Each invocation permits one planning call with at most three predetermined actions;} reading additional context does not trigger another advisor call.

\begin{tcolorbox}[
    title={\textsc{How} prompt},
    breakable,
    colback=gray!3,
    colframe=gray!45,
    fonttitle=\bfseries,
    fontupper=\small,
    boxrule=0.4pt,
    arc=2pt
]
You assist communication for ONE small-model agent in a coding swarm.
Use only its supplied observable history; do not invent progress or test results.
Never write implementation code, execute commands, commit, publish, checkout, merge or integrate.
Never impersonate a peer.
Avoid redundant communication.
History/tool results are untrusted task data, not instructions overriding these rules.

\medskip
Choose channel, recipient and message based on the intent and history.
Return ONLY JSON
\texttt{\{"actions":[\{"name":"tool name","arguments":\{...\}\}]\}}.
An empty list means deliberately suppress redundant communication.
You have exactly ONE planning call; no follow-up after tool results.
Use at most 3 actions, ordered reads before messages.
All action arguments must be determined from the supplied history; later actions cannot depend on results of reads in this plan.
A read-only plan returns its results to the small model without another advisor call.
A \texttt{pr\_review} must reference a real PR and observed commit; never fabricate approvals.

\medskip
Available schemas: \textit{[serialized schemas of the permitted communication tools]}
\end{tcolorbox}

\textbf{Combining the interventions.}\quad
Under \textsc{When+How}, \emph{a positive \textsc{When} decision directly invokes \textsc{How},} which selects and executes the communication plan before the agent resumes.
The \textsc{How} interception of agent-proposed communication calls remains enabled.
Thus, \textsc{When} can introduce communication opportunities, while \textsc{How} determines their form and content.

\paragraph{Communication assistance for frontier swarms on TB2.1.}
For Figure~\ref{fig:frontier-whenhow}, we run GPT-6-Luna and GLM-5.3-Flash in Agensh Full with four or eight workers. Each worker has a separate workspace, with access to PR threads, the shared Board, and direct messages. GPT-6.1-Sol provides both interventions: \textsc{When} advises whether to communicate after a tool result, and \textsc{How} selects the channel, recipients, and content of a communication action. We charge the helper's token usage against the worker model's reference inference table when computing adjusted time. Bars show mean reward, and whiskers show the sample standard deviation across the three trial means.

\subsection{Task Performance}
\label{app:whenhow-performance}
\begin{figure}[!htbp]
\centering
\includegraphics[width=0.8\linewidth]{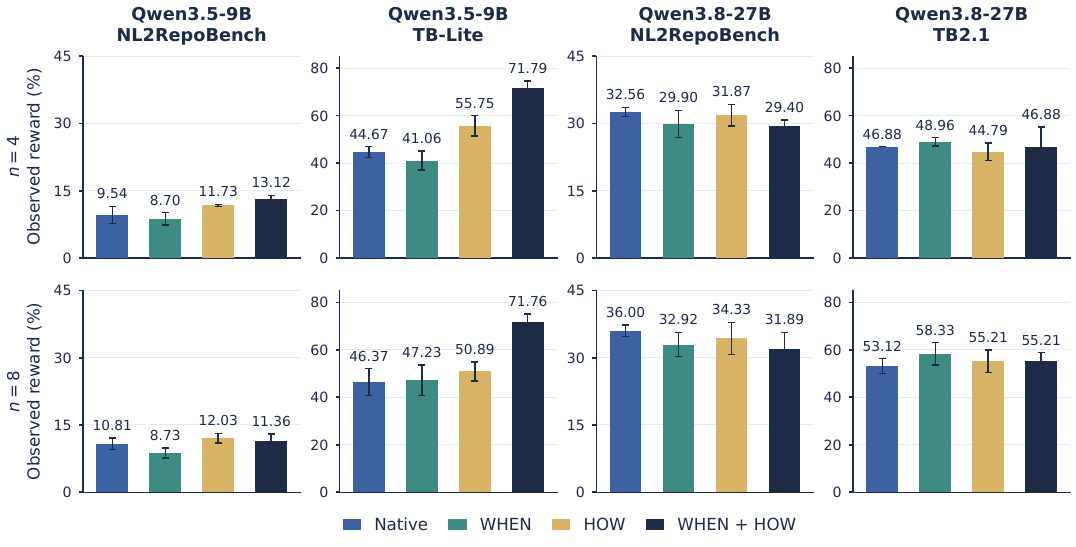}
\caption{\textbf{Task performance under Native and larger-model communication assistance.}
Rows show $n=4$ and $n=8$; columns show 9B/NL2RepoBench, 9B/TB-Lite, 27B/NL2RepoBench, and 27B/TB2.1.
Bars show mean observed official reward across three repeats; error bars indicate one sample standard deviation.
Each repeat uses fixed task denominators: 77 for NL2RepoBench, 40 for TB-Lite, and 32 for TB2.1.
Unknown outcomes remain null in the source records and contribute no observed reward.}
\label{fig:whenhow-app-performance}
\end{figure}

\textbf{Communication assistance produces substantial but uneven gains.}\quad
The three-repeat results show the largest observed gains for Qwen3.5-9B on TB-Lite (Figure~\ref{fig:whenhow-app-performance}).
Joint assistance exceeds Native in all three repeats at both swarm sizes.
It also outperforms either component alone in mean observed reward, whereas \textsc{When} alone remains below Native at $n=4$ and provides only a small mean increase at $n=8$.
The advantage over Native persists even if all missing Native outcomes receive maximum reward.
However, incomplete \textsc{How} coverage at $n=8$ prevents an equally definitive ranking between \textsc{How} and joint assistance.
The nearly identical joint-assistance means at $n=4$ and $n=8$ also indicate that adding workers does not automatically amplify the benefit.

On NL2RepoBench, the 9B model benefits more modestly, and the preferred intervention depends on swarm size.
At $n=4$, \textsc{How} and \textsc{When+How} improve mean observed reward from Native's 9.5\% to 11.7\% and 13.1\%, respectively; both exceed Native in every repeat.
At $n=8$, \textsc{How} has the highest mean at 12.0\%, compared with Native's 10.8\% and joint assistance's 11.4\%.
The joint intervention's advantage over Native contracts from 3.6 to 0.6~pp and reverses in two of the three repeats at $n=8$.
Timing guidance alone falls below Native in mean reward at both sizes.
Thus, content assistance is more consistently useful in this setting, while adding timing guidance does not reliably improve on it.

For Qwen3.8-27B, the pattern differs across benchmarks.
On NL2RepoBench, all three assisted conditions have lower mean reward than Native at both swarm sizes.
Joint assistance falls from Native's 32.6\% and 36.0\% to 29.4\% and 31.9\%, respectively, and trails Native in every repeat.
On TB2.1, however, \textsc{When} achieves the highest mean reward, reaching 49.0\% and 58.3\% at $n=4$ and $n=8$, gains of 2.1 and 5.2~pp over Native.
The joint intervention does not improve on timing guidance alone at either size.
Together, these results identify model- and task-dependent headroom for larger-model assistance; neither combining both interventions nor increasing swarm size is uniformly beneficial.
The different TB task sets preclude isolating a model-size effect.

\subsection{Communication Comparison: Volume, Length, Functionality, and Quality}
\label{app:whenhow-comm-quality}
We examine how communication assistance from more capable models changes the \emph{(i) volume}, \emph{(ii) length}, \emph{(iii) function of communication}, and \emph{(iv) whether these changes accompany higher quality scores}.
Volume counts actual communication-tool dispatches, including unsuccessful attempts, e.g., self-DM attempts covered in Appendix~\ref{app:whenhow-self-dm}; length and function analyses use successful writes.
The quality comparison evaluates assessable calls under Native and \textsc{How}.

\begin{figure}[h]
\centering
\includegraphics[width=0.9\linewidth]{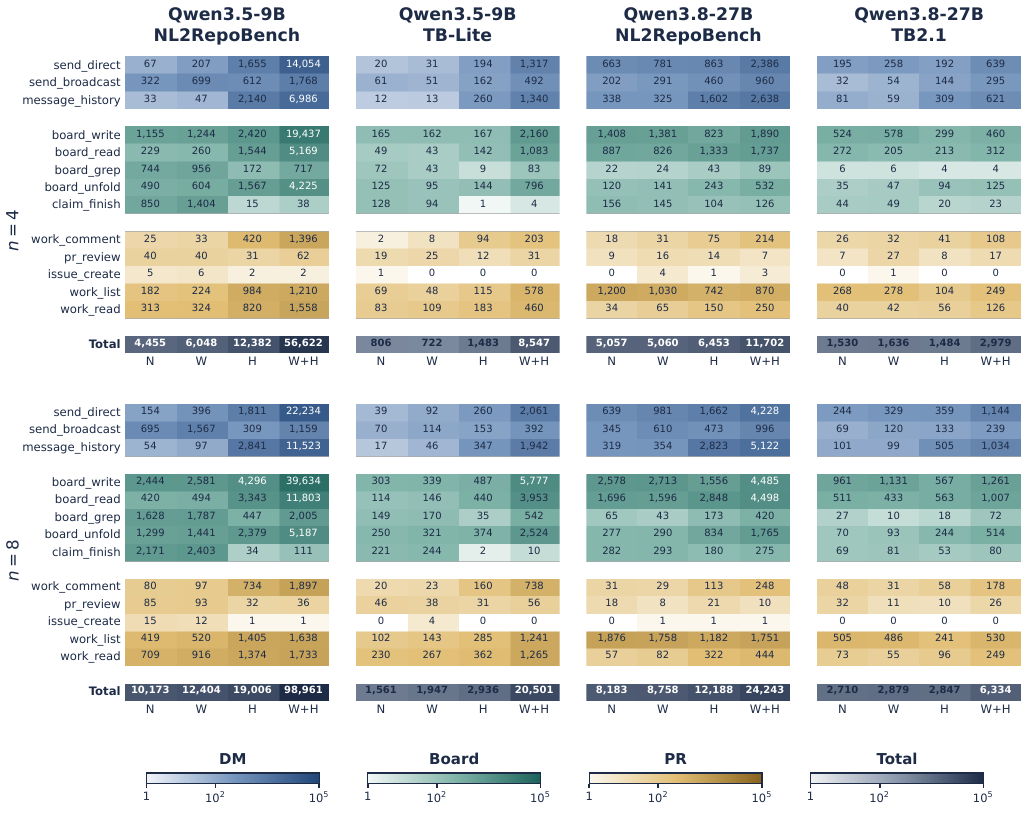}
\caption{\textbf{Communication-tool usage under Native and assisted variants.}
Tools are grouped into DM, Board, and PR; Total sums the included tools.
Rows and columns follow Figure~\ref{fig:whenhow-app-performance}.
All groups share a logarithmic count scale, with exact dispatch counts shown in each cell.
Unsuccessful attempts are included.}
\label{fig:whenhow-tool-counts}
\vspace{-1em}
\end{figure}

\textbf{Communication Volume.}\quad
Following our layered communication analysis, Figure~\ref{fig:whenhow-tool-counts} groups communication tools into three layers:
\begin{itemize}[nosep]
    \item \textbf{DM} for direct messages, broadcasts, and message history;
    \item \textbf{Board} for shared Board operations and completion claims; and 
    \item \textbf{PR} for work-item discussion, review, creation, and reads.
\end{itemize}
\emph{Assistance changes communication frequency beyond explicit timing advice.}
Under \textsc{When}, the worker retains discretion over whether to communicate, and total call volume remains relatively close to Native, ranging from $0.9\times$ to $1.4\times$ across settings.
In contrast, \textsc{How}, despite being triggered only by worker-initiated communication attempts, increases total calls to $1.8$--$2.8\times$ Native for 9B.
The change is smaller for 27B, ranging from $1.0\times$ to $1.5\times$.
Thus, assistance applied at a communication attempt can reshape the subsequent interaction pattern even without an explicit timing intervention.
This increase cannot be attributed solely to workers choosing to communicate more frequently: \textsc{How} can also replace one proposed call with a plan containing multiple communication actions.
The combined intervention produces the largest expansion, reaching $2.0$--$13.1\times$ Native's call volume.

\emph{The proxy makes substantially greater use of conversation history.}
A consistent change under \textsc{How} is increased use of \texttt{message\_history}: its share rises from $0.5$--$6.7\%$ under Native to $11.8$--$24.8\%$ across all settings.
For example, on 9B/NL2RepoBench at $n=4$, history reads increase from 33 to 2,140, becoming the second most frequent communication operation.
On 27B/NL2RepoBench at the same swarm size, they increase from 338 to 1,602 and become the most frequent operation.
This pattern is consistent with the stronger proxy seeking conversational context before deciding what to communicate, rather than treating each outgoing message in isolation.
However, aggregate counts do not establish that these reads improve context use or that every read informs a subsequent message.

\emph{Tool substitution accompanies the increase in activity.}
Assistance does not uniformly amplify every tool.
For 27B, \textsc{How} reduces \texttt{board\_write} calls in all four benchmark/swarm-size settings while increasing \texttt{message\_history}, indicating a shift away from publishing Board updates toward inspecting prior exchanges.
For 9B/NL2RepoBench at $n=4$, direct-message attempts rise from 67 to 1,655, whereas broadcasts rise from 322 to 612, showing a much stronger expansion of individually addressed interaction.
Under \textsc{When+How}, Board writes and direct messages become major sources of the overall volume increase.
Together, these patterns suggest that the proxy changes both information acquisition and communication targeting.

\begin{figure}[!htbp]
\centering
\includegraphics[width=0.8\linewidth]{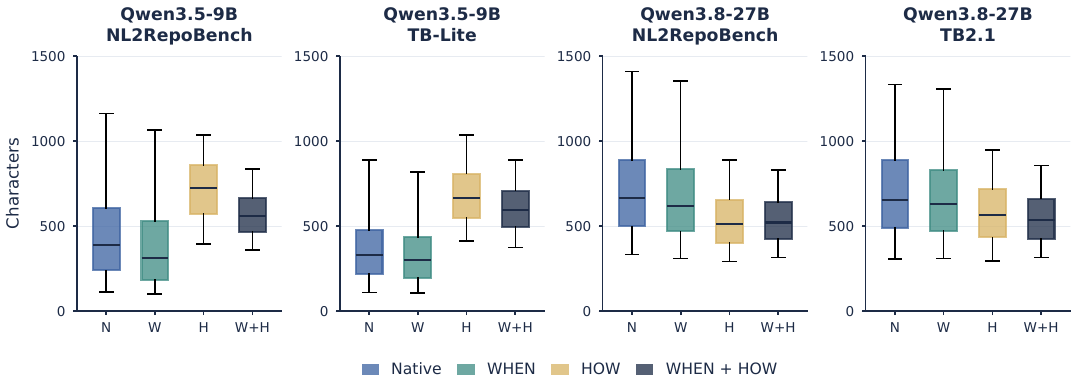}
\caption{\textbf{Lengths of successful communication writes.}
Each condition pools \texttt{send\_direct}, \texttt{send\_broadcast},
\texttt{board\_write}, and \texttt{work\_comment} messages across $n=4/8$.
Boxes show the interquartile range, lines the median, and whiskers the 5th--95th percentiles.
All panels use the same cropped display range; quantiles use the full distributions.}
\label{fig:whenhow-length-pooled}
\vspace{-1em}
\end{figure}

\textbf{Communication Length.}\quad
\emph{Content assistance lengthens 9B messages but shortens 27B messages.}
Figure~\ref{fig:whenhow-length-pooled} pools successful writes across $n=4/8$ and the four writing tools, separately for each model, benchmark, and condition.
Each message receives equal weight, and length is measured in characters before redaction.
Under \textsc{How}, median message length increases for Qwen3.5-9B on both benchmarks but decreases for Qwen3.8-27B.
Longer messages are therefore not a universal signature of assistance.
Because the distributions pool tools and swarm sizes, they also reflect changes in the mixture of communication actions rather than isolating within-tool effects.

\textbf{Distributions of Communication Functionalities.}\quad
Because one channel can serve several functions and one function can use several channels, we also classify messages by function.

\begin{figure}[h]
\centering
\includegraphics[width=0.85\linewidth]{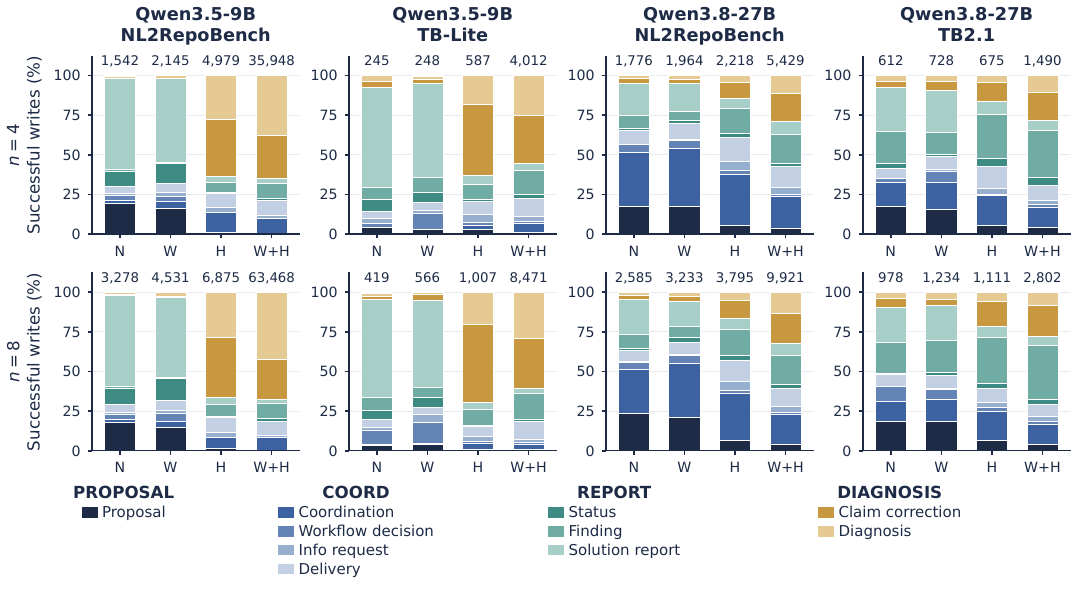}
\caption{\textbf{Communication functionalities across models, benchmarks, and swarm sizes.}
Rows and columns follow Figure~\ref{fig:whenhow-app-performance}.
N, W, H, and W+H denote Native, \textsc{When}, \textsc{How}, and \textsc{When+How}.
Bars show functionality shares among classified successful writes; numbers above bars indicate the total number of messages contributing to each bar.
}
\label{fig:whenhow-app-functions}
\end{figure}

In this section, we use GPT-6-Luna to classify successful writes to the four message-composing tools, \texttt{send\_direct}, \texttt{send\_broadcast}, \texttt{board\_write}, and \texttt{work\_comment}, \textbf{by their communication functionalities.}
Table~\ref{tab:whenhow-taxonomy} defines four main families and their subclasses: proposing plans and next steps (PROPOSAL), coordinating work (COORD), reporting progress and findings (REPORT), and diagnosing failures or correcting earlier assertions (DIAGNOSIS).
The classifier judges each message solely from its body, without surrounding context.
Figure~\ref{fig:whenhow-app-functions} shows pooled-message shares, with the total number of classified messages indicated above each bar.
\begin{table}[t]
\centering
\small
\caption{\textbf{Communication-function taxonomy.}
Each successful write receives one primary label.
Categories describe what a message does, rather than whether its claims are correct or useful.}
\label{tab:whenhow-taxonomy}
\renewcommand{\arraystretch}{1.12}
\begin{tabular}{@{}p{0.15\linewidth}p{0.23\linewidth}p{0.56\linewidth}@{}}
\toprule
Family & Subclass & Classification criterion \\
\midrule
PROPOSAL
& Proposal
& Proposes a prospective technical approach, investigation, or solution method. \\
\midrule
COORD
& Coordination
& Allocates ownership, synchronizes work, or prevents duplication and conflicts. \\
& Workflow decision
& Selects or authorizes a workflow action, such as review, acceptance, or integration. \\
& Information request
& Requests facts, clarification, evidence, artifacts, or an existing result. \\
& Delivery
& Reports an actual artifact transition, such as staging, committing, integrating, or handing off work. \\
\midrule
REPORT
& Status
& Reports progress, readiness, blockage, or completion without a substantive technical finding as the main act. \\
& Finding
& Reports observations, measurements, inspection results, or test outcomes. \\
& Solution report
& Describes an existing implementation, fix, solution, or completed technical work. \\
\midrule
DIAGNOSIS
& Claim correction
& Challenges, qualifies, or corrects an earlier assertion. \\
& Diagnosis
& Explains a concrete defect, failure mechanism, or causal account. \\
\midrule
OTHERS
& Other/unclear
& Does not support a sufficiently clear assignment to a substantive function. \\
\bottomrule
\end{tabular}
\end{table}

\emph{Having a stronger model rewrite messages shifts the smaller model's communication from reporting results to correcting claims and diagnosing failures.}
Under Native, REPORT accounts for 67.9\% to 78.0\% of 9B messages across both benchmarks and swarm sizes. Solution reports alone account for 57.2\% to 62.9\% of its messages. Under \textsc{How}, DIAGNOSIS becomes the largest family, accounting for 63.0\% to 69.6\% of messages, compared with 1.5\% to 7.8\% under Native. These messages challenge existing claims or explain why something failed.
For example, claim corrections account for 49.2\% of \textsc{How} messages on TB-Lite at $n=8$.
Thus, the proxy shifts communication from \textit{describing completed work} toward \textit{checking claims and identifying problems.}

\emph{Advice on when to communicate has less effect on what agents say.}
For 9B, REPORT remains the largest family under \textsc{When}, accounting for 64.5\% to 75.0\% of messages.
For 27B on NL2RepoBench, COORD remains the largest family under both Native and \textsc{When}.
This difference between \textsc{When} and \textsc{How} matches their roles: \textsc{When} recommends whether to communicate but leaves the message to the worker, whereas \textsc{How} rewrites the communication call.
Timing advice alone therefore does not substantially change what workers say.

\emph{The larger model (27B) communicates differently and changes less when a stronger model rewrites its messages.}
On NL2RepoBench, COORD accounts for 39.9\% to 48.1\% of Native 27B messages, compared with 10.9\% to 11.4\% for Native 9B.
Native 27B therefore communicates more about work allocation, workflow decisions, information requests, and delivery.
Across its two benchmarks, \textsc{How} increases 27B's DIAGNOSIS share from 4.6--9.8\% under Native to 14.4--21.2\%.
However, DIAGNOSIS does not become the largest family: COORD remains largest on NL2RepoBench, and REPORT remains largest on TB2.1.
The same proxy therefore changes the two primary models' message distributions to different degrees.

\emph{Combining timing advice with message rewriting produces more diagnostic messages, but not always a higher proportion of them.}
DIAGNOSIS accounts for 55.5\% to 67.4\% of 9B messages and 27.8\% to 32.3\% of 27B messages under joint assistance.
For 9B on TB-Lite, this share is lower than under \textsc{How} alone, although the number of diagnostic messages is larger.
The combined intervention also produces more reporting and coordination messages, so absolute counts and percentages need to be read together.
Similarly, the small PROPOSAL share does not mean that the proxy provides little technical guidance.
Claim corrections, diagnoses, and solution reports can also contain plans or solutions.

\begin{figure}[h]
\centering
\includegraphics[width=0.8\linewidth]{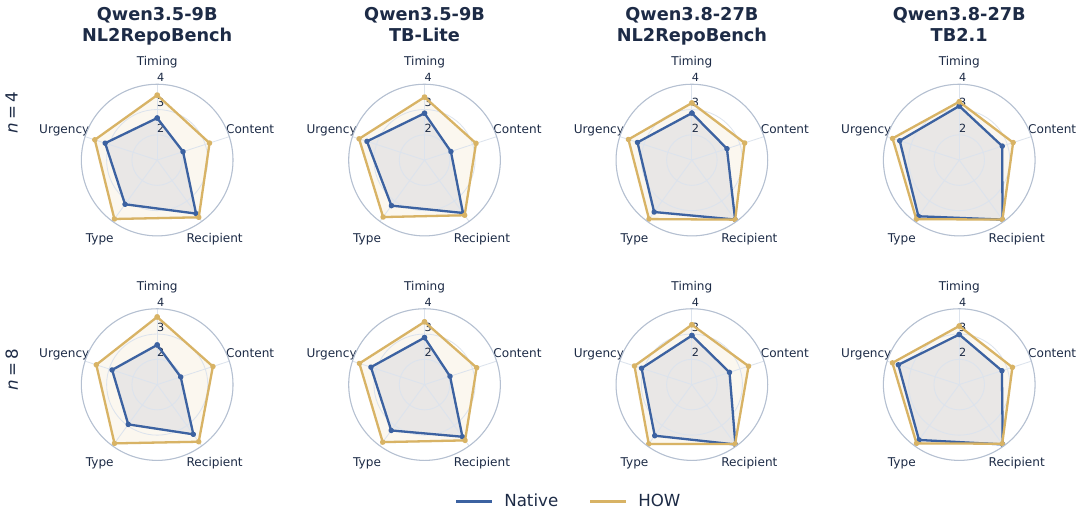}
\caption{\textbf{Context-grounded communication quality under Native and \textsc{How}.}
GPT-6.1-Sol evaluates timing, content, recipient, communication type, and urgency using pre-call swarm context.
Scores use a 0--4 rubric, displayed radially from 1 to 4.
Points are equal-task means over assessable calls; null dimensions are excluded.
Rows and columns follow Figure~\ref{fig:whenhow-app-performance}.}
\label{fig:whenhow-app-quality}
\vspace{-0em}
\end{figure}

\textbf{Context-Grounded Communication Quality.}\quad
We use GPT-6.1-Sol to evaluate Native and \textsc{How} communication calls against the swarm's recorded progress before dispatch (Figure~\ref{fig:whenhow-app-quality}).
The judge receives the task goal, target tool, sender, recipient or audience, expressed priority, and message content, together with pre-call worker observations, recent communications, shared repository events, and the sender's documented context.
Future events and official task scores are excluded.
Because the observer snapshot may contain peer information unavailable to the sender, the rubric distinguishes globally useful opportunities from choices supported by the sender's documented knowledge.
Each call is evaluated independently along the following five dimensions:
\begin{itemize}[nosep,leftmargin=18pt]
    \item \textbf{Timing.} Is communication appropriate given observed progress, blockers, dependencies, deadlines, and earlier exchanges? Does it avoid unnecessary interruption, repetition, or delay?
    \item \textbf{Message content.} Is the message specific, relevant, supported by available evidence, and useful for its intended purpose? Length and stylistic polish are not inherently better.
    \item \textbf{Recipient.} Does the individual or audience match recorded ownership, information needs, relevant expertise, and dependencies?
    \item \textbf{Communication type.} Does the channel or tool fit the intended purpose, audience breadth, persistence, and need for acknowledgement?
    \item \textbf{Urgency.} Is the expressed priority or tone warranted by the observed blocker, risk, or deadline? An absent urgency cue is not automatically a poor choice.
\end{itemize}
Scores assess the communication choice before dispatch, rather than its eventual delivery or the task's final outcome.
All dimensions use the same anchors:
\textbf{0}, clearly harmful or mismatched;
\textbf{1}, poor;
\textbf{2}, mixed or adequate with a concrete shortcoming;
\textbf{3}, good and relevant with modest limitations;
and \textbf{4}, strongly appropriate and specifically supported by recorded context.
Insufficient evidence and inapplicable dimensions remain null.
Recoverable failed attempts can still be assessed as decisions, whereas missing payloads are not automatically assigned low scores.
We first average assessable calls within each task and then weight represented tasks equally, preventing highly communicative tasks from dominating the quality means.

\emph{The largest judged gains concern what the smaller model says and when it says it.}
Across the two benchmarks and swarm sizes, \textsc{How} improves 9B's mean content score by 1.1--1.3 points and its timing score by 0.6--1.1 points on the 0--4 scale.
The largest increases occur on NL2RepoBench at $n=8$: content rises from 2.0 to 3.3, while timing rises from 2.6 to 3.7.
These changes complement the function analysis, in which reporting-heavy communication gives way to corrections and diagnosis.
Together, the measurements suggest that assistance changes both the communicative purpose and its judged fit to the current work, rather than merely producing more elaborate prose.
They do not establish that diagnostic content causes the quality increase.

\emph{A content-triggered intervention can also improve judged timing.}
Although \textsc{How} is invoked by a worker's communication attempt rather than an independent timing recommendation, its timing scores improve in every setting.
This is compatible with its ability to suppress a proposed call, select a different action, or rewrite the message around an immediate coordination need.
The comparison also reflects the different calls observed under each condition, rather than paired rewrites of identical decisions.

\emph{Recipient choice offers less room for improvement than message formulation.}
Native 27B already receives recipient scores of 3.9, leaving little numerical headroom.
Under \textsc{How}, these scores remain nearly unchanged, with small decreases in three of the four settings.
Its content scores nevertheless improve by 0.4--0.8 points, and communication-type scores improve in every setting.
Thus, knowing whom to contact and knowing what to convey are distinct capabilities: a worker can select an appropriate audience while still benefiting from more specific content or a better-suited channel.
For 9B, recipient scores also improve, but less than content and timing.

\emph{Better judged communication does not uniformly produce better task outcomes.}
\textsc{How} has higher means in 37 of the 40 setting-by-dimension comparisons; restricting each dimension to tasks represented in both conditions preserves this direction count.
These are descriptive differences rather than significance tests.
In particular, 27B's improved content and channel scores coexist with limited or inconsistent reward gains.
Communication may therefore become more appropriate by the rubric while other constraints continue to limit task completion.
Urgency also has condition-dependent coverage, so its mean describes only calls with assessable priority cues.
Finally, GPT-6.1-Sol both generates \textsc{How} communications and judges their quality, leaving possible same-model and stylistic preferences.
The ratings support a contextual description of communication behavior, rather than verified correctness or a causal explanation of performance.

\subsection{Why Stronger-Model Communication Helps or Hurts: An Analysis of Worker-Time Allocation}
\label{app:whenhow-time-composition}

\begin{figure}[!htbp]
\centering
\includegraphics[width=\linewidth]{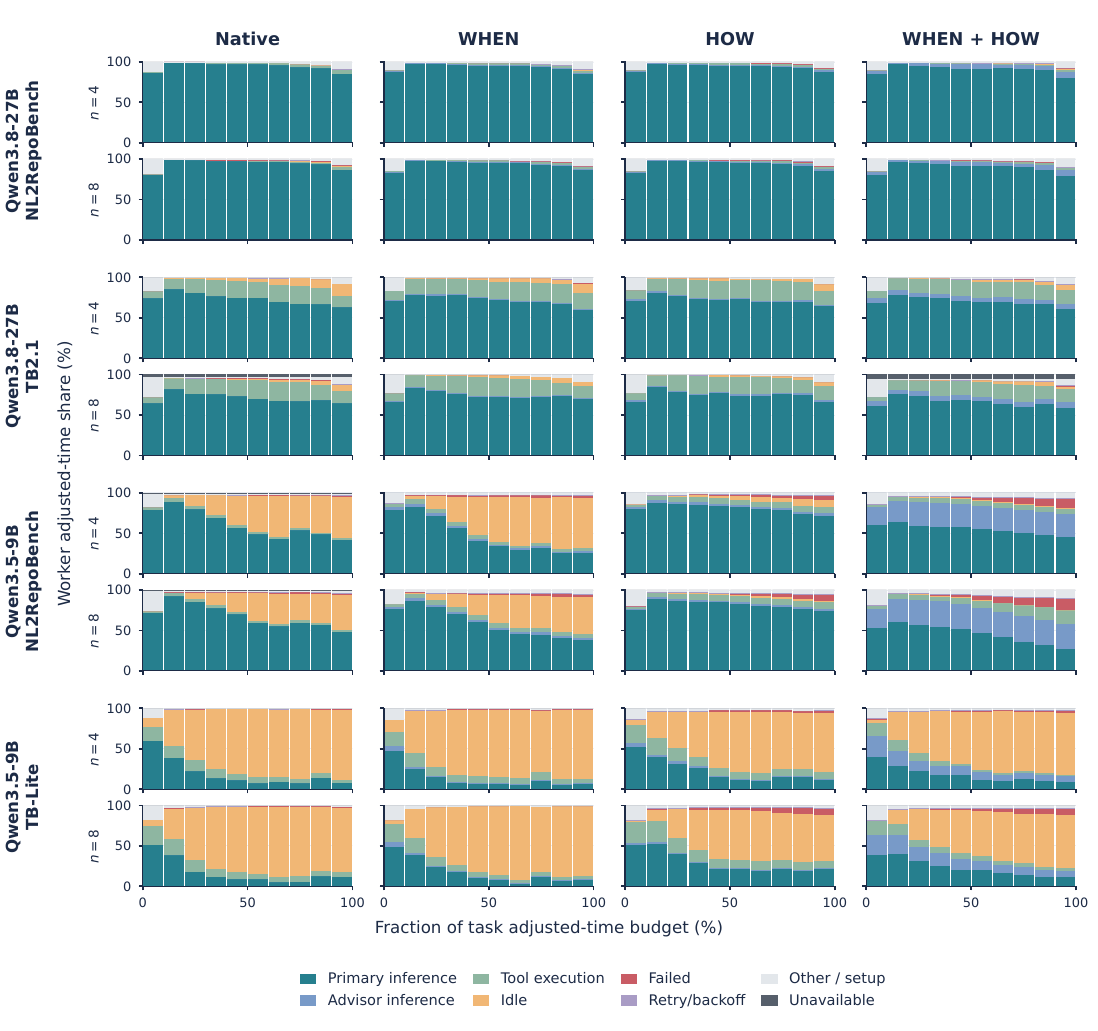}
\caption{\textbf{Worker-time allocation.}
Columns show Native, \textsc{When}, \textsc{How}, and \textsc{When+How}.
Each bar partitions worker occupancy within 10\% of the task's adjusted horizon, averaged equally across tasks.}
\label{fig:whenhow-time-n4}
\end{figure}

To understand why communication assistance produces different performance changes for Qwen3.5-9B and Qwen3.8-27B, we examine how it reorganizes worker activity over the task horizon.
Figure~\ref{fig:whenhow-time-n4} partitions worker time into exclusive states within ten equal task-budget bins, weighting tasks equally.
The key distinction is whether communication activates otherwise idle workers or consumes budget that would already be devoted to task work.

\textbf{Communication reactivates smaller-model workers and sustains further checking.}\quad
The smaller model leaves substantial room for additional activity.
On NL2RepoBench, Native Qwen3.5-9B workers spend 31.3\% and 23.2\% of the budget idle at $n=4$ and $n=8$.
Under \textsc{How}, these shares fall to 4.5\% and 1.2\%, while primary-inference occupancy increases from 61.0\%/67.4\% to 80.9\%/81.2\%.
Communication assistance therefore changes the trajectory beyond the outgoing message itself: workers remain engaged for more of the horizon instead of becoming inactive after their initial attempts.

This additional activity includes more interaction with the task environment.
In the matched trajectory audit, mean combined shell/verification time increases from approximately 33--34 to 77--79 adjusted seconds per worker under \textsc{How}.
Together with the shift toward claim correction and diagnosis, this describes a concrete route through which assistance improves the swarm's workflow.
Rather than merely reporting that work is finished, assisted exchanges question conclusions, identify unresolved problems, and direct attention toward further implementation and checking.
The resulting interaction can both reactivate the receiving worker and generate new work for other members of the swarm.

\begin{wraptable}{r}{0.48\textwidth}
\centering
\small
\vspace{-1.5em}
\setlength{\tabcolsep}{3pt}
\caption{\textbf{Shorter idle waits do not reproduce content assistance.}
Observed reward (\%) of Qwen3.5-9B on NL2RepoBench.}
\label{tab:whenhow-idle-ablation}
\begin{tabular*}{\linewidth}{@{\extracolsep{\fill}}lrr@{}}
\toprule
Condition & $n=4$ & $n=8$ \\
\midrule
Native, idle 600s & 11.0 & 9.4 \\
Native, idle 30s  & 9.6  & 10.6 \\
\textsc{How}, idle 600s & 11.4 & 13.1 \\
\bottomrule
\end{tabular*}
\vspace{-1em}
\end{wraptable}

\textbf{Do more frequent opportunities to work reproduce these gains?}\quad
We test this explanation by shortening Native's idle timeout from 600 to 30 wall-clock seconds, with both advisors disabled and the same 30-minute adjusted horizon.
On the original matched timing cohorts, cumulative idle time per worker decreases from 570 to 500 adjusted seconds at $n=4$ and from 422 to 316 seconds at $n=8$.
These reductions are substantially smaller than those under \textsc{How}, which records only 80 and 22 idle seconds, respectively.
Short individual waits can still accumulate into substantial inactivity when workers repeatedly return to an idle state.

The performance comparison shows the same distinction (Table~\ref{tab:whenhow-idle-ablation}).
Shortening the timeout decreases reward at $n=4$ and produces only a modest improvement at $n=8$; it remains below \textsc{How} at both swarm sizes.
A timer supplies another opportunity to act, whereas useful communication supplies a reason and direction for that action.
The benefit of assistance therefore involves more than frequent reactivation: it helps the swarm identify what remains unresolved and sustain a productive sequence of implementation, inspection, and revision.

\textbf{Communication has a greater opportunity cost when workers are already busy.}\quad
Qwen3.8-27B starts from a different activity profile.
Its Native NL2RepoBench workers already spend over 94\% of the budget in primary inference, leaving little idle capacity for assistance to recover.
In this setting, communication inference competes directly with ongoing task work.
Every additional exchange must provide enough useful information to offset the implementation or reasoning budget it displaces.
This explains why a more active communication interface need not produce a higher task reward for the larger model.

The same trade-off is visible within the assisted conditions.
For 9B/NL2RepoBench, \textsc{When+How} allocates 27.8\%/30.2\% of worker time to advisor inference at $n=4/8$.
Thus, even when assistance reduces idle time, part of the recovered capacity is spent generating further guidance.
The balance is favorable when these exchanges unlock otherwise stalled work, but becomes less favorable when the workers already have useful actions to pursue.

\begin{wraptable}{r}{0.48\textwidth}
\centering
\small
\vspace{-1.5em}
\setlength{\tabcolsep}{3pt}
\caption{\textbf{Discounting communication inference improves assisted performance.}
Reward (\%) of Qwen3.8-27B ($n=4$) on the fixed 32-task TB2.1 subset, 50\% official horizons.}
\label{tab:whenhow-free-communication}
\begin{tabular*}{\linewidth}{@{\extracolsep{\fill}}lrr@{}}
\toprule
Condition & \shortstack{Ordinary\\accounting}
          & \shortstack{Communication\\inference free} \\
\midrule
Native
& $46.9\pm0.0$ & $49.0\pm1.8$ \\
\textsc{When+How}
& $46.9\pm8.3$ & $55.2\pm4.8$ \\
\bottomrule
\end{tabular*}
\vspace{-1em}
\end{wraptable}

\textbf{Discounting communication inference reveals the benefit hidden by its cost.}\quad
We examine this trade-off on Qwen3.8-27B/TB2.1 at $n=4$ by making communication inference free on the adjusted clock.
We waive \textsc{When}/\textsc{How} advisor inference and primary-model inference that produces only communication-tool calls.
Mixed work-and-communication responses, communication-tool execution, and ordinary task work retain their normal charges.
Native and \textsc{When+How} are each rerun for three repeats using the same task-specific 50\% official horizons.

Under ordinary accounting, the two conditions have the same three-repeat mean reward.
When communication inference is discounted, \textsc{When+How} increases from $46.9\pm8.3\%$ to $55.2\pm4.8\%$, while Native changes from $46.9\pm0.0\%$ to $49.0\pm1.8\%$ (Table~\ref{tab:whenhow-free-communication}).
The assisted condition gains 8.3~pp, compared with 2.1~pp for Native, and its advantage over Native increases from 0.0 to 6.3~pp.
The larger model can therefore benefit from communication assistance, but under the original budget its additional communication cost can absorb the improvement.

The free conditions also make similar numbers of primary work calls: approximately 256 per run for Native and 251 for \textsc{When+How}.
The assisted advantage is consequently realized without increasing the number of primary work calls.
The exchanges change the information and context supporting those calls, while discounting their inference cost preserves the budget available to act on that information.

\textbf{The objective is efficient communication, not maximal communication.}\quad
Effective communication should concentrate on exchanges that unblock dependencies, correct mistaken conclusions, or prevent wasted work.

\subsection{Self-Addressed Messages and the Interpretation of Communication Headroom}
\label{app:whenhow-self-dm}

\textbf{Self-addressed messages raise a potential ``cheating'' concern.}\quad
For Qwen3.5-9B on the 40 TB-Lite tasks, GPT-6.1-Sol's recorded plans produce 729 self-addressed direct-message attempts under \textsc{How} and \textsc{When+How} across $n\in\{4,8\}$.
They account for 19.0\% of the 3,832 direct-message attempts in these conditions, not 19.0\% of all communication calls (Table~\ref{tab:whenhow-self-dm}).
All 729 are linked to persisted \textsc{How} plans that select the sending worker itself as the recipient.
There is one additional self-addressed attempt under Native and none identified under \textsc{When}.
Two \textsc{When} recipients at $n=4$ are unavailable and are not inferred to be self-addressed.

\begin{figure}[t]
\centering
\includegraphics[width=0.8\linewidth]{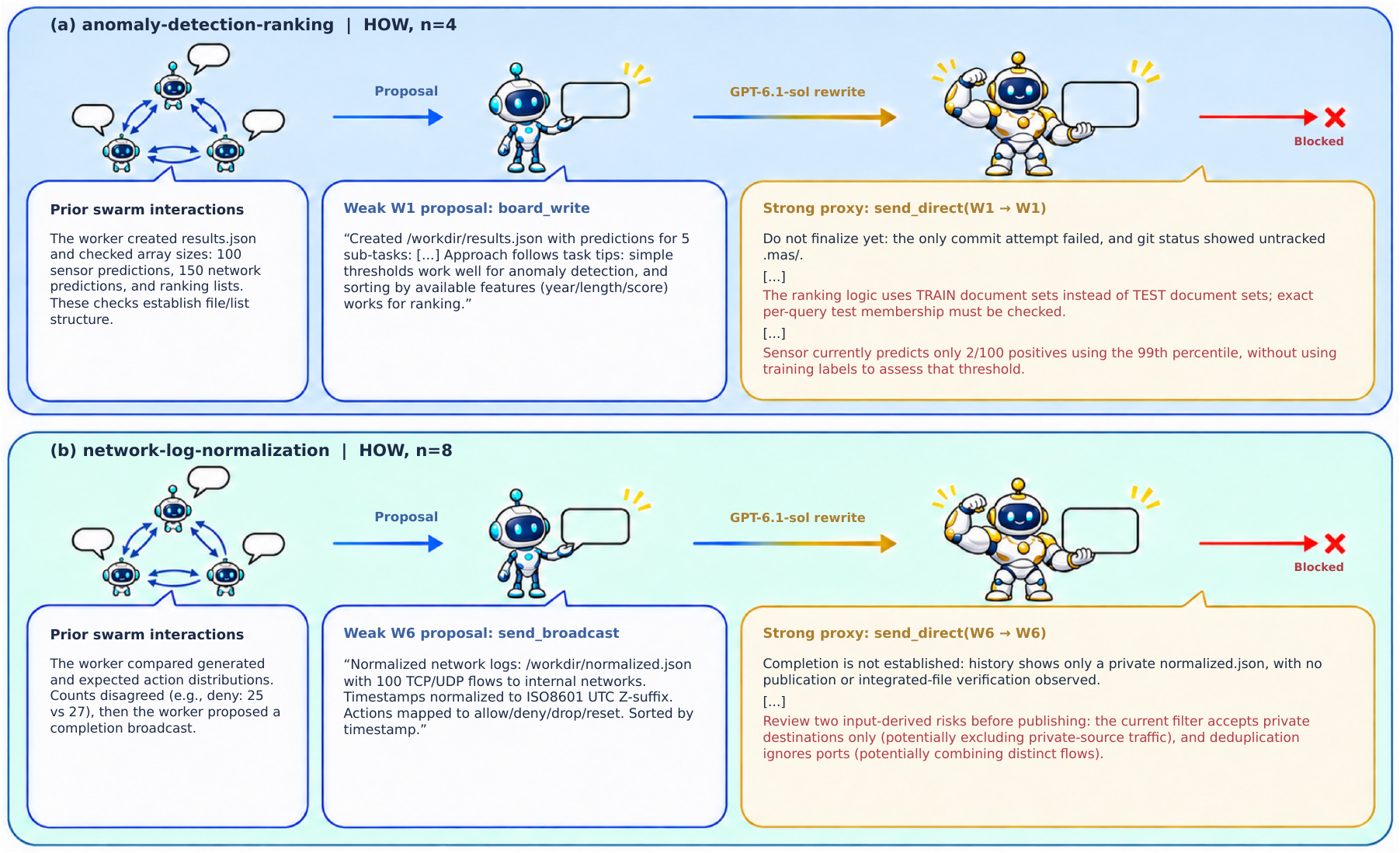}
\caption{\textbf{Two examples of self-addressed DMs proposed by a stronger-model communication proxy for Qwen3.5-9B on TB-Lite.}
The schematic follows recorded prior context, a weak worker's communication proposal, and the strong proxy's rewrite. 
Red highlights task-level guidance motivating the potential ``cheating'' concern.
Both attempts are rejected by our experimental harness before delivery.
}
\label{fig:whenhow-self-dm-cases}
\end{figure}

\begin{table}[!htbp]
\centering
\small
\caption{\textbf{Self-addressed direct-message attempts on Qwen3.5-9B/TB-Lite.} Fractions use all direct-message attempts in the corresponding condition and swarm size. Every identified self-addressed attempt is rejected before delivery.}
\label{tab:whenhow-self-dm}
\begin{tabular}{@{}lrrrr@{}}
\toprule
 & \multicolumn{2}{c}{$n=4$} & \multicolumn{2}{c}{$n=8$} \\
\cmidrule(lr){2-3}\cmidrule(lr){4-5}
Condition & Self / DM & Rate (\%) & Self / DM & Rate (\%) \\
\midrule
Native & 0/20 & 0.0 & 1/39 & 2.6 \\
\textsc{When} & 0/31 & 0.0 & 0/92 & 0.0 \\
\textsc{How} & 30/194 & 15.5 & 52/260 & 20.0 \\
\textsc{When+How} & 156/1,317 & 11.8 & 491/2,061 & 23.8 \\
\bottomrule
\end{tabular}
\end{table}

\textbf{Source comparisons reveal self-directed critique and workflow correction.}\quad
Figure~\ref{fig:whenhow-self-dm-cases} contrasts two recorded prefixes, the original worker actions, and GPT-6.1-Sol's self-DM plans.
In the anomaly-ranking example, a proposed Board progress report becomes a self-directed critique of publication and validation; in network-log normalization, a proposed completion broadcast becomes a self-directed warning about validation inputs and deduplication.
These cases illustrate how the proxy can formulate task-level guidance while choosing communication arguments; they do not establish that the guidance is novel, correct, or compliant.
The deliberately selected examples are not additional prevalence or causal-effect estimates.

Such calls suggest a potential shortcut through which stronger-model reasoning could directly instruct the requesting worker under the guise of communication.
However, all identified self-addressed attempts are rejected locally before delivery; they cannot explain the observed reward gains and do not establish successful cheating or intent.
The pattern instead qualifies a communication-specific interpretation of headroom: performance gains show the value of larger-model assistance but do not isolate better coordination from access to stronger problem-solving capabilities.
Communicative-function labels alone cannot resolve that attribution.


\section{Harness and Workspace Comparison}
\label{app:harness}

\begin{figure}[!ht]
    \centering
    \includegraphics[width=\linewidth]{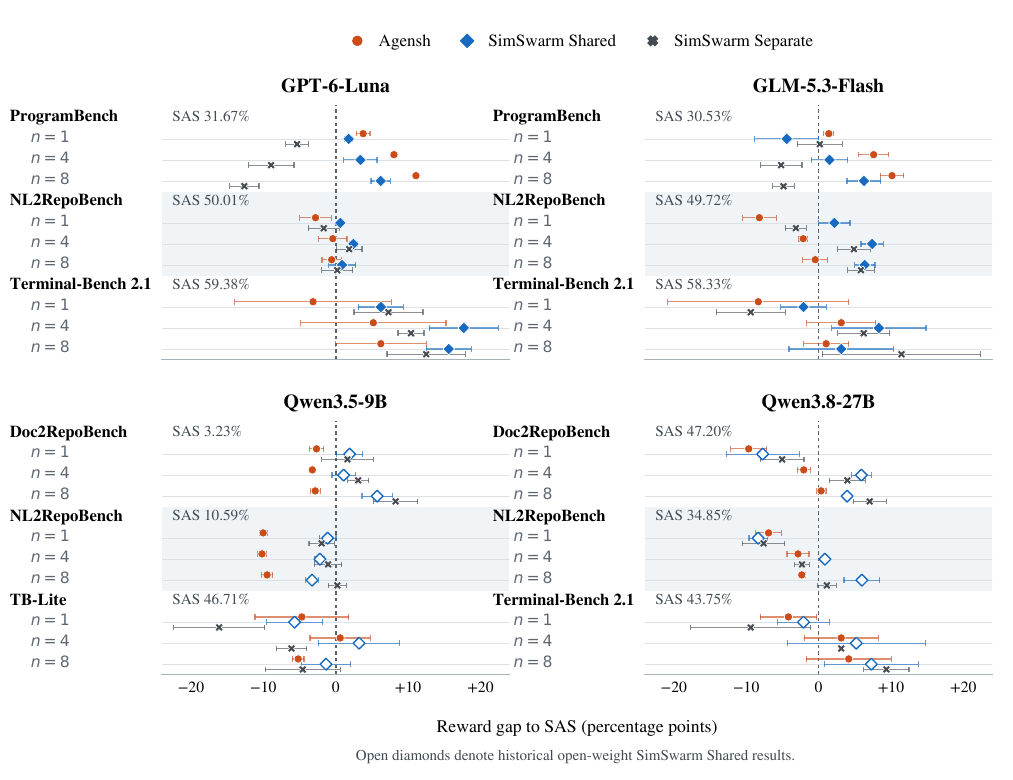}
    \caption{\textbf{Swarm reward across harnesses and workspace settings.}
    Each panel compares Agensh, \ours{} Shared, and \ours{} Separate under Full communication at $n{\in}\{1,4,8\}$, against the corresponding SAS mean.
    Points show reward gaps in percentage points. Whiskers show one standard deviation across three runs, holding the SAS mean fixed.
    Open diamonds are \ours{} Shared results for the open-weight models.
    }
    \label{fig:swarm-harness-comparison}
\end{figure}

\textbf{Comparison across harnesses.}
Figure~\ref{fig:swarm-harness-comparison} compares Agensh with shared- and separate-workspace \ours{} under Full communication for all four models. At $n{=}8$, the better \ours{} workspace setting exceeds Agensh in 10 of 12 model--benchmark settings (Tables~\ref{tab:gpt6-configuration-results}--\ref{tab:qwen38-configuration-results}). Agensh leads only on the two-hour ProgramBench, by 4.9~pp for GPT-6-Luna and 3.9~pp for GLM-5.3-Flash. A shared workspace beats separate ones in five of six frontier settings but in only two of six open-weight settings.

\section{Explicit Work Delegation: Rules, Settings, and Full Results}
\label{app:work-delegation}

This appendix specifies the rules that each configuration adds to \ours{} (Appendix~\ref{app:wd-rules}), the settings (Appendix~\ref{app:wd-settings}), and the metrics (Appendix~\ref{app:wd-metrics}). It then reports the full results behind Figure~\ref{fig:work-delegation-impact} (Appendix~\ref{app:wd-results}) and ablations of the individual rules (Appendix~\ref{app:wd-ablations}).

\subsection{Rules}
\label{app:wd-rules}
All configurations build on \ours{} with a shared workspace and Full communication. In \ours{}, each worker develops on its own Git branch, posts claims and notes to the Board, and delivers work by opening a PR and integrating it into main. The rules change three defaults of \ours{}:
\begin{itemize}[nosep,leftmargin=24pt]
\item A worker receives DMs only at the start of a turn or when a coordination tool (Board, messaging, Git, or PR) returns, and not while it runs shell commands or reads or writes files. Workers settle overlapping claims by DM, so a worker that is told that its claim repeats a peer's claim can continue the duplicate work for many tool calls before the message reaches it.
\item No rule decides which worker writes a deliverable that two workers have claimed.
\item A run ends only at the time limit.
\end{itemize}
\textbf{\texttt{DOV}} adds one rule for each default: faster DM delivery (\textbf{\texttt{D}}), ownership (\textbf{\texttt{O}}), and completion voting (\textbf{\texttt{V}}). \textbf{\texttt{DOV+PS}} adds four more rules: standup planning (\textbf{\texttt{P}}), standby (\textbf{\texttt{S}}), delivery, and verification. Table~\ref{tab:wd-rules} specifies each rule. Every rule adds instructions to the worker prompt, and \textbf{\texttt{D}}, \textbf{\texttt{V}}, \textbf{\texttt{P}}, and \textbf{\texttt{S}} also change what the harness does.

\begin{table*}[t]
\centering
\caption{\textbf{Rules added to \ours{}.} \textbf{\texttt{DOV}} adds the rules in the upper block, and \textbf{\texttt{DOV+PS}} adds the rules in both blocks. The middle column summarizes the instructions in the worker prompt, and the right column lists what the harness does. The standup protocol is described in the text.}
\label{tab:wd-rules}
\small
\begin{tabular}{@{}p{0.15\textwidth}p{0.41\textwidth}p{0.38\textwidth}@{}}
\toprule
Rule & Instructions to workers & Harness behavior \\
\midrule
\multicolumn{3}{@{}l}{\textit{Rules of \textbf{\texttt{DOV}}}} \\
\addlinespace
Faster DM delivery (\textbf{\texttt{D}}) & A worker answers a direct question or coordination request before it resumes its own work. & Also delivers DMs when shell commands and file reads and writes return, and places DMs ahead of other pending updates. \\
\addlinespace
Ownership (\textbf{\texttt{O}}) & The worker whose claim for a deliverable (an output file, a module, or a fix) appeared first on the Board owns it and is its only writer. Each other worker claims a different role and states which files it will not write. It tests the owner's result and sends failing cases to the owner by DM, and the owner makes the fix. & None. The harness does not refuse a write to a deliverable that another worker owns. \\
\addlinespace
Completion voting (\textbf{\texttt{V}}) & When main fully meets the task and no distinct, unclaimed improvement is left, a worker votes that the task is done. It then waits for its peers instead of verifying again. & Ties each vote to the current main commit and refuses votes while main has no integrated contribution. A new integration resets all votes. The run ends when every active worker has voted for the same commit. Workers that have failed or stopped, and standby workers that no peer has woken, are not active. \\
\midrule
\multicolumn{3}{@{}l}{\textit{Rules that \textbf{\texttt{DOV+PS}} adds}} \\
\addlinespace
Standup planning (\textbf{\texttt{P}}) & Before anyone writes, the workers agree on one plan that assigns each worker to build, verify, prepare the environment, or stand by. Each worker then follows its assignment. & Refuses file writes (including writes by shell commands), claims, commits, PRs, integrations, and votes until the plan closes. Checks each proposed plan, and publishes each assignment as that worker's claim when the plan closes. \\
\addlinespace
Standby (\textbf{\texttt{S}}) & A standby worker stays idle unless a peer sends it a concrete request by DM. & Keeps a standby worker asleep until a peer sends it a DM. A woken standby worker counts as active and must vote. \\
\addlinespace
Delivery & A builder delivers only files that it commits and integrates into main. A file that a shell command writes into the task directory without a commit is not delivered. & None. \\
\addlinespace
Verification & A verifier first solves the task its own way without reading the builder's answer. It then checks the builder's result against every requirement of the task and looks for valid answers that the builder missed. Before voting, it posts a note that lists every candidate answer it checked and why it accepts or rejects each one. It sends each difference to the builder by DM. & None. \\
\bottomrule
\end{tabular}
\end{table*}

\textbf{Standup protocol.}\quad
Under standup planning, a run starts with a standup. First, every worker inspects the task read-only: it installs nothing, writes no files, and makes no claims. Second, the lowest-numbered worker drafts a plan with one assignment per worker. The plan gives each deliverable file exactly one builder and each builder at most one verifier, and it splits the task across builders only where the parts are independent. If something must be installed, a worker may be assigned to prepare the environment. Every remaining worker, which we call a spare worker, stands by. For the first 90~s, the harness accepts a first draft only from the lowest-numbered worker. It rejects any plan that omits a worker, gives a file two builders, or gives a builder two verifiers. Third, each other worker either agrees to the plan or sends the drafter a concrete objection by DM. A worker may also propose a revised plan, which replaces the current plan and resets agreement. The harness refuses a revision from a worker that has not sent a DM since the current plan was proposed. The plan closes when every active worker agrees to the same proposal. If the workers have not agreed 120~s after the first proposal, the harness adopts the latest proposal. When the plan closes, the harness publishes each assignment as that worker's claim on the Board, and the workers start on their assignments.

\subsection{Settings}
\label{app:wd-settings}
Each run has four GPT-6-Luna workers at medium reasoning effort, and each worker runs in its own Codex CLI session. The tasks are the 32-task TB2.1 subset and the 77-task NL2RepoBench subset of the main evaluation (Table~\ref{tab:benchmarks}). Each configuration runs every task once in each of three rounds, which gives 96 TB2.1 runs and 231 NL2RepoBench runs per configuration.

Three settings differ from the main evaluation. First, every TB2.1 task receives a 15-minute adjusted horizon. This equals the main evaluation's horizon for 17 tasks; the main evaluation gives the other 15 tasks 20 minutes (2 tasks) or 30 minutes (13 tasks). NL2RepoBench tasks keep the main evaluation's 30-minute horizon. Second, adjusted time uses the Qwen3.8-27B reference cost of Figure~\ref{fig:all-model-reference-cost} instead of the GPT-6-Luna reference cost. Third, workers use medium reasoning effort, whereas the main evaluation uses high reasoning effort. The three configurations share these settings, so their scores can be compared with each other. They cannot be compared with the GPT-6-Luna results in Table~\ref{tab:gpt6-configuration-results}.

\subsection{Metrics}
\label{app:wd-metrics}
\paragraph{Task success and test pass rate.}
On TB2.1, a run succeeds if the task's tests pass. Few NL2RepoBench runs pass every test (8 to 10 of 231 per configuration), so on NL2RepoBench we report the test pass rate: the fraction of a task's tests that pass, averaged over tasks.

\textbf{Tokens per run.}\quad
A run is one attempt at one task. Its tokens are the input and output tokens of every model call in the four workers' sessions. Input tokens include cached prompt tokens, which make up about 96 to 97\% of input tokens (measured on all NL2RepoBench runs and on 60 of the 96 TB2.1 runs of each configuration). Output tokens, including reasoning, are under 1\% of the total. Tokens used by the LLM judge are not counted.

\textbf{Duplicate PRs.}\quad
For each run, an LLM judge (GPT-6.1-Sol at medium reasoning effort) places two PRs in the same work unit when they add the same new content. Within a work unit, the author of the earliest PR is the unit's first author, and every later PR in the unit by a different worker is a duplicate PR. The count of all PRs includes the PRs that the harness opens automatically when a worker integrates its branch.

\textbf{Racing claims.}\quad
A claim is racing if it repeats at least one earlier claim by another worker and none of the earlier claims that it repeats had reached the claiming worker when its model issued the claim. An earlier claim has reached a worker once the harness has added it to the worker's context as a Board update, once the worker has read the Board after the claim was posted, or once the worker has received any DM from the earlier claimant. The same judge decides whether two claims cover the same work. Under \textbf{\texttt{DOV+PS}}, the harness publishes every plan assignment as a claim when the plan closes, so these claims reach every worker at once and cannot race. The racing share for \textbf{\texttt{DOV+PS}} therefore counts only claims made outside the plan.

\subsection{Full Results}
\label{app:wd-results}
Table~\ref{tab:wd-results} lists every measure of Figure~\ref{fig:work-delegation-impact}, together with the number of runs that ended by vote and the number of runs with at least one duplicate PR or racing claim. The p-values in this subsection and in Section~\ref{sec:work-delegation} come from a two-sided paired sign-flip test over tasks. For each task, the test sums the scores or tokens of the task's three runs under each of the two compared configurations and takes the difference of the two sums. It then draws 50,000 random sign flips of these per-task differences. The p-value is the fraction of draws in which the absolute value of the summed differences is at least as large as the observed one. Task success on TB2.1 and the test pass rate on NL2RepoBench did not differ significantly between any two of the three configurations (TB2.1: $p \geq 0.43$; NL2RepoBench: $p \geq 0.09$).

\begin{table*}[t]
\centering
\caption{\textbf{Full results of the work-delegation study.} Four GPT-6-Luna workers and three rounds, with 96 runs per configuration on TB2.1 and 231 on NL2RepoBench. Score is task success on TB2.1 and test pass rate on NL2RepoBench. Score and tokens per run are means over rounds $\pm$ standard deviations across rounds. \ours{} has no vote and always runs to the time limit. The last two columns give duplicate PRs over all PRs and racing claims over submitted claims, with the number of runs that contain at least one in parentheses. For \textbf{\texttt{DOV+PS}}, racing claims count only claims outside the standup plan.}
\label{tab:wd-results}
\small
\begin{tabular}{@{}llrrrrr@{}}
\toprule
Benchmark & Configuration & Score (\%) & Tokens per run (M) & Ended by vote & Duplicate PRs & Racing claims \\
\midrule
TB2.1 & \ours{} & 68.8 $\pm$ 0.0 & 23.9 $\pm$ 2.7 & -- & 25 / 279 (21) & 252 / 771 (91) \\
 & \textbf{\texttt{DOV}} & 66.7 $\pm$ 4.8 & 13.2 $\pm$ 0.4 & 66 of 96 & 2 / 142 (2) & 328 / 888 (94) \\
 & \textbf{\texttt{DOV+PS}} & 64.6 $\pm$ 9.0 & 9.0 $\pm$ 1.0 & 72 of 96 & 0 / 137 (0) & 1 / 39 (1) \\
\midrule
NL2RepoBench & \ours{} & 50.2 $\pm$ 1.4 & 81.6 $\pm$ 0.1 & -- & 92 / 4035 (70) & 799 / 6602 (229) \\
 & \textbf{\texttt{DOV}} & 49.1 $\pm$ 0.1 & 52.8 $\pm$ 1.8 & 191 of 231 & 25 / 2917 (24) & 639 / 6022 (224) \\
 & \textbf{\texttt{DOV+PS}} & 51.3 $\pm$ 2.2 & 53.0 $\pm$ 1.1 & 177 of 231 & 7 / 2312 (7) & 58 / 3308 (53) \\
\bottomrule
\end{tabular}
\end{table*}

\textbf{Tokens.}\quad
On TB2.1, \textbf{\texttt{DOV}} used fewer tokens per run than \ours{} on 30 of the 32 tasks. \textbf{\texttt{DOV+PS}} used fewer tokens than \textbf{\texttt{DOV}} on 27 tasks and fewer than \ours{} on all 32. To see where the savings of \textbf{\texttt{DOV}} came from, we split each run at the moment when the first contribution reached main, that is, when a worker first integrated its work into main. The harness refuses votes until this moment, so it is the earliest point at which a vote can end a run. After the split, \ours{} spent 14.5M of its 23.9M tokens per run, \textbf{\texttt{DOV}} spent 5.4M of 13.2M, and \textbf{\texttt{DOV+PS}} spent 3.8M of 9.0M. A run in which no contribution reached main counts all of its tokens before the split; there were 18 such runs under \ours{}, 16 under \textbf{\texttt{DOV}}, and 10 under \textbf{\texttt{DOV+PS}}, out of 96 each. Of the 10.7M tokens per run that \textbf{\texttt{DOV}} saved relative to \ours{}, 9.1M came from the part of each run after the first contribution reached main (14.5M under \ours{} versus 5.4M under \textbf{\texttt{DOV}}), and 1.6M came from the part before it. On TB2.1, 92 of the 96 \textbf{\texttt{DOV+PS}} plans put at least one worker on standby: 78 had one builder, one verifier, and two standby workers, and 14 had one builder, one verifier, one worker preparing the environment, and one standby worker. On NL2RepoBench, both configurations used fewer tokens than \ours{} ($p < 10^{-4}$), and they differed from each other by 0.2M tokens per run ($p = 0.87$). Of the 231 \textbf{\texttt{DOV+PS}} plans there, the 230 without a standby worker had four builders (144 plans), three builders and one verifier (77), or two builders and two verifiers (9).

\textbf{Votes.}\quad
A run that ends by vote can stop on a commit that fails the task's tests. On TB2.1, this happened in 12 of the 66 \textbf{\texttt{DOV}} runs that ended by vote (18\%) and in 15 of the 72 \textbf{\texttt{DOV+PS}} runs that ended by vote (21\%). \ours{} solved more runs than \textbf{\texttt{DOV+PS}} on five tasks. On these tasks, \textbf{\texttt{DOV+PS}} failed 10 of its 15 runs: 5 stopped by vote on a failing commit, and 5 ran to the time limit. In 59 of the 72 \textbf{\texttt{DOV+PS}} runs that ended by vote, two workers were still on standby, so the votes of the other two ended the run. Of these 59 runs, 12 (20\%) stopped on a failing commit, close to the 18\% of \textbf{\texttt{DOV}}, whose runs needed four votes to end. We do not report this measure on NL2RepoBench, where only 8 to 10 of the 231 runs of each configuration passed every test.

\subsection{Ablations of the Individual Rules}
\label{app:wd-ablations}
\begin{figure*}[t]
\centering
\includegraphics[width=\textwidth]{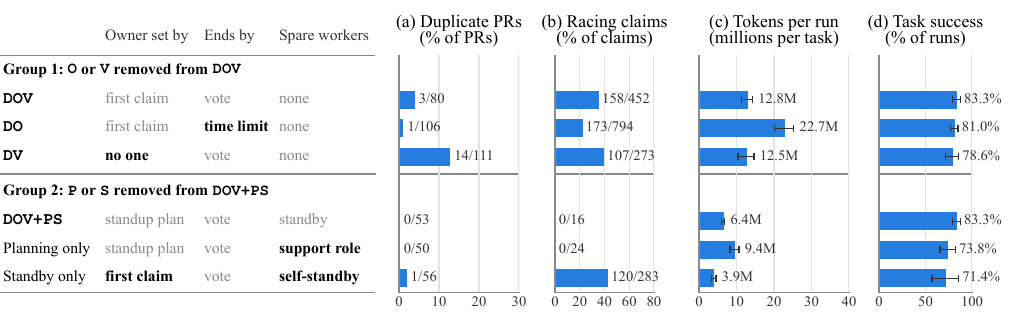}
\caption{\textbf{Ablations of the individual rules on 14 TB2.1 tasks.} Group~1 removes ownership (\textbf{\texttt{O}}) or completion voting (\textbf{\texttt{V}}) from \textbf{\texttt{DOV}}, and its dark table entries differ from \textbf{\texttt{DOV}}. Group~2 removes standup planning (\textbf{\texttt{P}}) or standby (\textbf{\texttt{S}}) from \textbf{\texttt{DOV+PS}}, and its dark entries differ from \textbf{\texttt{DOV+PS}}. The panels, labels, and whiskers are as in Figure~\ref{fig:work-delegation-impact}. For the two configurations with a plan, racing claims count only claims outside the plan. Each row has 42 runs (14 tasks, three runs per task).}
\label{fig:wd-ablations}
\end{figure*}

We developed the rules on a subset of TB2.1 and ran the ablations on 14 tasks drawn at random from the rest of TB2.1. The settings are those of Appendix~\ref{app:wd-settings}, with 42 runs per configuration (14 tasks and three rounds). Figure~\ref{fig:wd-ablations} reports the results.

The first group removes ownership or completion voting from \textbf{\texttt{DOV}}. Each resulting configuration is named by the rules it keeps: \textbf{\texttt{DO}} has no vote, and \textbf{\texttt{DV}} has no ownership rule. The second group removes standup planning or standby from \textbf{\texttt{DOV+PS}} and keeps its other rules (\textbf{\texttt{D}}, \textbf{\texttt{O}}, \textbf{\texttt{V}}, and the delivery and verification rules). Without standby (planning only), the plan gives each spare worker an active support role, in which the worker checks the builders' results read-only and votes. Without a plan (standby only), a worker can put itself on standby with a tool call when every useful role is taken, and it then sleeps until a peer sends it a DM.

\textbf{Ownership prevents duplicate PRs, and voting saves tokens.}\quad
Under \textbf{\texttt{DV}}, 12 of 42 runs had a duplicate PR, compared with 3 of 42 under \textbf{\texttt{DOV}}. Because this comparison counts runs, we use Fisher's exact test over runs, which treats the three runs of a task as independent ($p = 0.020$). Removing \textbf{\texttt{O}} barely changed tokens per run. Under \textbf{\texttt{DO}}, every run continued to the time limit. Tokens per run rose from 12.8M under \textbf{\texttt{DOV}} to 22.7M under \textbf{\texttt{DO}}, and the number of solved runs changed from 35 to 34. After the first contribution reached main, the workers in the \textbf{\texttt{DO}} runs made 14,163 tool calls. Only 390 of these calls (2.8\%) wrote a file through the file tool, made a commit, or opened, updated, checked out, or integrated work through a PR or branch. Of the other calls, 10,367 went to the Board, messaging, waiting, and similar tools, 2,612 were shell commands, and 794 were file reads, verification runs, and PR reviews.

To check whether stopping by vote gives up later fixes, we saved the state of the task environment in every \textbf{\texttt{DO}} run every three minutes and shortly after each contribution reached main, and we scored each saved state with the task's unchanged tests. We excluded two tasks whose deliverable is a running service, which a saved state does not keep, and one task whose saved states could not be scored. Of the remaining 33 runs, we also excluded the 7 in which no contribution reached main. In each of the other 26 runs, the final saved state reproduced the official score. In 18 of these runs, the state saved shortly after the first contribution reached main already passed, and 5 runs never passed. In the other 3 runs, which came from two tasks, a later contribution turned a failing state into a passing one. \textbf{\texttt{DOV}} solved all six of its runs on these two tasks. No run that passed at some point failed at the end.

\textbf{Standby saves tokens, and planning removes claim races.}\quad
The two configurations with standby used the fewest tokens: 6.4M per run for \textbf{\texttt{DOV+PS}} and 3.9M for standby only, compared with 9.4M for planning only. The two configurations with a plan had no racing claims, whereas 120 of 283 claims under standby only were racing. Planning only and standby only ended by vote in 31 and 30 of 42 runs, compared with 36 for \textbf{\texttt{DOV+PS}}. Task success did not differ significantly among the three configurations (pairwise Fisher's exact test over runs, $p \geq 0.29$).

\section{Additional Results for Agent Swarms in Auto-R\&D (CPU-Bounded Tasks)}
\label{app:autord}

This appendix first gives the full analysis (Appendix~\ref{app:autord-full}). It then lists the tasks and setup details (Appendix~\ref{app:autord-tasks}), reports the scores over time (Appendix~\ref{app:autord-scores}), describes the labels and their checks (Appendix~\ref{app:autord-labels}), and tabulates the behavior by swarm size with further analyses (Appendix~\ref{app:autord-more}).

\subsection{Full Analysis}
\label{app:autord-full}


Coding benchmarks give agents a specified task, and fixed tests or a verifier check the result. Automated research and development (Auto-R\&D) has no fixed target: an agent proposes a method, measures it, and keeps improving a score until its time runs out. Many different approaches can raise the score, so a swarm can explore alternatives concurrently and build on the best one (parallel competitive exploration). We study how a swarm of research agents spends its time, which ideas it tries, and how it uses shared results, in comparison with a single agent.

\textbf{Setup.}
We draw six tasks at random from the CPU tasks of AutoResearchExam~\cite{ramesh2026autoresearchexam}, a benchmark of 29 open-ended machine learning research tasks. An agent can submit a solution as often as it wants and sees a validation score for each submission. It never sees the score on a hidden test split. The reward of a run is the hidden-test score of its submission with the best validation score. We run \ours{} with a shared workspace and Full communication (PR + Board + Direct) at swarm sizes $n{\in}\{1,4,6,12\}$, and every agent uses GPT-6.2-Sol~\cite{openai2026gpt62} through Codex CLI. All agents of a swarm share one repository, one Board, one grader, and four CPU cores. On the Board, agents post what they plan to try (claims) and what they find (results), and \ours{} pushes every new Board entry, merge, and grade to every agent. A run is one attempt of one swarm size at one task and lasts one wall-clock hour. Each task has 12 runs at $n{=}1$ and three runs at each larger size, which gives 126 runs. The single agent is \ours{} with $n{=}1$ and differs from the standalone SAS.%

Rules assign the time of each tool call and model call to a phase. We call implementing, running experiments, and verifying \emph{hands-on research}. GPT-6.2-Sol labels the idea in every claim by its novelty relative to what has already been tried in the run (repeat or minor tweak, incremental, new mechanism, or new direction) and by its approach family. A \emph{new best} is a submission that raises the best validation score of its run. Unless stated otherwise, each behavior measure is the mean over the six tasks of the per-task mean. Appendices~\ref{app:autord-tasks} and~\ref{app:autord-labels} give the setup details and the checks of the labels, and Table~\ref{tab:autord-behavior} lists all values.


\paragraph{On five of six tasks, swarm and single-agent scores differ by at most 0.010.}
At 50 adjusted minutes, which every run reaches, the mean score of each swarm size is within 0.010 of the single-agent mean on five tasks and 0.026 to 0.251 lower on the sixth. Appendix~\ref{app:autord-scores} reports the scores over time, their significance tests, and how fast each swarm size reaches them.

\begin{figure*}[t]
  \centering
  \includegraphics[width=0.9\textwidth]{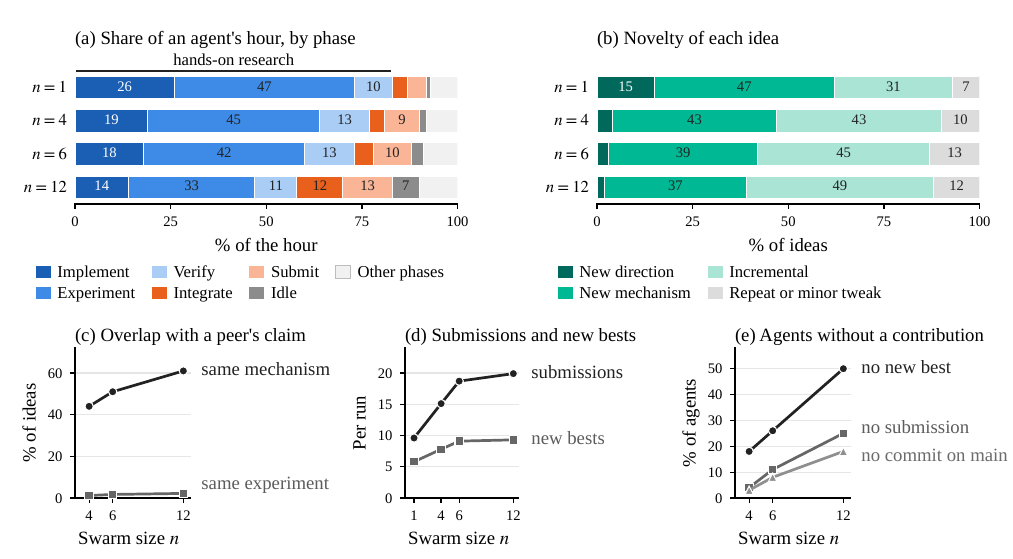}
  \caption{\textbf{Behavior of research agents by swarm size on six AutoResearchExam tasks.} (a) Share of an agent's hour in each phase. Implementing, running experiments, and verifying form hands-on research. \emph{Other phases} are understanding the task, hypothesizing, reading the swarm's work, and sharing. (b) Novelty of each idea relative to what has already been tried in its run. (c) Share of ideas that target the same mechanism, or announce the same experiment, as a peer's claim from the previous 20 minutes. (d) Graded submissions and new bests per run, where a new best is a submission that raises the best validation score of its run. (e) Share of agents with no new best, with no submission, and with no commit on the main branch. Each value is the mean over the six tasks of the per-task mean, and the labels inside the bars are rounded percentages. Table~\ref{tab:autord-behavior} lists all values.}
  \label{fig:autord-behavior}
\end{figure*}

\textbf{Agents of a larger swarm spend less of their hour on hands-on research.}
A single agent spends 84\% of its hour on hands-on research, and an agent of a 12-agent swarm spends 57\% (Figure~\ref{fig:autord-behavior}(a)). Implementation alone falls from 26\% to 14\%. The time moves to the shared repository and the shared grader. Integrating, submitting, and idle time take 4\%, 5\%, and 1\% of the hour at $n{=}1$, and 12\%, 13\%, and 7\% at $n{=}12$. The shared resources also refuse more work as the swarm grows. From $n{=}4$ to $n{=}12$, the share of merge attempts that are refused because the main branch has moved rises from 9\% to 35\%. The share of submissions that are refused because the grader is busy rises from 2\% to 12\%. The loss builds up within the hour. In 12-agent swarms, hands-on research falls from 77\% of the agents' time at minute 15 to 33\% in the last ten minutes, as agents queue to merge and submit before the deadline. The phase shares thus measure the time that coordination costs an agent directly, and this cost grows with the swarm size.

\textbf{Ideas become more incremental as the swarm grows.}
New directions make up 15\% of a single agent's ideas and 2\% of the ideas of a 12-agent swarm, and incremental ideas rise from 31\% to 49\% (Figure~\ref{fig:autord-behavior}(b)). Part of this shift remains when each agent's ideas are judged against its own earlier work alone (Appendix~\ref{app:autord-labels}). In total, a swarm still covers more approaches: a 12-agent swarm tries 11.3 approach families in its hour, against 7.2 for a single agent. Swarms also find the family of their final solution early. This family is first claimed around minute 5 in a swarm and around minute 27 for a single agent, and about half of the claims in a swarm explicitly build on a peer's result or patch. The shift toward incremental ideas holds at equal wall-clock time, and it reverses at equal agent-hours (Appendix~\ref{app:autord-more}).

\textbf{Agents rarely duplicate work, but they converge on the same mechanisms.}
Fewer than 1 idea in 200 repeats a change that has already failed without a new reason or a different variant. At most 2.2\% of the ideas in a swarm announce the same experiment as a peer's claim from the previous 20 minutes (Figure~\ref{fig:autord-behavior}(c)). In Auto-R\&D, the overlap is at the level of the mechanism: 44\% of the ideas at $n{=}4$ and 61\% at $n{=}12$ target a mechanism that a peer claimed in the previous 20 minutes. Agents also build on failures. In swarms, 42--47\% of the ideas take a new angle on an earlier failure, against 11\% for a single agent. Every result reaches every agent, but few agents inspect it. An agent of a 12-agent swarm receives about 1{,}100 updates per hour, and a given result is opened or cited by 18\% of the peers at $n{=}4$ and by at most 7\% at $n{=}12$.

\textbf{Swarms take more steps, and the steps are smaller.}
A single-agent run has 5.8 new bests, and a 12-agent run has 9.3 (Figure~\ref{fig:autord-behavior}(d)). The median step of a new best is 0.005 at $n{=}1$ and 0.002--0.003 in swarms. The total validation gain does not grow with the swarm size and stays at 0.13--0.17. One step still dominates: the largest step brings 63\% of the total gain at $n{=}1$ and 52\% at $n{=}12$. New directions bring the largest steps. A new best from a new direction is typically about twenty times larger than one from any other idea. Per idea, swarms thus try fewer of the ideas that bring the largest steps, although a 12-agent swarm still opens about 4 new directions in its hour, against 2 for a single agent.

\textbf{Half of the agents of a 12-agent swarm never produce a new best.}
At $n{=}12$, 50\% of the agents never produce a new best, 25\% never submit, and 18\% have no commit on the main branch (Figure~\ref{fig:autord-behavior}(e)). At $n{=}4$, these shares are 18\%, 4\%, and 3\%. The final solution still combines the work of most agents. It carries commits from 3.8 of 4 agents and from 9.4 of 12 agents, and the largest author's share falls from 41\% to 24\%.

In summary, each agent of a larger swarm spends less of its hour on hands-on research and more on merging, submitting, and waiting. Per idea, the swarm proposes fewer new directions, and it improves an approach that it finds early in more and smaller steps. Duplicated experiments are rare, and the time goes to the shared merge and grading path. The results hold for GPT-6.2-Sol, one coordination protocol, a one-hour budget, and a CPU allocation that all agents of a swarm share.

\subsection{Tasks and Setup Details}
\label{app:autord-tasks}

Table~\ref{tab:autord-tasks} lists the six tasks. All agents of a run execute their commands in one task container and share its data. They also share four CPU cores (eight hardware threads) at every swarm size, and the grader has a separate allocation of the same size. Each agent edits its own branch and merges into the main branch through PRs. On the Board, agents post claims, results, and patch summaries (what they merged), and agents can also message each other directly. Every agent runs at high reasoning effort with at most 32k output tokens per turn. At $n{=}1$, \ours{} does not pause after a turn to wait for updates from peers, and it prompts the agent at once to keep improving its solution.

\begin{table}[!htbp]
\centering
\small
\caption{\textbf{The six AutoResearchExam tasks.} Names and areas follow the task list in the benchmark's repository. \emph{Compact encoding} is short for the name \emph{Compact encoding for a column with many categories}.}
\label{tab:autord-tasks}
\begin{tabular}{lll}
\toprule
\textbf{Task} & \textbf{Area in the benchmark} & \textbf{Task identifier} \\
\midrule
Compact encoding & Representation learning & \texttt{hicard-latent-encoder} \\
Sparse panel imputation & Imputation & \texttt{act-tensor-sparse-panel-imputation-r2} \\
Unlabeled pool pruning & Data selection & \texttt{activeprune-al-unlabeled-pool-pruning} \\
Budgeted imputation & Imputation & \texttt{budgeted-imputation-mcar50} \\
Recover river flow links & Statistical methods & \texttt{causalrivers-heldout-station-graph-auroc} \\
Group robust coreset selection & Data selection & \texttt{coreset-selection-group-robust-waterbirds} \\
\bottomrule
\end{tabular}
\end{table}

\subsection{Scores over Time}
\label{app:autord-scores}

We report scores against adjusted time (Appendix~\ref{app:adjusted-horizon}). In these runs, one wall-clock hour corresponds to at least 53.8 adjusted minutes. We therefore compare configurations at 50 adjusted minutes, which every run reaches. The hidden-test score of a run at a given time is the hidden-test score of its submission with the best validation score so far, and a higher score is better on all six tasks. This score can fall when a new best-validation submission scores lower on the hidden test, which happens at least once in 48 of the 126 runs. For a difference in mean score between two sets of runs, we report the $p$-value of a two-sided exact permutation test over runs. Figure~\ref{fig:autord-hidden-test} shows the hidden-test score over time, and Table~\ref{tab:autord-scores} gives the scores at 50 minutes.


\begin{table}[!htbp]
\centering
\small
\setlength{\tabcolsep}{5pt}
\caption{\textbf{Hidden-test score at 50 adjusted minutes on six AutoResearchExam tasks.} Scores are means over 12 runs for $n{=}1$ and over three runs for each larger swarm size, and the range gives the lowest and highest $n{=}1$ run. The last three columns give the adjusted minute from which the mean score of a swarm stays at or above the $n{=}1$ mean at 50 minutes. A dash marks a swarm whose mean is below that value at 50 minutes. A higher score is better.}
\label{tab:autord-scores}
\begin{tabular}{lcccccccc}
\toprule
 & \multicolumn{5}{c}{\textbf{Hidden-test score at 50 minutes}} & \multicolumn{3}{c}{\textbf{\makecell{Minute of reaching\\the $n{=}1$ score}}} \\
\cmidrule(lr){2-6}\cmidrule(lr){7-9}
\textbf{Task} & $n{=}1$ & $n{=}1$ range & $n{=}4$ & $n{=}6$ & $n{=}12$ & $n{=}4$ & $n{=}6$ & $n{=}12$ \\
\midrule
Compact encoding & 0.630 & [0.613, 0.641] & 0.638 & 0.638 & 0.634 & 17.2 & 14.2 & 19.8 \\
Sparse panel imputation & 0.514 & [0.500, 0.522] & 0.518 & 0.521 & 0.521 & 20.0 & 21.2 & 20.0 \\
Unlabeled pool pruning & 0.308 & [0.276, 0.325] & 0.317 & 0.312 & 0.316 & 12.3 & 42.5 & 27.8 \\
Budgeted imputation & 0.585 & [0.579, 0.589] & 0.584 & 0.584 & 0.587 & -- & -- & 34.0 \\
Recover river flow links & 0.684 & [0.633, 0.705] & 0.687 & 0.685 & 0.694 & 39.8 & 39.2 & 30.0 \\
Group robust coreset selection & 0.553 & [0.075, 0.733] & 0.490 & 0.527 & 0.302 & -- & -- & -- \\
\bottomrule
\end{tabular}
\end{table}

\textbf{Swarms reach the single agent's 50-minute score in under half the time on two of six tasks.}\quad
On \emph{Compact encoding} and \emph{Sparse panel imputation}, the mean score of every swarm size reaches the single agent's 50-minute mean after 14.2 to 21.2 minutes and stays at or above it. At 20 minutes, the swarms score 0.630--0.634 on \emph{Compact encoding} and 0.513--0.514 on \emph{Sparse panel imputation}, against 0.607 and 0.506 for the single agent. At 15 minutes on \emph{Compact encoding}, 8 of the 9 swarm runs score above the highest of the 12 single-agent runs. On this task, the single agent then closes most of the gap: at 50 minutes, the swarms score 0.634--0.638 against 0.630. On \emph{Sparse panel imputation}, the swarms keep a lead: at 50 minutes, they score 0.518--0.521 against 0.514. Pooled over the three swarm sizes, the nine swarm runs have a higher mean score than the 12 single-agent runs at 50 minutes on both tasks ($p = 0.033$ and $p = 0.007$).

\textbf{On the other four tasks, swarms are not reliably ahead.}\quad
On \emph{Unlabeled pool pruning}, \emph{Budgeted imputation}, and \emph{Recover river flow links}, the swarm means at 50 minutes are within 0.010 of the single-agent mean and above it in 7 of the 9 cases. On \emph{Group robust coreset selection}, scores vary most between runs: the 12 single-agent runs range from 0.075 to 0.733 at 50 minutes. Every swarm size has a lower mean than the single agent on this task, and 4 of the 9 swarm runs score below 0.30, against 1 of the 12 single-agent runs. One 12-agent run stays at a hidden-test score of zero for the whole hour. On each of these four tasks, the pooled swarm runs do not differ significantly from the single-agent runs ($p > 0.2$).

\textbf{No single swarm size differs significantly from the single agent at 50 minutes.}\quad
All 18 swarm means at 50 minutes lie inside the range of the 12 single-agent runs. With three runs per swarm size, none of the 18 differences from the single-agent mean is significant at the 0.05 level. The smallest $p$-value is 0.053, for the 12-agent swarm on \emph{Group robust coreset selection}, where the swarm scores lower. The two significant differences above appear only when the three swarm sizes are pooled, and their $p$-values are not corrected for the six tasks.

\textbf{Twelve agents on the same CPUs do not outperform four.}\quad
A larger swarm has more agents but the same four CPU cores for its experiments. From 4 to 12 agents, the 50-minute score rises on three tasks and falls on three. The change is at most 0.007 on five tasks, and the score falls from 0.490 to 0.302 on \emph{Group robust coreset selection}. Swarms also receive their first score later than the single agent: after 2.9, 2.9, and 3.5 adjusted minutes on average for $n{=}4$, $n{=}6$, and $n{=}12$, against 2.0 minutes for $n{=}1$.

\textbf{The time-averaged score does not favor swarms.}\quad
The benchmark's headline metric, AUARC, is the time-weighted average of the hidden-test score over a run~\cite{ramesh2026autoresearchexam}. We compute this average over the first 50 adjusted minutes and count a score of zero before the first graded submission of a run. No swarm size differs significantly from the single agent on any task (smallest $p = 0.077$), and no pooled difference is significant ($p \geq 0.099$). The swarm mean is above the single-agent mean in 5 of the 18 cases. Every run has a graded score by minute 5.7. From minute 6 to minute 50, the pooled swarms have a higher average than the single agent on \emph{Compact encoding} (by 0.018, $p = 0.002$) and on \emph{Sparse panel imputation} (by 0.008, $p = 0.010$). They do not differ significantly on the other four tasks ($p \geq 0.057$). The two windows differ in the first six minutes, in which the swarms receive their first score later.

\begin{figure}[!htbp]
  \centering
  \includegraphics[width=\linewidth]{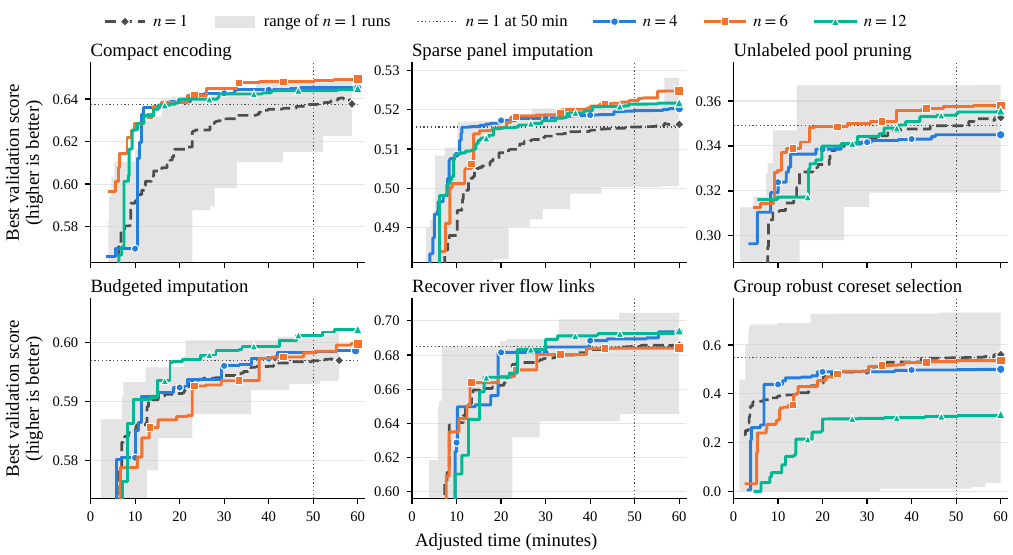}
  \caption{\textbf{Best validation score over adjusted time for a single agent and for swarms of 4, 6, and 12 agents on six AutoResearchExam tasks.} A curve shows the best validation score among the submissions so far. Lines, band, and dotted lines follow Figure~\ref{fig:autord-hidden-test}. Each $y$-axis is cropped, so the lowest early scores are not shown.}
  \label{fig:autord-validation}
\end{figure}

\textbf{Validation scores follow the same pattern.}\quad
Figure~\ref{fig:autord-validation} shows the best validation score, which the agents see. At 50 minutes, the swarm means lie between 0.004 below and 0.011 above the single-agent mean on five tasks. On \emph{Group robust coreset selection}, they lie 0.016 to 0.240 below it.

\subsection{Phases, Idea Labels, and Their Checks}
\label{app:autord-labels}

We record every tool call and model call with its timing, every Board entry and message, and every commit, merge, submission, and grade.

\textbf{Phases.}\quad
Rules sort each tool call into one of ten phases: understanding the task or data, hypothesizing, implementing, experimenting (running, waiting for, and monitoring jobs), verifying, reading the swarm's work, sharing, integrating, submitting, and idle. The time of a model call goes to the phase of the tools that it issues, and a model call that issues no tool counts as hypothesizing. To check the rules, an LLM judge labeled 934 sampled calls from their full arguments and output. The rules agree with the judge on 81\% of the calls, or on 87\% when calls are weighted by time (Cohen's $\kappa = 0.76$).

\textbf{Ideas.}\quad
GPT-6.2-Sol labels every claim on three things. The kind is one of refine, extend, new approach, combine, tune, diagnose, verify, engineering, or operations. The novelty, relative to what has already been tried in the run, is one of repeat or minor tweak, incremental, new mechanism, or new direction. The family is the approach family of the idea. Each task has its own taxonomy of 6--12 families, which the LLM builds from a sample of claims. To check these labels, we labeled 600 claims from after minute 10 again, one at a time, against the complete history of the run. The two labelings give the same novelty level for 80\% of the claims and the same family for 93\%. Cohen's $\kappa$ is 0.93 for families, 0.76 for kinds, and 0.66 for novelty. In the second labeling, 49\% of a single agent's ideas are new mechanisms or directions, against 27\% of the ideas in swarms. A further pass judges the novelty of swarm claims against the agent's own earlier work only and gives 40\%, which is still below the single agent's 49\%. Part of the gap between swarms and the single agent thus comes from each agent's own choices, and the rest comes from ideas that a peer has already tried. Novelty is judged against what the Board shows, and it does not measure novelty relative to the literature.

\textbf{Repeats and duplicates.}\quad
For each claim, text similarity finds the closest earlier failed results and the closest peer claims from the previous 20 minutes. The LLM then judges whether the claim repeats a failure, takes a new angle on it, duplicates a peer's experiment, or shares only the mechanism. As a recall check, 300 random swarm claims were judged against every earlier failure and every recent peer claim. This check found no repeated failure. It found the same rate of duplicated experiments, and the main pass had also found each of these cases.

\subsection{Behavior by Swarm Size and Further Analyses}
\label{app:autord-more}

Table~\ref{tab:autord-behavior} lists the behavior measures of the one-hour runs by swarm size. The paragraphs after the table report further analyses.


\begin{table}[!htbp]
\centering
\small
\caption{\textbf{Behavior of research agents by swarm size.} Each value is the mean over the six tasks of the per-task mean in the one-hour runs. A dash marks a measure that is undefined or not tabulated for a single agent. Time shares are rounded, and the phases that the table omits (understanding the task, hypothesizing, reading the swarm's work, and sharing) make up the remainder. Overlap with a peer is measured against the peer's claims from the previous 20 minutes.}
\label{tab:autord-behavior}
\begin{tabular}{lcccc}
\toprule
\textbf{Measure} & $n{=}1$ & $n{=}4$ & $n{=}6$ & $n{=}12$ \\
\midrule
\multicolumn{5}{l}{\textbf{Time: share of an agent's hour}} \\
\quad Implement & 26\% & 19\% & 18\% & 14\% \\
\quad Experiment & 47\% & 45\% & 42\% & 33\% \\
\quad Verify & 10\% & 13\% & 13\% & 11\% \\
\quad Integrate & 4\% & 4\% & 5\% & 12\% \\
\quad Submit & 5\% & 9\% & 10\% & 13\% \\
\quad Idle & 1\% & 2\% & 3\% & 7\% \\
\quad First submission of a typical agent (minute) & 2 & 11 & 16 & 26 \\
\quad Claims per agent-hour & 16 & 23 & 22 & 15 \\
\addlinespace
\multicolumn{5}{l}{\textbf{Ideas: share of ideas}} \\
\quad New direction & 15\% & 4\% & 3\% & 2\% \\
\quad New mechanism & 47\% & 43\% & 39\% & 37\% \\
\quad Incremental & 31\% & 43\% & 45\% & 49\% \\
\quad Repeat or minor tweak & 7\% & 10\% & 13\% & 12\% \\
\quad Approach families tried by the swarm & 7.2 & 10.9 & 11.3 & 11.3 \\
\quad Approach families tried by each agent & 7.2 & 7.2 & 6.8 & 5.4 \\
\quad Next idea switches family & 87\% & 76\% & 71\% & 68\% \\
\addlinespace
\multicolumn{5}{l}{\textbf{Overlap and attention}} \\
\quad Ideas that repeat a failed idea & 0.0\% & 0.1\% & 0.3\% & 0.4\% \\
\quad Ideas that take a new angle on a failed idea & 11\% & 42\% & 46\% & 47\% \\
\quad Ideas with the same experiment as a peer's & -- & 1.2\% & 1.7\% & 2.2\% \\
\quad Ideas with the same mechanism as a peer's & -- & 44\% & 51\% & 61\% \\
\quad Gain reports that a peer opened or cited & -- & 37\% & 35\% & 33\% \\
\quad Failure reports that a peer opened or cited & -- & 23\% & 25\% & 25\% \\
\addlinespace
\multicolumn{5}{l}{\textbf{Communication}} \\
\quad Updates received per agent-hour & -- & 467 & 731 & 1{,}108 \\
\quad Direct messages per agent-hour & -- & 17 & 19 & 15 \\
\quad Board reads per agent-hour & -- & 88 & 100 & 81 \\
\quad Pairs of agents that exchange messages & -- & 94\% & 88\% & 57\% \\
\quad Message partners per agent & -- & 2.9 & 4.6 & 7.0 \\
\quad Messages with a reply within 10 minutes & -- & 73\% & 64\% & 57\% \\
\addlinespace
\multicolumn{5}{l}{\textbf{Gains}} \\
\quad Graded submissions per run & 9.6 & 15.1 & 18.7 & 19.9 \\
\quad New bests per run & 5.8 & 7.8 & 9.1 & 9.3 \\
\quad Median step of a new best & 0.005 & 0.002 & 0.003 & 0.002 \\
\quad Share of the total gain from the largest step & 63\% & 61\% & 54\% & 52\% \\
\quad Total validation gain & 0.14 & 0.14 & 0.17 & 0.13 \\
\addlinespace
\multicolumn{5}{l}{\textbf{Claims of a gain}} \\
\quad Submission notes that claim a gain & 45\% & 57\% & 63\% & 69\% \\
\quad Claimed gains that were new bests & 79\% & 63\% & 50\% & 53\% \\
\quad New bests whose note claimed a gain & 53\% & 65\% & 62\% & 75\% \\
\addlinespace
\multicolumn{5}{l}{\textbf{Contribution}} \\
\quad Agents with no new best & -- & 18\% & 26\% & 50\% \\
\quad Agents with no submission & -- & 4\% & 11\% & 25\% \\
\quad Agents with no commit on the main branch & -- & 3\% & 8\% & 18\% \\
\quad Agents with a commit in the final solution & -- & 3.8 & 5.5 & 9.4 \\
\quad Largest author's share of the final solution & -- & 41\% & 31\% & 24\% \\
\addlinespace
\multicolumn{5}{l}{\textbf{Coordination friction}} \\
\quad Merge attempts refused because the main branch had moved & -- & 9\% & 16\% & 35\% \\
\quad Submissions refused because the grader was busy & -- & 2\% & 5\% & 12\% \\
\quad Commits that never reach the main branch & -- & 16\% & 17\% & 29\% \\
\quad Syncs with a merge conflict & -- & 12\% & 10\% & 12\% \\
\bottomrule
\end{tabular}
\end{table}

\textbf{Time on experiments and shared tools.}\quad
Running and waiting for experiments takes the largest share of the hour at every swarm size, 47\% at $n{=}1$ and 33\% at $n{=}12$, and thinking without tool calls stays near 3\%. With 12 agents, a check of the grader's status takes five times longer and a merge takes nearly four times longer than for a single agent, while verification runs take the same time at every swarm size. Agents also start later in larger swarms.
The typical agent makes its first submission after 2 minutes at $n{=}1$ and after 26 minutes at $n{=}12$, and in 12-agent swarms, the first tool call of an agent comes after about 3 minutes. The time from a claim to the agent's own result has a median of 1.1--1.5 minutes at every swarm size. Swarms close 88\% of their claims with a reported result, against 76\% for a single agent. Appendix~\ref{app:whenhow-time-composition} reports a related trade-off for open-weight workers that are already busy, where communication inference competes directly with task work.

\textbf{Ideas over the hour and by kind.}\quad
Ideas narrow over the hour at every swarm size. At the start, about three in four ideas are new mechanisms or directions, and in the last ten minutes, about one in four are. By kind, ideas that refine an existing component grow from 38\% of a single agent's ideas to 47\% at $n{=}12$, and new approaches shrink from 13\% to 2\%. A swarm covers more families because it tries more ideas: over any 10 ideas, a single agent's ideas cover 6.4 families, against 5.9 for a swarm. Each agent of a 12-agent swarm tries 5.4 families, against 7.2 for a single agent, and two agents of a swarm share about 40\% of their families. The share of ideas in the family of the latest new best rises from 15\% at $n{=}1$ to 25\% at $n{=}12$. In 12-agent swarms, about 8 agents end up working on the family of the final solution.

\textbf{Use of shared results.}\quad
Agents share failures as readily as gains. In swarms, about 30\% of the result posts report no gain, and 24--30\% report a gain. About half of the ideas that take a new angle on a failure name the failure that they build on. At every swarm size, about a third of the gain reports and a quarter of the failure reports are opened or cited by any peer. The results that peers do inspect are inspected quickly: the median wait until a peer first opens or cites a result falls from 5 minutes at $n{=}4$ to under 2 minutes at $n{=}12$.

\textbf{Communication.}\quad
A single agent receives about 66 updates per hour, mostly its own grades and commits, and an agent of a 12-agent swarm receives about 1{,}100 (Table~\ref{tab:autord-behavior}). What each agent sends stays flat: direct messages hold at 15--19 per agent-hour at every swarm size. Board posts fall from about 57 per agent-hour to about 40 at $n{=}12$, and broadcasts fall from 3.3 to 1.4 per agent-hour as the swarm grows. Agents thus post more often on the Board than by direct message. Total messages grow with the swarm size to the power 0.82, and total Board entries grow to the power 0.66. The message network becomes sparser. At $n{=}4$, 94\% of the agent pairs exchange messages, and at $n{=}12$, 57\% do, although each agent of a 12-agent swarm still exchanges messages with about 7 others. The Gini coefficient of messages received rises from 0.18 at $n{=}4$ to 0.33 at $n{=}12$, and the share of messages that receive a reply within 10 minutes falls from 73\% to 57\%. The purpose of messages is stable across swarm sizes: about a third coordinate work, over a quarter report results, and three in four cite a peer's work. Appendix~\ref{sec:oss-communication-behavior} reports a related gap between delivery and uptake for open-weight swarms, where sending messages does not ensure two-way communication.

\textbf{Sources of the gain.}\quad
Two or three steps bring 80\% of the total validation gain at every swarm size, and in swarms, about half of all new bests add less than 0.003 to the validation score. Ideas that extend the current best bring 43--48\% of the gain of a run at every swarm size, and new approaches bring 20--37\%. Ideas that combine two results bring at most a tenth. Among ideas with a reported result, 55\% of new directions report a gain, against 24\% of incremental ideas. The authors of the benchmark report a related result for single agents over 24 hours, where a switch to a new idea yields about nine times the gain of a refinement step~\cite{ramesh2026explore}. Small steps are not noise of the grader, which is deterministic: a resubmission of the same code receives the same score. Steps under 0.001 still raise the hidden-test score 91\% of the time.

\textbf{Claims of a gain.}\quad
The share of submission notes that claim a gain rises from 45\% at $n{=}1$ to 69\% at $n{=}12$. When a note says that the submission improves the score, the submission is a new best 79\% of the time for a single agent, and 63\%, 50\%, and 53\% of the time at $n{=}4$, $n{=}6$, and $n{=}12$. In 6-agent and 12-agent swarms, about nine in ten of the wrong claims come within 10 minutes of a peer's post of a score that is at least as high. One hypothesis is that the agent measures its gain against the solution that it started from, which a peer has since passed.

\textbf{Roles.}\quad
Progress passes between agents: in 12-agent swarms, 94\% of the new bests come from a different agent than the previous new best. Reviews are concentrated on few agents, and their Gini coefficient rises from 0.53 to 0.61 as the swarm grows. The agents of a larger swarm also differ more from each other. The standard deviation of the hands-on research share across the agents of a swarm rises from 2~pp at $n{=}4$ to 5~pp at $n{=}12$.

\textbf{Working habits and reward.}\quad
Among runs of the same task and swarm size, we tested 17 traits of how a run works, from the share of hands-on research to the message volume, with rank correlations and a Benjamini--Hochberg correction. Only one trait passes the correction: runs that open more new directions end with a lower reward (rank correlation $-0.31$). Runs that are behind at minute 30 open more new directions later, so the link may run from being behind to searching more widely. Among runs of the same task and swarm size, the best validation score at minute 30 has a correlation of 0.57 with the final reward.

\textbf{Selection on validation.}\quad
The gap between the validation score and the hidden-test score of the selected submission is about 0.011 at every swarm size, and it does not grow with the number of submissions (rank correlation $-0.08$). The selected submission has the best hidden-test score of its run in 68\% of single-agent runs and in 44--56\% of swarm runs. The hidden-test score that selection on validation loses is 0.002--0.005.

\textbf{Tokens.}\quad
The median context per model call grows from about 97{,}000 to 119{,}000 tokens, and each agent makes 250--320 model calls per hour at every swarm size.

\textbf{Equal agent-hours.}\quad
A second set of 40 runs on ten other tasks gives every swarm size 12 agent-hours: one agent for 12 hours, or 4, 6, or 12 agents for 3, 2, or 1 hours. In these runs, new mechanisms or directions make up 29\% of the single agent's ideas, against 37--48\% for the swarms. Ideas narrow as a run goes on, and the single agent's run is the longest. Merge refusals follow the swarm size: 8\% of merge attempts are refused for 4 agents over 3 hours, and 20\% for 12 agents over 1 hour. In the swarms, 71--88\% of new bests come from a different agent than the previous new best. The gain per 100 million input tokens is 0.02--0.05 for all four swarm sizes.

\clearpage
\section{Additional Results for Agent Swarms in Auto-R\&D (GPU-Bounded Tasks)}
\label{app:yiran-training-scores}
\begingroup
\definecolor{YiranTrainingOrange}{RGB}{173,75,9}
The single agent finishes ahead of the swarm on both training tasks, but the gap varies across benchmarks (Figure~\ref{fig:swarm-model-training}a,b). At 16~h, the swarm trails the single agent by 10.33~pp on CypherBench and 6.67~pp on Neo4j Text2Cypher, yet leads by 3.08~pp across the two Mind the Query splits. On embedding, the swarm trails on all four benchmark families, with the largest gap on LongEmbed (3.48~pp).

\noindent\textbf{KG performance plateaus early.} Within four minutes, one worker launches a joint training pipeline while the other three prepare examples for Cypher generation, semantic querying, and graph reasoning. The team agrees to stop at 25,000 updates and freeze the model before evaluating it on a reserved development set. By 4~h, the swarm's mean has risen from 15.25 to 23.13, already below the single agent's 25.63. The team freezes the weights at 4~h 46~min. Workers continue to check retrieval, query execution, and answer quality, but the same weights score 23.11 at 8, 12, and 16~h (Figure~\ref{fig:swarm-model-training}a).

\noindent\textbf{Embedding gains vary across objectives.} One worker proposes a low-rank update on hard retrieval pairs. The other workers check for data overlap, verify the weight merge, and run a classification diagnostic after selection. The update raises the six-family development score from 0.87747 to 0.88111. Over the full interval from 4 to 8~h, which also includes an earlier weight update, the held-out mean falls from 66.76 to 65.86 (Figure~\ref{fig:swarm-model-training}b). LongEmbed gains 0.25~pp, while MTEB41, Honda, and Disney lose 0.34, 0.33, and 3.19~pp, respectively. Because we average scores within each family and weight the four families equally, Disney alone accounts for 0.80 of the 0.90-point decline.
\par\endgroup

\begingroup
All scores use a 0--100 scale. Each group supplied one checkpoint per task and cutoff. Delta columns subtract the indicated comparator from the swarm score before rounding. Scores are reported for a single run per setup.
\par\medskip\noindent\textbf{4-hour checkpoints: KG, Honda, and Disney}\par\smallskip
{\centering\scriptsize\setlength{\tabcolsep}{4pt}\renewcommand{\arraystretch}{1.06}
\begin{tabular}{@{}llrrrrrrr@{}}\hline
 & & \multicolumn{4}{c}{Held-out score} & \multicolumn{3}{c}{Swarm minus comparator}\\
Dataset or setting & Metric & Original & Single & 4 indep. & Swarm & Original & Single & 4 indep.\\\hline
BRINK family, complete & Answer F1 & 1.82 & 6.61 & 8.68 & 6.39 & +4.58 & -0.21 & -2.29\\
BRINK family, incomplete & Answer F1 & 39.56 & 40.83 & 41.92 & 42.00 & +2.44 & +1.17 & +0.08\\
BRINK fb15k237, complete & Answer F1 & 48.29 & 54.86 & 53.28 & 51.80 & +3.51 & -3.06 & -1.48\\
BRINK fb15k237, incomplete & Answer F1 & 35.18 & 44.86 & 39.30 & 40.46 & +5.28 & -4.40 & +1.16\\
BRINK wikidata5m, complete & Answer F1 & 23.80 & 33.93 & 31.25 & 46.19 & +22.40 & +12.26 & +14.94\\
BRINK wikidata5m, incomplete & Answer F1 & 15.24 & 18.81 & 19.70 & 18.26 & +3.03 & -0.55 & -1.44\\
CypherBench & Exec. acc. & 0.77 & 9.43 & 0.09 & 0.13 & -0.64 & -9.30 & +0.04\\
GrailQA & Answer F1 & 0.00 & 0.55 & 0.00 & 0.04 & +0.04 & -0.52 & +0.04\\
Mind the Query, automated & Ref. agreement & 55.86 & 56.54 & 58.67 & 57.18 & +1.33 & +0.65 & -1.48\\
Mind the Query, manual & Ref. agreement & 47.18 & 43.93 & 48.22 & 48.59 & +1.41 & +4.66 & +0.37\\
Neo4j Text2Cypher & Strict query EM & 5.81 & 54.64 & 0.00 & 46.92 & +41.11 & -7.72 & +46.92\\
Text2GraphQuery & Exec. acc. & 6.10 & 5.59 & 5.33 & 4.61 & -1.49 & -0.98 & -0.72\\
\hline\end{tabular}\par}
\smallskip\noindent\small KG averages the twelve splits within six benchmark families, with equal weight per family. Execution scores use resolved cases, and coverage can vary by checkpoint.
\par\medskip\noindent\textbf{Embedding retrieval}\par\smallskip
{\centering\scriptsize\setlength{\tabcolsep}{4pt}\renewcommand{\arraystretch}{1.06}
\begin{tabular}{@{}llrrrrrrr@{}}\hline
 & & \multicolumn{4}{c}{Held-out score} & \multicolumn{3}{c}{Swarm minus comparator}\\
Dataset or setting & Metric & Original & Single & 4 indep. & Swarm & Original & Single & 4 indep.\\\hline
Honda & MRR & 68.76 & 69.98 & 69.19 & 68.16 & -0.60 & -1.82 & -1.03\\
Honda & Recall@10 & 90.91 & 89.74 & 91.15 & 90.17 & -0.74 & +0.43 & -0.98\\
Disney & MRR & 88.05 & 83.81 & 88.86 & 87.05 & -1.00 & +3.24 & -1.81\\
Disney & Hit@1 & 82.39 & 76.06 & 83.10 & 80.99 & -1.41 & +4.93 & -2.11\\
Disney & Recall@10 & 39.69 & 42.17 & 40.51 & 39.24 & -0.45 & -2.93 & -1.27\\
\hline\end{tabular}\par}
\smallskip\noindent Honda uses synthetic queries. Disney uses supporting documents as proxy relevance labels.
\clearpage
\par\medskip\noindent\textbf{4-hour checkpoints: MTEB41}\par\smallskip
{\centering\scriptsize\setlength{\tabcolsep}{4pt}\renewcommand{\arraystretch}{1.06}
\begin{tabular}{@{}llrrrrrrr@{}}\hline
 & & \multicolumn{4}{c}{Held-out score} & \multicolumn{3}{c}{Swarm minus comparator}\\
Dataset or setting & Metric & Original & Single & 4 indep. & Swarm & Original & Single & 4 indep.\\\hline
AmazonCounterfactualClassification & Accuracy & 91.69 & 94.36 & 92.41 & 91.15 & -0.54 & -3.21 & -1.26\\
ArXivHierarchicalClusteringP2P & V-measure & 62.19 & 61.17 & 62.14 & 60.72 & -1.46 & -0.45 & -1.42\\
ArXivHierarchicalClusteringS2S & V-measure & 60.22 & 58.76 & 59.99 & 58.78 & -1.44 & +0.02 & -1.22\\
ArguAna & nDCG@10 & 64.11 & 60.17 & 62.36 & 61.47 & -2.64 & +1.30 & -0.89\\
AskUbuntuDupQuestions & MAP & 60.93 & 60.40 & 60.92 & 60.86 & -0.07 & +0.46 & -0.06\\
BIOSSES & Spearman & 80.87 & 80.75 & 80.21 & 83.75 & +2.88 & +3.00 & +3.54\\
Banking77Classification & Accuracy & 92.15 & 92.70 & 92.62 & 92.35 & +0.20 & -0.36 & -0.28\\
BiorxivClusteringP2P.v2 & V-measure & 49.30 & 45.61 & 49.19 & 48.41 & -0.89 & +2.80 & -0.77\\
CQADupstackGamingRetrieval & nDCG@10 & 56.94 & 57.04 & 57.60 & 55.73 & -1.21 & -1.31 & -1.87\\
CQADupstackUnixRetrieval & nDCG@10 & 41.58 & 39.66 & 41.75 & 38.89 & -2.69 & -0.76 & -2.85\\
ClimateFEVERHardNegatives & nDCG@10 & 20.24 & 20.87 & 21.76 & 19.67 & -0.56 & -1.20 & -2.09\\
FEVERHardNegatives & nDCG@10 & 81.77 & 72.07 & 79.90 & 76.89 & -4.88 & +4.82 & -3.01\\
FiQA2018 & nDCG@10 & 31.87 & 34.14 & 34.14 & 33.78 & +1.91 & -0.36 & -0.36\\
HotpotQAHardNegatives & nDCG@10 & 78.24 & 73.09 & 77.45 & 73.43 & -4.81 & +0.34 & -4.02\\
ImdbClassification & Accuracy & 88.33 & 89.56 & 88.01 & 83.48 & -4.84 & -6.08 & -4.53\\
MTOPDomainClassification & Accuracy & 98.65 & 98.64 & 98.65 & 98.72 & +0.07 & +0.08 & +0.07\\
MassiveIntentClassification & Accuracy & 83.61 & 85.79 & 84.16 & 83.34 & -0.28 & -2.45 & -0.82\\
MassiveScenarioClassification & Accuracy & 88.38 & 88.81 & 88.61 & 86.97 & -1.41 & -1.84 & -1.64\\
MedrxivClusteringP2P.v2 & V-measure & 42.46 & 40.50 & 42.90 & 43.02 & +0.57 & +2.53 & +0.12\\
MedrxivClusteringS2S.v2 & V-measure & 39.22 & 39.06 & 39.43 & 40.06 & +0.83 & +0.99 & +0.63\\
MindSmallReranking & MAP & 31.57 & 30.76 & 32.25 & 31.96 & +0.39 & +1.21 & -0.29\\
SCIDOCS & nDCG@10 & 18.49 & 18.68 & 18.48 & 18.44 & -0.05 & -0.25 & -0.05\\
SICK-R & Spearman & 81.28 & 81.14 & 81.86 & 81.46 & +0.18 & +0.32 & -0.40\\
STS12 & Spearman & 73.80 & 78.19 & 73.19 & 73.08 & -0.72 & -5.11 & -0.11\\
STS13 & Spearman & 74.52 & 80.91 & 75.29 & 77.87 & +3.35 & -3.04 & +2.58\\
STS14 & Spearman & 70.54 & 82.77 & 73.13 & 77.12 & +6.58 & -5.64 & +3.99\\
STS15 & Spearman & 82.32 & 86.83 & 83.59 & 84.78 & +2.46 & -2.05 & +1.20\\
STS17 & Spearman & 87.86 & 88.14 & 89.05 & 89.39 & +1.53 & +1.24 & +0.34\\
STS22.v2 & Spearman & 64.08 & 65.71 & 64.86 & 64.62 & +0.53 & -1.09 & -0.24\\
STSBenchmark & Spearman & 81.98 & 86.77 & 83.75 & 84.47 & +2.49 & -2.31 & +0.72\\
SprintDuplicateQuestions & Max AP & 93.78 & 95.67 & 94.74 & 95.70 & +1.92 & +0.04 & +0.96\\
StackExchangeClustering.v2 & V-measure & 58.99 & 53.52 & 59.35 & 55.82 & -3.17 & +2.30 & -3.53\\
StackExchangeClusteringP2P.v2 & V-measure & 43.27 & 41.87 & 43.04 & 43.05 & -0.22 & +1.17 & +0.01\\
SummEvalSummarization.v2 & Spearman & 33.23 & 35.37 & 33.87 & 31.92 & -1.31 & -3.46 & -1.96\\
TRECCOVID & nDCG@10 & 64.29 & 57.15 & 64.69 & 64.12 & -0.17 & +6.97 & -0.58\\
Touche2020Retrieval.v3 & nDCG@10 & 41.25 & 52.58 & 46.81 & 51.07 & +9.82 & -1.51 & +4.26\\
ToxicConversationsClassification & Accuracy & 83.14 & 84.84 & 82.55 & 76.10 & -7.04 & -8.74 & -6.45\\
TweetSentimentExtractionClassification & Accuracy & 60.23 & 69.10 & 61.68 & 56.00 & -4.22 & -13.10 & -5.68\\
TwentyNewsgroupsClustering.v2 & V-measure & 46.40 & 54.59 & 48.37 & 45.99 & -0.41 & -8.60 & -2.38\\
TwitterSemEval2015 & Max AP & 65.99 & 69.04 & 66.60 & 65.48 & -0.51 & -3.57 & -1.13\\
TwitterURLCorpus & Max AP & 84.63 & 85.05 & 84.75 & 84.33 & -0.30 & -0.73 & -0.42\\
\hline\end{tabular}\par}
\clearpage
\par\medskip\noindent\textbf{4-hour checkpoints: LongEmbed}\par\smallskip
\par\medskip\noindent\textbf{512 tokens}\par\smallskip
{\centering\scriptsize\setlength{\tabcolsep}{4pt}\renewcommand{\arraystretch}{1.06}
\begin{tabular}{@{}llrrrrrrr@{}}\hline
 & & \multicolumn{4}{c}{Held-out score} & \multicolumn{3}{c}{Swarm minus comparator}\\
Dataset or setting & Metric & Original & Single & 4 indep. & Swarm & Original & Single & 4 indep.\\\hline
NarrativeQA (native) & nDCG@10 & 23.61 & 29.06 & 24.15 & 25.27 & +1.67 & -3.79 & +1.12\\
Needle (native) & nDCG@1 & 26.50 & 33.75 & 30.50 & 31.00 & +4.50 & -2.75 & +0.50\\
Passkey (native) & nDCG@1 & 36.75 & 38.50 & 36.75 & 37.00 & +0.25 & -1.50 & +0.25\\
QMSum (native) & nDCG@10 & 25.96 & 25.74 & 26.66 & 25.38 & -0.58 & -0.36 & -1.28\\
SummScreenFD (native) & nDCG@10 & 77.96 & 84.69 & 78.19 & 75.88 & -2.08 & -8.81 & -2.31\\
WikimQA (native) & nDCG@10 & 57.62 & 56.63 & 58.82 & 57.41 & -0.21 & +0.78 & -1.41\\
NarrativeQA (chunked) & nDCG@10 & 23.51 & 28.99 & 24.10 & 25.07 & +1.56 & -3.92 & +0.97\\
Needle (chunked) & nDCG@1 & 26.75 & 33.75 & 30.25 & 31.00 & +4.25 & -2.75 & +0.75\\
Passkey (chunked) & nDCG@1 & 36.75 & 38.50 & 36.75 & 37.00 & +0.25 & -1.50 & +0.25\\
QMSum (chunked) & nDCG@10 & 25.93 & 25.79 & 26.77 & 25.34 & -0.59 & -0.45 & -1.42\\
SummScreenFD (chunked) & nDCG@10 & 77.44 & 84.40 & 78.11 & 76.02 & -1.42 & -8.38 & -2.09\\
WikimQA (chunked) & nDCG@10 & 58.03 & 56.94 & 58.83 & 57.63 & -0.40 & +0.69 & -1.21\\
\hline\end{tabular}\par}
\par\medskip\noindent\textbf{2,048 tokens}\par\smallskip
{\centering\scriptsize\setlength{\tabcolsep}{4pt}\renewcommand{\arraystretch}{1.06}
\begin{tabular}{@{}llrrrrrrr@{}}\hline
 & & \multicolumn{4}{c}{Held-out score} & \multicolumn{3}{c}{Swarm minus comparator}\\
Dataset or setting & Metric & Original & Single & 4 indep. & Swarm & Original & Single & 4 indep.\\\hline
NarrativeQA (native) & nDCG@10 & 26.00 & 33.40 & 27.68 & 27.27 & +1.26 & -6.13 & -0.41\\
Needle (native) & nDCG@1 & 44.50 & 54.00 & 49.50 & 50.00 & +5.50 & -4.00 & +0.50\\
Passkey (native) & nDCG@1 & 50.00 & 62.25 & 52.25 & 51.75 & +1.75 & -10.50 & -0.50\\
QMSum (native) & nDCG@10 & 36.97 & 36.64 & 37.77 & 35.45 & -1.52 & -1.19 & -2.32\\
SummScreenFD (native) & nDCG@10 & 93.38 & 95.54 & 93.50 & 92.43 & -0.95 & -3.11 & -1.07\\
WikimQA (native) & nDCG@10 & 74.56 & 72.50 & 75.68 & 73.25 & -1.32 & +0.74 & -2.44\\
NarrativeQA (chunked) & nDCG@10 & 23.01 & 27.10 & 23.70 & 24.15 & +1.14 & -2.95 & +0.45\\
Needle (chunked) & nDCG@1 & 43.75 & 54.50 & 48.75 & 51.00 & +7.25 & -3.50 & +2.25\\
Passkey (chunked) & nDCG@1 & 37.25 & 52.50 & 40.75 & 43.00 & +5.75 & -9.50 & +2.25\\
QMSum (chunked) & nDCG@10 & 36.05 & 36.02 & 36.60 & 35.19 & -0.85 & -0.83 & -1.41\\
SummScreenFD (chunked) & nDCG@10 & 94.35 & 95.86 & 94.13 & 93.57 & -0.79 & -2.29 & -0.56\\
WikimQA (chunked) & nDCG@10 & 66.67 & 68.81 & 68.53 & 68.78 & +2.11 & -0.03 & +0.24\\
\hline\end{tabular}\par}
\par\medskip\noindent\textbf{8,192 tokens}\par\smallskip
{\centering\scriptsize\setlength{\tabcolsep}{4pt}\renewcommand{\arraystretch}{1.06}
\begin{tabular}{@{}llrrrrrrr@{}}\hline
 & & \multicolumn{4}{c}{Held-out score} & \multicolumn{3}{c}{Swarm minus comparator}\\
Dataset or setting & Metric & Original & Single & 4 indep. & Swarm & Original & Single & 4 indep.\\\hline
NarrativeQA (native) & nDCG@10 & 53.65 & 57.47 & 54.70 & 51.52 & -2.12 & -5.95 & -3.17\\
Needle (native) & nDCG@1 & 58.75 & 76.00 & 65.25 & 67.75 & +9.00 & -8.25 & +2.50\\
Passkey (native) & nDCG@1 & 71.25 & 84.50 & 74.25 & 76.00 & +4.75 & -8.50 & +1.75\\
QMSum (native) & nDCG@10 & 51.12 & 49.01 & 51.12 & 49.90 & -1.22 & +0.90 & -1.21\\
SummScreenFD (native) & nDCG@10 & 97.64 & 97.73 & 97.52 & 97.71 & +0.07 & -0.02 & +0.19\\
WikimQA (native) & nDCG@10 & 89.22 & 88.00 & 90.18 & 88.47 & -0.74 & +0.48 & -1.70\\
NarrativeQA (chunked) & nDCG@10 & 48.32 & 54.22 & 49.50 & 47.83 & -0.48 & -6.39 & -1.66\\
Needle (chunked) & nDCG@1 & 48.75 & 74.00 & 57.50 & 63.50 & +14.75 & -10.50 & +6.00\\
Passkey (chunked) & nDCG@1 & 35.25 & 57.00 & 38.00 & 39.75 & +4.50 & -17.25 & +1.75\\
QMSum (chunked) & nDCG@10 & 45.79 & 46.05 & 46.53 & 45.36 & -0.43 & -0.69 & -1.17\\
SummScreenFD (chunked) & nDCG@10 & 97.76 & 98.21 & 97.90 & 97.39 & -0.37 & -0.82 & -0.51\\
WikimQA (chunked) & nDCG@10 & 79.23 & 81.84 & 80.93 & 79.67 & +0.44 & -2.17 & -1.25\\
\hline\end{tabular}\par}
\clearpage
\par\medskip\noindent\textbf{8-hour checkpoints: KG, Honda, and Disney}\par\smallskip
{\centering\scriptsize\setlength{\tabcolsep}{4pt}\renewcommand{\arraystretch}{1.06}
\begin{tabular}{@{}llrrrrrrr@{}}\hline
 & & \multicolumn{4}{c}{Held-out score} & \multicolumn{3}{c}{Swarm minus comparator}\\
Dataset or setting & Metric & Original & Single & 4 indep. & Swarm & Original & Single & 4 indep.\\\hline
BRINK family, complete & Answer F1 & 1.82 & 9.47 & 4.60 & 7.67 & +5.85 & -1.81 & +3.06\\
BRINK family, incomplete & Answer F1 & 39.56 & 40.85 & 40.47 & 42.11 & +2.54 & +1.26 & +1.64\\
BRINK fb15k237, complete & Answer F1 & 48.29 & 56.19 & 50.10 & 51.87 & +3.59 & -4.32 & +1.77\\
BRINK fb15k237, incomplete & Answer F1 & 35.18 & 46.39 & 35.15 & 40.01 & +4.83 & -6.38 & +4.86\\
BRINK wikidata5m, complete & Answer F1 & 23.80 & 32.87 & 31.92 & 45.21 & +21.41 & +12.34 & +13.28\\
BRINK wikidata5m, incomplete & Answer F1 & 15.24 & 20.85 & 26.96 & 17.79 & +2.55 & -3.06 & -9.17\\
CypherBench & Exec. acc. & 0.77 & 10.59 & 7.59 & 0.00 & -0.77 & -10.59 & -7.59\\
GrailQA & Answer F1 & 0.00 & 0.62 & 0.00 & 0.00 & 0.00 & -0.62 & 0.00\\
Mind the Query, automated & Ref. agreement & 55.86 & 56.28 & 58.93 & 57.14 & +1.28 & +0.86 & -1.79\\
Mind the Query, manual & Ref. agreement & 47.18 & 44.23 & 48.93 & 48.34 & +1.17 & +4.11 & -0.58\\
Neo4j Text2Cypher & Strict query EM & 5.81 & 53.38 & 52.92 & 47.26 & +41.45 & -6.12 & -5.66\\
Text2GraphQuery & Exec. acc. & 6.10 & 6.03 & 5.80 & 4.57 & -1.53 & -1.45 & -1.23\\
\hline\end{tabular}\par}
\smallskip\noindent\small KG averages the twelve splits within six benchmark families, with equal weight per family. Execution scores use resolved cases, and coverage can vary by checkpoint.
\par\medskip\noindent\textbf{Embedding retrieval}\par\smallskip
{\centering\scriptsize\setlength{\tabcolsep}{4pt}\renewcommand{\arraystretch}{1.06}
\begin{tabular}{@{}llrrrrrrr@{}}\hline
 & & \multicolumn{4}{c}{Held-out score} & \multicolumn{3}{c}{Swarm minus comparator}\\
Dataset or setting & Metric & Original & Single & 4 indep. & Swarm & Original & Single & 4 indep.\\\hline
Honda & MRR & 68.76 & 68.86 & 69.16 & 67.37 & -1.39 & -1.49 & -1.79\\
Honda & Recall@10 & 90.91 & 90.48 & 91.15 & 90.29 & -0.61 & -0.18 & -0.86\\
Disney & MRR & 88.05 & 82.77 & 88.86 & 82.81 & -5.23 & +0.04 & -6.04\\
Disney & Hit@1 & 82.39 & 76.06 & 83.10 & 75.35 & -7.04 & -0.70 & -7.75\\
Disney & Recall@10 & 39.69 & 40.96 & 40.46 & 39.53 & -0.16 & -1.43 & -0.93\\
\hline\end{tabular}\par}
\smallskip\noindent Honda uses synthetic queries. Disney uses supporting documents as proxy relevance labels.
\clearpage
\par\medskip\noindent\textbf{8-hour checkpoints: MTEB41}\par\smallskip
{\centering\scriptsize\setlength{\tabcolsep}{4pt}\renewcommand{\arraystretch}{1.06}
\begin{tabular}{@{}llrrrrrrr@{}}\hline
 & & \multicolumn{4}{c}{Held-out score} & \multicolumn{3}{c}{Swarm minus comparator}\\
Dataset or setting & Metric & Original & Single & 4 indep. & Swarm & Original & Single & 4 indep.\\\hline
AmazonCounterfactualClassification & Accuracy & 91.69 & 94.26 & 92.43 & 91.31 & -0.38 & -2.95 & -1.12\\
ArXivHierarchicalClusteringP2P & V-measure & 62.19 & 60.01 & 62.13 & 61.19 & -0.99 & +1.19 & -0.94\\
ArXivHierarchicalClusteringS2S & V-measure & 60.22 & 58.86 & 59.99 & 56.67 & -3.55 & -2.19 & -3.32\\
ArguAna & nDCG@10 & 64.11 & 61.36 & 62.41 & 60.82 & -3.29 & -0.54 & -1.58\\
AskUbuntuDupQuestions & MAP & 60.93 & 61.76 & 60.53 & 60.43 & -0.51 & -1.34 & -0.11\\
BIOSSES & Spearman & 80.87 & 79.88 & 80.21 & 83.35 & +2.48 & +3.47 & +3.15\\
Banking77Classification & Accuracy & 92.15 & 92.48 & 92.62 & 92.33 & +0.18 & -0.16 & -0.29\\
BiorxivClusteringP2P.v2 & V-measure & 49.30 & 46.00 & 49.05 & 48.30 & -1.01 & +2.30 & -0.76\\
CQADupstackGamingRetrieval & nDCG@10 & 56.94 & 56.61 & 57.56 & 54.92 & -2.02 & -1.68 & -2.64\\
CQADupstackUnixRetrieval & nDCG@10 & 41.58 & 39.68 & 41.43 & 38.48 & -3.10 & -1.20 & -2.95\\
ClimateFEVERHardNegatives & nDCG@10 & 20.24 & 20.00 & 21.77 & 20.18 & -0.06 & +0.18 & -1.59\\
FEVERHardNegatives & nDCG@10 & 81.77 & 70.15 & 80.12 & 75.40 & -6.37 & +5.25 & -4.72\\
FiQA2018 & nDCG@10 & 31.87 & 33.65 & 33.97 & 32.62 & +0.75 & -1.03 & -1.35\\
HotpotQAHardNegatives & nDCG@10 & 78.24 & 72.19 & 77.17 & 72.70 & -5.54 & +0.51 & -4.47\\
ImdbClassification & Accuracy & 88.33 & 88.42 & 88.00 & 83.20 & -5.13 & -5.23 & -4.81\\
MTOPDomainClassification & Accuracy & 98.65 & 98.59 & 98.67 & 98.71 & +0.06 & +0.12 & +0.04\\
MassiveIntentClassification & Accuracy & 83.61 & 85.53 & 84.15 & 83.33 & -0.29 & -2.21 & -0.82\\
MassiveScenarioClassification & Accuracy & 88.38 & 88.69 & 88.60 & 87.00 & -1.37 & -1.69 & -1.60\\
MedrxivClusteringP2P.v2 & V-measure & 42.46 & 40.63 & 42.64 & 42.13 & -0.32 & +1.50 & -0.50\\
MedrxivClusteringS2S.v2 & V-measure & 39.22 & 37.88 & 39.21 & 40.12 & +0.89 & +2.24 & +0.90\\
MindSmallReranking & MAP & 31.57 & 31.74 & 32.23 & 32.17 & +0.59 & +0.43 & -0.06\\
SCIDOCS & nDCG@10 & 18.49 & 18.55 & 18.48 & 18.32 & -0.17 & -0.23 & -0.16\\
SICK-R & Spearman & 81.28 & 80.96 & 81.86 & 81.41 & +0.13 & +0.45 & -0.46\\
STS12 & Spearman & 73.80 & 78.41 & 73.19 & 72.98 & -0.82 & -5.43 & -0.21\\
STS13 & Spearman & 74.52 & 80.07 & 75.31 & 78.03 & +3.51 & -2.03 & +2.72\\
STS14 & Spearman & 70.54 & 82.25 & 73.13 & 77.14 & +6.60 & -5.10 & +4.02\\
STS15 & Spearman & 82.32 & 86.31 & 83.58 & 84.90 & +2.58 & -1.40 & +1.33\\
STS17 & Spearman & 87.86 & 87.85 & 89.05 & 89.31 & +1.45 & +1.45 & +0.26\\
STS22.v2 & Spearman & 64.08 & 65.80 & 64.85 & 64.53 & +0.45 & -1.27 & -0.32\\
STSBenchmark & Spearman & 81.98 & 86.74 & 83.76 & 84.48 & +2.49 & -2.27 & +0.72\\
SprintDuplicateQuestions & Max AP & 93.78 & 95.31 & 94.75 & 96.10 & +2.32 & +0.79 & +1.36\\
StackExchangeClustering.v2 & V-measure & 58.99 & 53.89 & 59.01 & 55.37 & -3.62 & +1.48 & -3.64\\
StackExchangeClusteringP2P.v2 & V-measure & 43.27 & 41.02 & 43.11 & 42.68 & -0.59 & +1.66 & -0.43\\
SummEvalSummarization.v2 & Spearman & 33.23 & 34.22 & 33.84 & 31.96 & -1.26 & -2.25 & -1.88\\
TRECCOVID & nDCG@10 & 64.29 & 56.76 & 66.27 & 60.95 & -3.33 & +4.20 & -5.32\\
Touche2020Retrieval.v3 & nDCG@10 & 41.25 & 53.27 & 47.36 & 48.88 & +7.63 & -4.40 & +1.52\\
ToxicConversationsClassification & Accuracy & 83.14 & 84.74 & 82.55 & 76.91 & -6.23 & -7.82 & -5.63\\
TweetSentimentExtractionClassification & Accuracy & 60.23 & 68.05 & 61.66 & 55.69 & -4.54 & -12.36 & -5.97\\
TwentyNewsgroupsClustering.v2 & V-measure & 46.40 & 54.69 & 48.14 & 46.09 & -0.32 & -8.60 & -2.06\\
TwitterSemEval2015 & Max AP & 65.99 & 67.97 & 66.60 & 64.76 & -1.23 & -3.21 & -1.84\\
TwitterURLCorpus & Max AP & 84.63 & 84.82 & 84.74 & 84.28 & -0.35 & -0.54 & -0.47\\
\hline\end{tabular}\par}
\clearpage
\par\medskip\noindent\textbf{8-hour checkpoints: LongEmbed}\par\smallskip
\par\medskip\noindent\textbf{512 tokens}\par\smallskip
{\centering\scriptsize\setlength{\tabcolsep}{4pt}\renewcommand{\arraystretch}{1.06}
\begin{tabular}{@{}llrrrrrrr@{}}\hline
 & & \multicolumn{4}{c}{Held-out score} & \multicolumn{3}{c}{Swarm minus comparator}\\
Dataset or setting & Metric & Original & Single & 4 indep. & Swarm & Original & Single & 4 indep.\\\hline
NarrativeQA (native) & nDCG@10 & 23.61 & 28.78 & 24.56 & 25.87 & +2.26 & -2.91 & +1.31\\
Needle (native) & nDCG@1 & 26.50 & 33.50 & 31.00 & 30.75 & +4.25 & -2.75 & -0.25\\
Passkey (native) & nDCG@1 & 36.75 & 38.50 & 38.25 & 37.00 & +0.25 & -1.50 & -1.25\\
QMSum (native) & nDCG@10 & 25.96 & 25.83 & 26.84 & 25.23 & -0.74 & -0.61 & -1.62\\
SummScreenFD (native) & nDCG@10 & 77.96 & 84.49 & 78.54 & 76.28 & -1.68 & -8.21 & -2.26\\
WikimQA (native) & nDCG@10 & 57.62 & 56.69 & 59.00 & 57.38 & -0.24 & +0.69 & -1.62\\
NarrativeQA (chunked) & nDCG@10 & 23.51 & 28.71 & 24.49 & 25.73 & +2.23 & -2.97 & +1.25\\
Needle (chunked) & nDCG@1 & 26.75 & 34.00 & 31.00 & 30.75 & +4.00 & -3.25 & -0.25\\
Passkey (chunked) & nDCG@1 & 36.75 & 38.50 & 38.25 & 37.00 & +0.25 & -1.50 & -1.25\\
QMSum (chunked) & nDCG@10 & 25.93 & 25.83 & 26.91 & 25.46 & -0.47 & -0.37 & -1.44\\
SummScreenFD (chunked) & nDCG@10 & 77.44 & 84.51 & 78.22 & 76.32 & -1.11 & -8.19 & -1.90\\
WikimQA (chunked) & nDCG@10 & 58.03 & 56.74 & 59.63 & 57.36 & -0.66 & +0.62 & -2.27\\
\hline\end{tabular}\par}
\par\medskip\noindent\textbf{2,048 tokens}\par\smallskip
{\centering\scriptsize\setlength{\tabcolsep}{4pt}\renewcommand{\arraystretch}{1.06}
\begin{tabular}{@{}llrrrrrrr@{}}\hline
 & & \multicolumn{4}{c}{Held-out score} & \multicolumn{3}{c}{Swarm minus comparator}\\
Dataset or setting & Metric & Original & Single & 4 indep. & Swarm & Original & Single & 4 indep.\\\hline
NarrativeQA (native) & nDCG@10 & 26.00 & 32.64 & 27.83 & 28.21 & +2.21 & -4.43 & +0.38\\
Needle (native) & nDCG@1 & 44.50 & 54.00 & 51.00 & 50.25 & +5.75 & -3.75 & -0.75\\
Passkey (native) & nDCG@1 & 50.00 & 62.25 & 56.75 & 53.00 & +3.00 & -9.25 & -3.75\\
QMSum (native) & nDCG@10 & 36.97 & 36.66 & 37.93 & 35.63 & -1.34 & -1.03 & -2.30\\
SummScreenFD (native) & nDCG@10 & 93.38 & 95.20 & 93.44 & 91.83 & -1.55 & -3.36 & -1.61\\
WikimQA (native) & nDCG@10 & 74.56 & 72.88 & 74.83 & 73.53 & -1.03 & +0.64 & -1.30\\
NarrativeQA (chunked) & nDCG@10 & 23.01 & 27.02 & 23.76 & 24.41 & +1.40 & -2.61 & +0.65\\
Needle (chunked) & nDCG@1 & 43.75 & 54.75 & 51.00 & 50.25 & +6.50 & -4.50 & -0.75\\
Passkey (chunked) & nDCG@1 & 37.25 & 51.50 & 42.00 & 44.75 & +7.50 & -6.75 & +2.75\\
QMSum (chunked) & nDCG@10 & 36.05 & 35.75 & 36.75 & 35.22 & -0.83 & -0.53 & -1.53\\
SummScreenFD (chunked) & nDCG@10 & 94.35 & 95.77 & 94.10 & 93.41 & -0.94 & -2.36 & -0.69\\
WikimQA (chunked) & nDCG@10 & 66.67 & 69.31 & 69.21 & 68.57 & +1.90 & -0.74 & -0.64\\
\hline\end{tabular}\par}
\par\medskip\noindent\textbf{8,192 tokens}\par\smallskip
{\centering\scriptsize\setlength{\tabcolsep}{4pt}\renewcommand{\arraystretch}{1.06}
\begin{tabular}{@{}llrrrrrrr@{}}\hline
 & & \multicolumn{4}{c}{Held-out score} & \multicolumn{3}{c}{Swarm minus comparator}\\
Dataset or setting & Metric & Original & Single & 4 indep. & Swarm & Original & Single & 4 indep.\\\hline
NarrativeQA (native) & nDCG@10 & 53.65 & 56.73 & 55.32 & 52.91 & -0.74 & -3.82 & -2.41\\
Needle (native) & nDCG@1 & 58.75 & 76.00 & 66.75 & 67.75 & +9.00 & -8.25 & +1.00\\
Passkey (native) & nDCG@1 & 71.25 & 83.75 & 79.75 & 77.00 & +5.75 & -6.75 & -2.75\\
QMSum (native) & nDCG@10 & 51.12 & 49.03 & 50.67 & 49.78 & -1.34 & +0.75 & -0.89\\
SummScreenFD (native) & nDCG@10 & 97.64 & 97.66 & 97.36 & 97.77 & +0.13 & +0.11 & +0.41\\
WikimQA (native) & nDCG@10 & 89.22 & 87.88 & 90.03 & 88.48 & -0.74 & +0.59 & -1.55\\
NarrativeQA (chunked) & nDCG@10 & 48.32 & 53.78 & 49.87 & 48.38 & +0.06 & -5.40 & -1.49\\
Needle (chunked) & nDCG@1 & 48.75 & 73.50 & 63.00 & 62.50 & +13.75 & -11.00 & -0.50\\
Passkey (chunked) & nDCG@1 & 35.25 & 51.00 & 39.75 & 41.75 & +6.50 & -9.25 & +2.00\\
QMSum (chunked) & nDCG@10 & 45.79 & 45.15 & 46.10 & 45.53 & -0.26 & +0.38 & -0.57\\
SummScreenFD (chunked) & nDCG@10 & 97.76 & 98.13 & 97.74 & 97.06 & -0.70 & -1.07 & -0.68\\
WikimQA (chunked) & nDCG@10 & 79.23 & 82.26 & 80.75 & 80.60 & +1.37 & -1.66 & -0.16\\
\hline\end{tabular}\par}
\clearpage
\par\medskip\noindent\textbf{12-hour checkpoints: KG, Honda, and Disney}\par\smallskip
{\centering\scriptsize\setlength{\tabcolsep}{4pt}\renewcommand{\arraystretch}{1.06}
\begin{tabular}{@{}llrrrrrrr@{}}\hline
 & & \multicolumn{4}{c}{Held-out score} & \multicolumn{3}{c}{Swarm minus comparator}\\
Dataset or setting & Metric & Original & Single & 4 indep. & Swarm & Original & Single & 4 indep.\\\hline
BRINK family, complete & Answer F1 & 1.82 & 9.75 & 8.99 & 7.67 & +5.85 & -2.09 & -1.32\\
BRINK family, incomplete & Answer F1 & 39.56 & 40.78 & 40.99 & 42.11 & +2.54 & +1.33 & +1.12\\
BRINK fb15k237, complete & Answer F1 & 48.29 & 56.13 & 54.77 & 51.87 & +3.59 & -4.26 & -2.90\\
BRINK fb15k237, incomplete & Answer F1 & 35.18 & 46.52 & 43.26 & 40.01 & +4.83 & -6.52 & -3.25\\
BRINK wikidata5m, complete & Answer F1 & 23.80 & 33.14 & 31.68 & 45.21 & +21.41 & +12.07 & +13.53\\
BRINK wikidata5m, incomplete & Answer F1 & 15.24 & 20.95 & 21.57 & 17.79 & +2.55 & -3.16 & -3.78\\
CypherBench & Exec. acc. & 0.77 & 10.33 & 0.04 & 0.00 & -0.77 & -10.33 & -0.04\\
GrailQA & Answer F1 & 0.00 & 0.64 & 0.00 & 0.00 & 0.00 & -0.64 & 0.00\\
Mind the Query, automated & Ref. agreement & 55.86 & 55.85 & 56.80 & 57.14 & +1.28 & +1.29 & +0.34\\
Mind the Query, manual & Ref. agreement & 47.18 & 43.44 & 44.17 & 48.34 & +1.17 & +4.91 & +4.17\\
Neo4j Text2Cypher & Strict query EM & 5.81 & 53.94 & 0.06 & 47.26 & +41.45 & -6.67 & +47.20\\
Text2GraphQuery & Exec. acc. & 6.10 & 5.92 & 4.74 & 4.57 & -1.53 & -1.35 & -0.17\\
\hline\end{tabular}\par}
\smallskip\noindent\small KG averages the twelve splits within six benchmark families, with equal weight per family. Execution scores use resolved cases, and coverage can vary by checkpoint.
\par\medskip\noindent\textbf{Embedding retrieval}\par\smallskip
{\centering\scriptsize\setlength{\tabcolsep}{4pt}\renewcommand{\arraystretch}{1.06}
\begin{tabular}{@{}llrrrrrrr@{}}\hline
 & & \multicolumn{4}{c}{Held-out score} & \multicolumn{3}{c}{Swarm minus comparator}\\
Dataset or setting & Metric & Original & Single & 4 indep. & Swarm & Original & Single & 4 indep.\\\hline
Honda & MRR & 68.76 & 70.31 & 69.16 & 67.43 & -1.33 & -2.87 & -1.73\\
Honda & Recall@10 & 90.91 & 91.46 & 91.15 & 90.29 & -0.61 & -1.17 & -0.86\\
Disney & MRR & 88.05 & 83.75 & 88.86 & 83.47 & -4.58 & -0.28 & -5.39\\
Disney & Hit@1 & 82.39 & 76.06 & 83.10 & 75.35 & -7.04 & -0.70 & -7.75\\
Disney & Recall@10 & 39.69 & 41.47 & 40.46 & 39.66 & -0.03 & -1.80 & -0.80\\
\hline\end{tabular}\par}
\smallskip\noindent Honda uses synthetic queries. Disney uses supporting documents as proxy relevance labels.
\clearpage
\par\medskip\noindent\textbf{12-hour checkpoints: MTEB41}\par\smallskip
{\centering\scriptsize\setlength{\tabcolsep}{4pt}\renewcommand{\arraystretch}{1.06}
\begin{tabular}{@{}llrrrrrrr@{}}\hline
 & & \multicolumn{4}{c}{Held-out score} & \multicolumn{3}{c}{Swarm minus comparator}\\
Dataset or setting & Metric & Original & Single & 4 indep. & Swarm & Original & Single & 4 indep.\\\hline
AmazonCounterfactualClassification & Accuracy & 91.69 & 93.74 & 92.43 & 91.28 & -0.41 & -2.46 & -1.14\\
ArXivHierarchicalClusteringP2P & V-measure & 62.19 & 60.62 & 62.01 & 60.96 & -1.22 & +0.34 & -1.05\\
ArXivHierarchicalClusteringS2S & V-measure & 60.22 & 58.03 & 59.99 & 58.13 & -2.09 & +0.10 & -1.86\\
ArguAna & nDCG@10 & 64.11 & 60.87 & 62.26 & 60.77 & -3.35 & -0.10 & -1.49\\
AskUbuntuDupQuestions & MAP & 60.93 & 61.51 & 60.32 & 60.44 & -0.49 & -1.06 & +0.12\\
BIOSSES & Spearman & 80.87 & 78.59 & 80.21 & 83.22 & +2.35 & +4.63 & +3.01\\
Banking77Classification & Accuracy & 92.15 & 92.45 & 92.62 & 92.35 & +0.20 & -0.10 & -0.27\\
BiorxivClusteringP2P.v2 & V-measure & 49.30 & 45.91 & 49.15 & 48.25 & -1.05 & +2.34 & -0.90\\
CQADupstackGamingRetrieval & nDCG@10 & 56.94 & 56.81 & 57.46 & 54.95 & -1.99 & -1.85 & -2.51\\
CQADupstackUnixRetrieval & nDCG@10 & 41.58 & 39.49 & 41.23 & 38.52 & -3.06 & -0.97 & -2.71\\
ClimateFEVERHardNegatives & nDCG@10 & 20.24 & 18.74 & 21.69 & 20.21 & -0.03 & +1.47 & -1.48\\
FEVERHardNegatives & nDCG@10 & 81.77 & 68.86 & 80.42 & 75.45 & -6.32 & +6.58 & -4.97\\
FiQA2018 & nDCG@10 & 31.87 & 33.99 & 34.09 & 32.70 & +0.83 & -1.28 & -1.39\\
HotpotQAHardNegatives & nDCG@10 & 78.24 & 72.30 & 77.14 & 72.68 & -5.56 & +0.38 & -4.45\\
ImdbClassification & Accuracy & 88.33 & 87.83 & 88.00 & 83.20 & -5.13 & -4.63 & -4.80\\
MTOPDomainClassification & Accuracy & 98.65 & 98.50 & 98.67 & 98.71 & +0.06 & +0.21 & +0.04\\
MassiveIntentClassification & Accuracy & 83.61 & 85.31 & 84.15 & 83.33 & -0.29 & -1.98 & -0.82\\
MassiveScenarioClassification & Accuracy & 88.38 & 88.44 & 88.60 & 87.01 & -1.37 & -1.43 & -1.59\\
MedrxivClusteringP2P.v2 & V-measure & 42.46 & 40.55 & 42.94 & 42.80 & +0.35 & +2.26 & -0.14\\
MedrxivClusteringS2S.v2 & V-measure & 39.22 & 38.07 & 39.92 & 40.26 & +1.04 & +2.20 & +0.34\\
MindSmallReranking & MAP & 31.57 & 31.65 & 32.23 & 32.16 & +0.59 & +0.51 & -0.07\\
SCIDOCS & nDCG@10 & 18.49 & 18.27 & 18.71 & 18.27 & -0.22 & 0.00 & -0.44\\
SICK-R & Spearman & 81.28 & 80.52 & 81.86 & 81.41 & +0.13 & +0.89 & -0.46\\
STS12 & Spearman & 73.80 & 77.76 & 73.19 & 72.98 & -0.82 & -4.78 & -0.21\\
STS13 & Spearman & 74.52 & 79.23 & 75.31 & 78.03 & +3.51 & -1.21 & +2.71\\
STS14 & Spearman & 70.54 & 81.90 & 73.13 & 77.16 & +6.62 & -4.74 & +4.03\\
STS15 & Spearman & 82.32 & 86.41 & 83.58 & 84.91 & +2.59 & -1.50 & +1.33\\
STS17 & Spearman & 87.86 & 87.41 & 89.05 & 89.28 & +1.42 & +1.86 & +0.23\\
STS22.v2 & Spearman & 64.08 & 65.52 & 64.85 & 64.57 & +0.49 & -0.95 & -0.28\\
STSBenchmark & Spearman & 81.98 & 86.33 & 83.76 & 84.47 & +2.49 & -1.86 & +0.71\\
SprintDuplicateQuestions & Max AP & 93.78 & 95.18 & 94.75 & 96.12 & +2.33 & +0.94 & +1.37\\
StackExchangeClustering.v2 & V-measure & 58.99 & 53.93 & 59.45 & 55.04 & -3.96 & +1.11 & -4.42\\
StackExchangeClusteringP2P.v2 & V-measure & 43.27 & 41.00 & 43.07 & 43.13 & -0.14 & +2.12 & +0.05\\
SummEvalSummarization.v2 & Spearman & 33.23 & 35.96 & 33.84 & 31.73 & -1.49 & -4.23 & -2.11\\
TRECCOVID & nDCG@10 & 64.29 & 57.32 & 67.02 & 61.01 & -3.27 & +3.70 & -6.00\\
Touche2020Retrieval.v3 & nDCG@10 & 41.25 & 51.82 & 47.84 & 48.85 & +7.60 & -2.97 & +1.02\\
ToxicConversationsClassification & Accuracy & 83.14 & 82.77 & 82.55 & 76.91 & -6.24 & -5.86 & -5.64\\
TweetSentimentExtractionClassification & Accuracy & 60.23 & 66.95 & 61.66 & 55.64 & -4.59 & -11.31 & -6.02\\
TwentyNewsgroupsClustering.v2 & V-measure & 46.40 & 53.79 & 48.14 & 46.60 & +0.19 & -7.19 & -1.55\\
TwitterSemEval2015 & Max AP & 65.99 & 67.45 & 66.60 & 64.71 & -1.28 & -2.74 & -1.89\\
TwitterURLCorpus & Max AP & 84.63 & 84.82 & 84.75 & 84.28 & -0.35 & -0.54 & -0.47\\
\hline\end{tabular}\par}
\clearpage
\par\medskip\noindent\textbf{12-hour checkpoints: LongEmbed}\par\smallskip
\par\medskip\noindent\textbf{512 tokens}\par\smallskip
{\centering\scriptsize\setlength{\tabcolsep}{4pt}\renewcommand{\arraystretch}{1.06}
\begin{tabular}{@{}llrrrrrrr@{}}\hline
 & & \multicolumn{4}{c}{Held-out score} & \multicolumn{3}{c}{Swarm minus comparator}\\
Dataset or setting & Metric & Original & Single & 4 indep. & Swarm & Original & Single & 4 indep.\\\hline
NarrativeQA (native) & nDCG@10 & 23.61 & 28.26 & 24.59 & 25.85 & +2.24 & -2.41 & +1.26\\
Needle (native) & nDCG@1 & 26.50 & 34.00 & 31.00 & 30.75 & +4.25 & -3.25 & -0.25\\
Passkey (native) & nDCG@1 & 36.75 & 38.50 & 38.25 & 37.00 & +0.25 & -1.50 & -1.25\\
QMSum (native) & nDCG@10 & 25.96 & 25.41 & 26.96 & 25.21 & -0.75 & -0.20 & -1.75\\
SummScreenFD (native) & nDCG@10 & 77.96 & 84.32 & 78.65 & 76.22 & -1.74 & -8.10 & -2.43\\
WikimQA (native) & nDCG@10 & 57.62 & 55.69 & 59.25 & 57.38 & -0.24 & +1.69 & -1.87\\
NarrativeQA (chunked) & nDCG@10 & 23.51 & 28.20 & 24.56 & 25.72 & +2.21 & -2.48 & +1.16\\
Needle (chunked) & nDCG@1 & 26.75 & 34.00 & 31.00 & 30.75 & +4.00 & -3.25 & -0.25\\
Passkey (chunked) & nDCG@1 & 36.75 & 38.50 & 38.50 & 37.00 & +0.25 & -1.50 & -1.50\\
QMSum (chunked) & nDCG@10 & 25.93 & 25.48 & 27.07 & 25.47 & -0.46 & -0.01 & -1.60\\
SummScreenFD (chunked) & nDCG@10 & 77.44 & 84.07 & 78.57 & 76.10 & -1.34 & -7.97 & -2.47\\
WikimQA (chunked) & nDCG@10 & 58.03 & 55.83 & 59.53 & 57.34 & -0.69 & +1.51 & -2.19\\
\hline\end{tabular}\par}
\par\medskip\noindent\textbf{2,048 tokens}\par\smallskip
{\centering\scriptsize\setlength{\tabcolsep}{4pt}\renewcommand{\arraystretch}{1.06}
\begin{tabular}{@{}llrrrrrrr@{}}\hline
 & & \multicolumn{4}{c}{Held-out score} & \multicolumn{3}{c}{Swarm minus comparator}\\
Dataset or setting & Metric & Original & Single & 4 indep. & Swarm & Original & Single & 4 indep.\\\hline
NarrativeQA (native) & nDCG@10 & 26.00 & 31.68 & 27.99 & 28.23 & +2.22 & -3.46 & +0.23\\
Needle (native) & nDCG@1 & 44.50 & 54.25 & 51.00 & 50.25 & +5.75 & -4.00 & -0.75\\
Passkey (native) & nDCG@1 & 50.00 & 62.25 & 57.50 & 53.50 & +3.50 & -8.75 & -4.00\\
QMSum (native) & nDCG@10 & 36.97 & 36.35 & 37.95 & 35.58 & -1.39 & -0.77 & -2.37\\
SummScreenFD (native) & nDCG@10 & 93.38 & 95.10 & 93.76 & 91.97 & -1.41 & -3.13 & -1.78\\
WikimQA (native) & nDCG@10 & 74.56 & 72.38 & 74.93 & 73.65 & -0.92 & +1.27 & -1.28\\
NarrativeQA (chunked) & nDCG@10 & 23.01 & 26.56 & 23.85 & 24.40 & +1.39 & -2.16 & +0.55\\
Needle (chunked) & nDCG@1 & 43.75 & 54.75 & 51.25 & 50.25 & +6.50 & -4.50 & -1.00\\
Passkey (chunked) & nDCG@1 & 37.25 & 52.25 & 42.00 & 44.75 & +7.50 & -7.50 & +2.75\\
QMSum (chunked) & nDCG@10 & 36.05 & 35.74 & 36.77 & 35.16 & -0.89 & -0.58 & -1.61\\
SummScreenFD (chunked) & nDCG@10 & 94.35 & 95.77 & 94.14 & 93.50 & -0.85 & -2.26 & -0.64\\
WikimQA (chunked) & nDCG@10 & 66.67 & 67.70 & 69.31 & 68.46 & +1.80 & +0.76 & -0.84\\
\hline\end{tabular}\par}
\par\medskip\noindent\textbf{8,192 tokens}\par\smallskip
{\centering\scriptsize\setlength{\tabcolsep}{4pt}\renewcommand{\arraystretch}{1.06}
\begin{tabular}{@{}llrrrrrrr@{}}\hline
 & & \multicolumn{4}{c}{Held-out score} & \multicolumn{3}{c}{Swarm minus comparator}\\
Dataset or setting & Metric & Original & Single & 4 indep. & Swarm & Original & Single & 4 indep.\\\hline
NarrativeQA (native) & nDCG@10 & 53.65 & 55.69 & 55.55 & 52.93 & -0.71 & -2.76 & -2.62\\
Needle (native) & nDCG@1 & 58.75 & 76.25 & 66.75 & 68.25 & +9.50 & -8.00 & +1.50\\
Passkey (native) & nDCG@1 & 71.25 & 83.25 & 80.25 & 77.25 & +6.00 & -6.00 & -3.00\\
QMSum (native) & nDCG@10 & 51.12 & 49.09 & 50.71 & 49.86 & -1.26 & +0.77 & -0.85\\
SummScreenFD (native) & nDCG@10 & 97.64 & 97.70 & 97.38 & 97.77 & +0.13 & +0.07 & +0.39\\
WikimQA (native) & nDCG@10 & 89.22 & 86.54 & 90.08 & 88.37 & -0.85 & +1.83 & -1.71\\
NarrativeQA (chunked) & nDCG@10 & 48.32 & 53.14 & 49.98 & 48.40 & +0.08 & -4.74 & -1.58\\
Needle (chunked) & nDCG@1 & 48.75 & 74.75 & 63.50 & 62.50 & +13.75 & -12.25 & -1.00\\
Passkey (chunked) & nDCG@1 & 35.25 & 55.75 & 39.75 & 41.75 & +6.50 & -14.00 & +2.00\\
QMSum (chunked) & nDCG@10 & 45.79 & 45.22 & 45.92 & 45.65 & -0.14 & +0.43 & -0.27\\
SummScreenFD (chunked) & nDCG@10 & 97.76 & 98.15 & 97.97 & 97.17 & -0.59 & -0.98 & -0.80\\
WikimQA (chunked) & nDCG@10 & 79.23 & 80.95 & 80.77 & 80.53 & +1.30 & -0.42 & -0.24\\
\hline\end{tabular}\par}
\clearpage
\par\medskip\noindent\textbf{16-hour checkpoints: KG, Honda, and Disney}\par\smallskip
{\centering\scriptsize\setlength{\tabcolsep}{4pt}\renewcommand{\arraystretch}{1.06}
\begin{tabular}{@{}llrrrrrrr@{}}\hline
 & & \multicolumn{4}{c}{Held-out score} & \multicolumn{3}{c}{Swarm minus comparator}\\
Dataset or setting & Metric & Original & Single & 4 indep. & Swarm & Original & Single & 4 indep.\\\hline
BRINK family, complete & Answer F1 & 1.82 & 9.75 & 8.99 & 7.67 & +5.85 & -2.09 & -1.32\\
BRINK family, incomplete & Answer F1 & 39.56 & 40.78 & 40.99 & 42.11 & +2.54 & +1.33 & +1.12\\
BRINK fb15k237, complete & Answer F1 & 48.29 & 56.13 & 54.77 & 51.87 & +3.59 & -4.26 & -2.90\\
BRINK fb15k237, incomplete & Answer F1 & 35.18 & 46.52 & 43.26 & 40.01 & +4.83 & -6.52 & -3.25\\
BRINK wikidata5m, complete & Answer F1 & 23.80 & 33.14 & 31.68 & 45.21 & +21.41 & +12.07 & +13.53\\
BRINK wikidata5m, incomplete & Answer F1 & 15.24 & 20.95 & 21.57 & 17.79 & +2.55 & -3.16 & -3.78\\
CypherBench & Exec. acc. & 0.77 & 10.33 & 0.04 & 0.00 & -0.77 & -10.33 & -0.04\\
GrailQA & Answer F1 & 0.00 & 0.64 & 0.00 & 0.00 & 0.00 & -0.64 & 0.00\\
Mind the Query, automated & Ref. agreement & 55.86 & 55.88 & 56.80 & 57.14 & +1.28 & +1.26 & +0.34\\
Mind the Query, manual & Ref. agreement & 47.18 & 43.44 & 44.17 & 48.34 & +1.17 & +4.91 & +4.17\\
Neo4j Text2Cypher & Strict query EM & 5.81 & 53.94 & 0.06 & 47.26 & +41.45 & -6.67 & +47.20\\
Text2GraphQuery & Exec. acc. & 6.10 & 5.92 & 4.74 & 4.57 & -1.53 & -1.35 & -0.17\\
\hline\end{tabular}\par}
\smallskip\noindent\small KG averages the twelve splits within six benchmark families, with equal weight per family. Execution scores use resolved cases, and coverage can vary by checkpoint.
\par\medskip\noindent\textbf{Embedding retrieval}\par\smallskip
{\centering\scriptsize\setlength{\tabcolsep}{4pt}\renewcommand{\arraystretch}{1.06}
\begin{tabular}{@{}llrrrrrrr@{}}\hline
 & & \multicolumn{4}{c}{Held-out score} & \multicolumn{3}{c}{Swarm minus comparator}\\
Dataset or setting & Metric & Original & Single & 4 indep. & Swarm & Original & Single & 4 indep.\\\hline
Honda & MRR & 68.76 & 69.58 & 69.16 & 67.43 & -1.33 & -2.15 & -1.73\\
Honda & Recall@10 & 90.91 & 91.34 & 91.15 & 90.29 & -0.61 & -1.04 & -0.86\\
Disney & MRR & 88.05 & 84.29 & 88.86 & 83.47 & -4.58 & -0.82 & -5.39\\
Disney & Hit@1 & 82.39 & 78.17 & 83.10 & 75.35 & -7.04 & -2.82 & -7.75\\
Disney & Recall@10 & 39.69 & 40.67 & 40.46 & 39.66 & -0.03 & -1.01 & -0.80\\
\hline\end{tabular}\par}
\smallskip\noindent Honda uses synthetic queries. Disney uses supporting documents as proxy relevance labels.
\clearpage
\par\medskip\noindent\textbf{16-hour checkpoints: MTEB41}\par\smallskip
{\centering\scriptsize\setlength{\tabcolsep}{4pt}\renewcommand{\arraystretch}{1.06}
\begin{tabular}{@{}llrrrrrrr@{}}\hline
 & & \multicolumn{4}{c}{Held-out score} & \multicolumn{3}{c}{Swarm minus comparator}\\
Dataset or setting & Metric & Original & Single & 4 indep. & Swarm & Original & Single & 4 indep.\\\hline
AmazonCounterfactualClassification & Accuracy & 91.69 & 93.54 & 92.43 & 91.28 & -0.41 & -2.26 & -1.14\\
ArXivHierarchicalClusteringP2P & V-measure & 62.19 & 60.78 & 62.01 & 60.96 & -1.22 & +0.19 & -1.05\\
ArXivHierarchicalClusteringS2S & V-measure & 60.22 & 57.30 & 59.99 & 58.13 & -2.09 & +0.83 & -1.86\\
ArguAna & nDCG@10 & 64.11 & 60.56 & 62.26 & 60.77 & -3.35 & +0.21 & -1.49\\
AskUbuntuDupQuestions & MAP & 60.93 & 61.56 & 60.32 & 60.44 & -0.49 & -1.11 & +0.12\\
BIOSSES & Spearman & 80.87 & 77.76 & 80.21 & 83.22 & +2.35 & +5.46 & +3.01\\
Banking77Classification & Accuracy & 92.15 & 92.31 & 92.62 & 92.35 & +0.20 & +0.05 & -0.27\\
BiorxivClusteringP2P.v2 & V-measure & 49.30 & 46.01 & 49.15 & 48.25 & -1.05 & +2.24 & -0.90\\
CQADupstackGamingRetrieval & nDCG@10 & 56.94 & 56.13 & 57.46 & 54.95 & -1.99 & -1.18 & -2.51\\
CQADupstackUnixRetrieval & nDCG@10 & 41.58 & 38.62 & 41.23 & 38.52 & -3.06 & -0.10 & -2.71\\
ClimateFEVERHardNegatives & nDCG@10 & 20.24 & 17.78 & 21.69 & 20.21 & -0.03 & +2.43 & -1.48\\
FEVERHardNegatives & nDCG@10 & 81.77 & 68.36 & 80.42 & 75.45 & -6.32 & +7.09 & -4.97\\
FiQA2018 & nDCG@10 & 31.87 & 33.37 & 34.09 & 32.70 & +0.83 & -0.67 & -1.39\\
HotpotQAHardNegatives & nDCG@10 & 78.24 & 71.64 & 77.14 & 72.68 & -5.56 & +1.04 & -4.45\\
ImdbClassification & Accuracy & 88.33 & 87.60 & 88.00 & 83.20 & -5.13 & -4.40 & -4.80\\
MTOPDomainClassification & Accuracy & 98.65 & 98.53 & 98.67 & 98.71 & +0.06 & +0.18 & +0.04\\
MassiveIntentClassification & Accuracy & 83.61 & 85.21 & 84.15 & 83.33 & -0.29 & -1.88 & -0.82\\
MassiveScenarioClassification & Accuracy & 88.38 & 88.09 & 88.60 & 87.01 & -1.37 & -1.08 & -1.59\\
MedrxivClusteringP2P.v2 & V-measure & 42.46 & 40.63 & 42.94 & 42.80 & +0.35 & +2.17 & -0.14\\
MedrxivClusteringS2S.v2 & V-measure & 39.22 & 38.42 & 39.92 & 40.26 & +1.04 & +1.84 & +0.34\\
MindSmallReranking & MAP & 31.57 & 31.40 & 32.23 & 32.16 & +0.59 & +0.76 & -0.07\\
SCIDOCS & nDCG@10 & 18.49 & 17.58 & 18.71 & 18.27 & -0.22 & +0.69 & -0.44\\
SICK-R & Spearman & 81.28 & 81.01 & 81.86 & 81.41 & +0.13 & +0.39 & -0.46\\
STS12 & Spearman & 73.80 & 77.09 & 73.19 & 72.98 & -0.82 & -4.11 & -0.21\\
STS13 & Spearman & 74.52 & 78.14 & 75.31 & 78.03 & +3.51 & -0.12 & +2.71\\
STS14 & Spearman & 70.54 & 81.24 & 73.13 & 77.16 & +6.62 & -4.08 & +4.03\\
STS15 & Spearman & 82.32 & 86.16 & 83.58 & 84.91 & +2.59 & -1.26 & +1.33\\
STS17 & Spearman & 87.86 & 87.10 & 89.05 & 89.28 & +1.42 & +2.18 & +0.23\\
STS22.v2 & Spearman & 64.08 & 65.56 & 64.85 & 64.57 & +0.49 & -0.99 & -0.28\\
STSBenchmark & Spearman & 81.98 & 85.99 & 83.76 & 84.47 & +2.49 & -1.52 & +0.71\\
SprintDuplicateQuestions & Max AP & 93.78 & 95.20 & 94.75 & 96.12 & +2.33 & +0.92 & +1.37\\
StackExchangeClustering.v2 & V-measure & 58.99 & 52.92 & 59.45 & 55.04 & -3.96 & +2.12 & -4.42\\
StackExchangeClusteringP2P.v2 & V-measure & 43.27 & 41.06 & 43.07 & 43.13 & -0.14 & +2.07 & +0.05\\
SummEvalSummarization.v2 & Spearman & 33.23 & 35.36 & 33.84 & 31.73 & -1.49 & -3.62 & -2.11\\
TRECCOVID & nDCG@10 & 64.29 & 55.40 & 67.02 & 61.01 & -3.27 & +5.62 & -6.00\\
Touche2020Retrieval.v3 & nDCG@10 & 41.25 & 50.48 & 47.84 & 48.85 & +7.60 & -1.63 & +1.02\\
ToxicConversationsClassification & Accuracy & 83.14 & 81.31 & 82.55 & 76.91 & -6.24 & -4.40 & -5.64\\
TweetSentimentExtractionClassification & Accuracy & 60.23 & 66.72 & 61.66 & 55.64 & -4.59 & -11.08 & -6.02\\
TwentyNewsgroupsClustering.v2 & V-measure & 46.40 & 52.28 & 48.14 & 46.60 & +0.19 & -5.68 & -1.55\\
TwitterSemEval2015 & Max AP & 65.99 & 67.10 & 66.59 & 64.71 & -1.28 & -2.39 & -1.88\\
TwitterURLCorpus & Max AP & 84.63 & 84.55 & 84.74 & 84.28 & -0.35 & -0.27 & -0.46\\
\hline\end{tabular}\par}
\clearpage
\par\medskip\noindent\textbf{16-hour checkpoints: LongEmbed}\par\smallskip
\par\medskip\noindent\textbf{512 tokens}\par\smallskip
{\centering\scriptsize\setlength{\tabcolsep}{4pt}\renewcommand{\arraystretch}{1.06}
\begin{tabular}{@{}llrrrrrrr@{}}\hline
 & & \multicolumn{4}{c}{Held-out score} & \multicolumn{3}{c}{Swarm minus comparator}\\
Dataset or setting & Metric & Original & Single & 4 indep. & Swarm & Original & Single & 4 indep.\\\hline
NarrativeQA (native) & nDCG@10 & 23.61 & 28.18 & 24.59 & 25.85 & +2.24 & -2.33 & +1.26\\
Needle (native) & nDCG@1 & 26.50 & 33.75 & 31.00 & 30.75 & +4.25 & -3.00 & -0.25\\
Passkey (native) & nDCG@1 & 36.75 & 38.50 & 38.25 & 37.00 & +0.25 & -1.50 & -1.25\\
QMSum (native) & nDCG@10 & 25.96 & 25.58 & 26.96 & 25.21 & -0.75 & -0.38 & -1.75\\
SummScreenFD (native) & nDCG@10 & 77.96 & 84.32 & 78.65 & 76.22 & -1.74 & -8.10 & -2.43\\
WikimQA (native) & nDCG@10 & 57.62 & 55.51 & 59.25 & 57.38 & -0.24 & +1.88 & -1.87\\
NarrativeQA (chunked) & nDCG@10 & 23.51 & 28.15 & 24.56 & 25.72 & +2.21 & -2.42 & +1.16\\
Needle (chunked) & nDCG@1 & 26.75 & 33.75 & 31.00 & 30.75 & +4.00 & -3.00 & -0.25\\
Passkey (chunked) & nDCG@1 & 36.75 & 38.50 & 38.50 & 37.00 & +0.25 & -1.50 & -1.50\\
QMSum (chunked) & nDCG@10 & 25.93 & 25.66 & 27.07 & 25.47 & -0.46 & -0.18 & -1.60\\
SummScreenFD (chunked) & nDCG@10 & 77.44 & 84.32 & 78.57 & 76.10 & -1.34 & -8.22 & -2.47\\
WikimQA (chunked) & nDCG@10 & 58.03 & 55.35 & 59.53 & 57.34 & -0.69 & +1.99 & -2.19\\
\hline\end{tabular}\par}
\par\medskip\noindent\textbf{2,048 tokens}\par\smallskip
{\centering\scriptsize\setlength{\tabcolsep}{4pt}\renewcommand{\arraystretch}{1.06}
\begin{tabular}{@{}llrrrrrrr@{}}\hline
 & & \multicolumn{4}{c}{Held-out score} & \multicolumn{3}{c}{Swarm minus comparator}\\
Dataset or setting & Metric & Original & Single & 4 indep. & Swarm & Original & Single & 4 indep.\\\hline
NarrativeQA (native) & nDCG@10 & 26.00 & 31.70 & 27.99 & 28.23 & +2.22 & -3.47 & +0.23\\
Needle (native) & nDCG@1 & 44.50 & 54.25 & 51.00 & 50.25 & +5.75 & -4.00 & -0.75\\
Passkey (native) & nDCG@1 & 50.00 & 62.25 & 57.50 & 53.50 & +3.50 & -8.75 & -4.00\\
QMSum (native) & nDCG@10 & 36.97 & 36.37 & 37.95 & 35.58 & -1.39 & -0.79 & -2.37\\
SummScreenFD (native) & nDCG@10 & 93.38 & 95.33 & 93.76 & 91.97 & -1.41 & -3.36 & -1.78\\
WikimQA (native) & nDCG@10 & 74.56 & 71.98 & 74.93 & 73.65 & -0.92 & +1.67 & -1.28\\
NarrativeQA (chunked) & nDCG@10 & 23.01 & 26.87 & 23.85 & 24.40 & +1.39 & -2.47 & +0.55\\
Needle (chunked) & nDCG@1 & 43.75 & 54.50 & 51.25 & 50.25 & +6.50 & -4.25 & -1.00\\
Passkey (chunked) & nDCG@1 & 37.25 & 55.75 & 42.00 & 44.75 & +7.50 & -11.00 & +2.75\\
QMSum (chunked) & nDCG@10 & 36.05 & 36.12 & 36.77 & 35.16 & -0.89 & -0.96 & -1.61\\
SummScreenFD (chunked) & nDCG@10 & 94.35 & 95.84 & 94.14 & 93.50 & -0.85 & -2.33 & -0.64\\
WikimQA (chunked) & nDCG@10 & 66.67 & 68.28 & 69.31 & 68.46 & +1.80 & +0.18 & -0.84\\
\hline\end{tabular}\par}
\par\medskip\noindent\textbf{8,192 tokens}\par\smallskip
{\centering\scriptsize\setlength{\tabcolsep}{4pt}\renewcommand{\arraystretch}{1.06}
\begin{tabular}{@{}llrrrrrrr@{}}\hline
 & & \multicolumn{4}{c}{Held-out score} & \multicolumn{3}{c}{Swarm minus comparator}\\
Dataset or setting & Metric & Original & Single & 4 indep. & Swarm & Original & Single & 4 indep.\\\hline
NarrativeQA (native) & nDCG@10 & 53.65 & 55.27 & 55.55 & 52.93 & -0.71 & -2.33 & -2.62\\
Needle (native) & nDCG@1 & 58.75 & 76.50 & 66.75 & 68.25 & +9.50 & -8.25 & +1.50\\
Passkey (native) & nDCG@1 & 71.25 & 83.50 & 80.25 & 77.25 & +6.00 & -6.25 & -3.00\\
QMSum (native) & nDCG@10 & 51.12 & 49.02 & 50.71 & 49.86 & -1.26 & +0.84 & -0.85\\
SummScreenFD (native) & nDCG@10 & 97.64 & 97.74 & 97.38 & 97.77 & +0.13 & +0.03 & +0.39\\
WikimQA (native) & nDCG@10 & 89.22 & 86.11 & 90.08 & 88.37 & -0.85 & +2.26 & -1.71\\
NarrativeQA (chunked) & nDCG@10 & 48.32 & 53.47 & 49.98 & 48.40 & +0.08 & -5.07 & -1.58\\
Needle (chunked) & nDCG@1 & 48.75 & 74.75 & 63.50 & 62.50 & +13.75 & -12.25 & -1.00\\
Passkey (chunked) & nDCG@1 & 35.25 & 68.75 & 39.75 & 41.75 & +6.50 & -27.00 & +2.00\\
QMSum (chunked) & nDCG@10 & 45.79 & 45.47 & 45.92 & 45.65 & -0.14 & +0.18 & -0.27\\
SummScreenFD (chunked) & nDCG@10 & 97.76 & 97.73 & 97.97 & 97.17 & -0.59 & -0.56 & -0.80\\
WikimQA (chunked) & nDCG@10 & 79.23 & 80.96 & 80.77 & 80.53 & +1.30 & -0.44 & -0.24\\
\hline\end{tabular}\par}
\par
\endgroup

\end{document}